%% file: tmlr_v2.tex
\documentclass[10pt]{article} % For LaTeX2e
\usepackage[preprint]{tmlr}

\input{math_commands.tex}

\usepackage{hyperref}
\usepackage{url}
\usepackage{xurl}
\usepackage{graphicx}
\usepackage{booktabs}
\usepackage{multirow}
\usepackage{multicol}
\usepackage{booktabs}
\usepackage{tabularx}
\usepackage{array}
\usepackage{float}
\usepackage{placeins}
\usepackage{tfrupee}
\usepackage{xcolor}
\usepackage{charter}
\newcommand{\chk}[1]{#1}

\graphicspath{{./}{paper_figures/}}

\title{Benchmarking Deep and Foundation Models for \\ Agricultural Crop Price Forecasting \\ and Market Interventions}

\author{\name Geetha Charan \email geethacharan@iisc.ac.in \\
    \name Kodur Sai Vinay Sathvik \email sathvik2004@gmail.com \\
    \name Manojkumar Patil \email pmanojkumar@iisc.ac.in \\
    \name V. Priyanka \email priyankav@iisc.ac.in \\
    \name Rohit P Suresh \email rohitpsuresh@iisc.ac.in \\
    \name Samip Poudel \email samippoudel@iisc.ac.in \\
    \name Piyush Kumar \email kpiyush@iisc.ac.in \\
    \name P Gayathri \email pgayathri@iisc.ac.in \\
    \addr Indian Institute of Science
    \AND
    \name Mayank Ratan Bhardwaj \email mayank.bhardwaj@plaksha.edu.in \\
    \addr Plaksha University
    \AND
    \name Y. Narahari \email narahari@iisc.ac.in \\
    \addr Indian Institute of Science
}

\begin{document}

\maketitle

\begin{abstract}
 Worldwide, prices of agricultural crops display varying levels of volatility. Especially crops like tomato and onion exhibit high levels of volatility. The prices often change sharply, making it difficult for farmers to decide when to sell and for governments to plan market interventions. We look at this global problem from an Indian perspective. We compare three groups of price-forecasting methods: conventional models, deep learning models, and time-series foundation models. The models are evaluated at five forecasting horizons, ranging from 7 to 120 days, using historical prices as their input. Overall, we find that zero-shot foundation models perform best, with Toto 2.0 showing particularly strong results. Two illustrative case studies (a) tomato prices in Kolar market in 2024 and (b) maize prices in Karnataka in 2025 clearly show how the forecasts may provide early warning of major price movements and provide valuable inputs for policy intelligence and market interventions. However, we observe that price-only models do not reliably capture the full size and timing of sudden changes. The other key contribution of this paper is to develop a data-cleaning and preparation process for daily Agricultural Produce Market Committee (APMC) prices in India, and we construct a dataset covering 10 crops and 20 crop–state combinations from 2014 to 2025. Our study establishes a benchmark for agricultural price forecasting and highlights the need to incorporate additional information, including weather, production, arrivals, trade, and other market-specific factors.
\end{abstract}
\section{INTRODUCTION}
Agriculture contributes around 18.2\% of India's GDP and employs nearly 42.3\% of the workforce \citep{pib2024}. For an economy of this scale, price volatility is one of the most persistent challenges the sector faces. Accurate forecasts give farmers the lead time to identify optimal harvest and selling windows, and give policymakers the lead time needed for proactive interventions such as MSP procurement, buffer stock management, market intervention schemes, and calibrated regulation of import-export flows.

Every few months, a recurring pattern emerges in India where tomato prices fall to a few rupees per kilogram at the peak of harvest, prompting farmers to discard unsold produce on highways in protest. Within weeks, the same markets face supply shortages, driving price surges and shifting media focus from farmer distress to consumer inflation. This boom-bust cycle characterizes Indian agricultural markets, particularly for tomato, onion, and potato, collectively referred to as TOP crops in Indian policy discourse \citep{birthal2019understanding}. For all three crops, monsoon variability and interstate trade drive highly irregular price series with abrupt, unpredictable fluctuations, posing significant challenges for both classical models and contemporary deep learning architectures.

However, the value of a forecast depends on \emph{when} it arrives. Distinct prediction horizons unlock qualitatively different forms of advisory, operational response, and policy action across the agricultural value chain \citep{roy2024vegetables}. \textbf{Short-term forecasts (up to 30 days)} are the most directly actionable, operating at the level of the farm and the trader, where even modest gains in short-horizon accuracy can substantially reduce post-harvest losses and improve market timing for producers, particularly for highly perishable commodities \citep{reddy2019price}.

On the other hand, \textbf{long-term forecasts (2-4 months)} serve strategic and policy-level decisions, such as advice on farmer cropping patterns and acreage allocation and the activation of market stabilization mechanisms like the Market Intervention Scheme (MIS). These interventions require substantial administrative lead time and cannot be triggered reactively on short-run price signals alone.

\subsection{Policy Interventions}
These lead-time distinctions map onto a concrete set of interventions available to farmers, market intermediaries, processors, and public agencies as summarized in Table~\ref{tab:forecast_interventions}.

\begin{table}[ht]
\centering
\small
\setlength{\tabcolsep}{6pt}
\renewcommand{\arraystretch}{1.15}

\begin{tabularx}{\linewidth}{
    @{}
    >{\raggedright\arraybackslash}p{0.30\linewidth}
    >{\raggedright\arraybackslash}X
    @{}
}
\toprule
\textbf{Intervention} & \textbf{Policy} \\
\midrule

\multicolumn{2}{@{}l}{\textbf{Short horizon (7/15/30 days)}} \\
\addlinespace[3pt]

Harvest and Market Timing
& Adjust harvest timing and direct produce towards relatively 
favorable markets in response to anticipated price movements. \\
\addlinespace

Inter-state Movement
& Facilitate movement of produce between surplus and deficit 
markets when regional price differences are anticipated. \\
\addlinespace

Storage and Processing
& Divert part of the anticipated surplus towards available 
storage or processing channels. \\
\addlinespace

Targeted Market Support
& Plan, adjust or withdraw subsidized sales, procurement, 
and transport support in response to anticipated price 
increases or declines. \\

\midrule

\multicolumn{2}{@{}l}{\textbf{Long horizon (60/120 days)}} \\
\addlinespace[3pt]

Production Decision Support
& Combine anticipated market conditions with weather and 
production information to inform production or acreage decisions. \\
\addlinespace

Storage and Processing Capacity Planning
& Plan storage, cold-chain, and processing capacity in 
anticipation of future market conditions. \\
\addlinespace

Trade and Market-access Planning
& Plan export and market-access measures in response to 
anticipated surpluses or shortages. \\
\addlinespace

Infrastructure and Financial Planning
& Support longer-term planning of storage, processing, 
packhouses, logistics, and financial support mechanisms. \\

\bottomrule
\end{tabularx}

\caption{Interventions Across Forecast Horizons}
\label{tab:forecast_interventions}
\end{table}

In the short-term window, the crop is already established and approaching harvest, so interventions primarily focus on the timing and destination of marketable produce. A forecast of price decline can prompt harvest-timing advisories, redirection to markets with better forecasted prices, or diversion to storage and processing. A forecast of price increase can prompt traders and transporters to move produce from surplus to deficit markets, moderating extreme price movements. These tactical interventions, including cold-storage utilization, aggregation-center activation, buffer-stock deployment, and targeted transportation subsidies, aim to prevent a localized glut or scarcity from propagating across regional markets \citep{operationgreens2018, pib2025mis}.

For long-horizon forecasts, there is greater scope for preparation and decisions that shape future production and market capacity. Forecast information can support harvest and market scheduling, storage and cold-chain allocation, processing capacity planning, packaging and shelf-life measures, and production decisions that incorporate anticipated market conditions alongside weather and production information. It can also inform export and market-access preparedness, financial planning for farmer groups, and longer-term investments in storage, packhouses, processing units, and other post-harvest infrastructure near major production and market clusters. The relevance of these interventions varies across commodities according to their production cycles, perishability, and storage characteristics.

\subsection{Forecasting Challenges}
Crop prices sit at the intersection of supply-demand imbalances, seasonal cycles, weather shocks, post-harvest infrastructure constraints, and macroeconomic factors, making them arguably among the most non-stationary and volatile series in economic forecasting \citep{pib2022, yeasin2023understanding}. Importantly, the timing of seasonal price peaks and troughs can also shift across years, even when the underlying seasonal pattern recurs \citep{Patil2025DTW}.

However, the richness of this causal understanding is not matched by the data's richness. Weather shocks and cold-chain disruptions are recorded irregularly and are spatially inconsistent. Trader sentiment, hoarding behavior, and interstate movement, while widely acknowledged as key drivers, generate no structured data trail at all. The implicit assumption in most forecasting work, ours included, is that historical prices already encode the aggregate effect of these latent drivers, and that a sufficiently expressive model can extract predictive signal from price dynamics alone. Auxiliary variables such as temperature and rainfall, though more consistently available than these behavioral signals, are deliberately excluded from our approach to preserve a strictly univariate setting in which models learn exclusively from price history.

Data quality compounds the problem. Indian agricultural prices are collected across thousands of APMC mandis spanning diverse geographies and crop varieties, with no uniform data governance framework. The consequence is prolonged gaps due to market closures and administrative lapses, extreme outliers from data-entry errors, and irregular coverage even within a single market. These inconsistencies pose a challenge to forecasting prices across multiple markets within a state, where data availability and quality vary considerably across mandis. For example, data for tomato, Karnataka state's most prominent crop, illustrates the scale of the problem: it is traded across 77 markets, yet over the last ten years, only 12 have recorded more than 50 percent data coverage.

Recent architectures such as N-BEATS \citep{Oreshkin2020:N-BEATS}, PatchTST \citep{nie2023a}, and TimesNet \citep{wu2023timesnet} have shown strong performance on canonical time-series benchmarks, learning rich temporal representations without domain-specific feature engineering. However, those benchmarks are drawn overwhelmingly from financial and energy domains, where series are comparatively smooth, and gaps are rare. Indian APMC price data is the opposite on both counts: sharply discontinuous and structurally sparse. Whether the representational advantages of these architectures survive that shift remains largely untested. We address this by evaluating them, alongside classical baselines and time-series foundation models in a zero-shot setting, across a decade of daily records (2014--2025) spanning multiple states and crops.

\subsection{Contributions}
\begin{itemize}

    \item \textbf{Robust Data Preprocessing.} We establish a preprocessing framework addressing the endemic data quality challenges of APMC mandi price records, including variety harmonization, gap imputation, and outlier detection. As part of this, we benchmark several imputation techniques: Spline, Kalman Smoothing, GARCH, PCHIP, GRIN, GRUD, GEDI, MICE, and BCGNN.

\item \textbf{Curated Dataset.} We release the curated dataset \textsc{AgriPriceSeries}\footnote{The \textsc{AgriPriceSeries} dataset will be made available in the near future. In the interim, it may be obtained on request by contacting \href{mailto:gtlab.csa.iisc@gmail.com}{\texttt{gtlab.csa.iisc@gmail.com}}.}, covering 10 crops (Arecanut, Bengal Gram, Cotton, Groundnut, Maize, Onion, Paddy, Potato, Soyabean, Tomato). For each crop, data from the top three producing states is considered for preprocessing.

    \item \textbf{Comprehensive Benchmark.} We evaluate a decade of daily APMC mandi price records across three model families: \emph{classical baselines} (Linear, Gradient boosting, DLinear); \emph{deep time-series architectures} (PatchTST, iTransformer, N-BEATS, xLSTM-Mixer, TimesNet); and \emph{time-series foundation models in zero-shot setting} (Timestral, Chronos-2, Moirai-2.0, Timer-S1, TimesFM-2.5, TiRex-2, Toto-2.0). Together, these establish a rigorous empirical baseline for agricultural price forecasting in India.

    \item \textbf{Empirical Findings.} Across the 20 crop-state combinations, zero-shot foundation models, led by Toto~2.0, outperform every trained architecture and classical baseline at all five horizons. The margin depends on the crop: it is largest for Onion, Potato, and Tomato and negligible for Soyabean, Maize, and Groundnut. A shape-aware training loss (TILDE-Q) improves the best trained models, xLSTM-Mixer and N-BEATS, but does not close the gap to the leading foundation models.

    \item \textbf{Case Studies.} We examine two market disruptions in Karnataka, the October 2024 tomato price spike at Kolar and the 2025 maize price crash at Davanagere, to assess what price-only forecasts could have indicated ahead of each event and which market interventions they could have informed.

\end{itemize}

\section{RELATED WORK}

\subsection{Agricultural Commodity Price Forecasting}

\paragraph{Classical Methods.}
Agricultural commodity price forecasting has been extensively studied due to its importance for farmer welfare, supply chain management, and policy planning. Early work relied heavily on classical and econometric approaches. ARIMA and its seasonal variant, SARIMA~\citep{box2015time}, became widely adopted due to their interpretability and low data requirements and were applied to diverse crops and geographies, including tomato prices in India~\citep{reddy2019price}, maize in Ghana~\citep{osei2025maize}, and arecanut markets in Kerala~\citep{sabu2020predictive}. However, these models assume stationarity and linear dynamics, which limit their effectiveness on volatile price series characterized by abrupt shocks, non-linear trends, and structural breaks.

\paragraph{Machine Learning and Hybrid Approaches.}
To overcome these limitations, subsequent work turned to machine learning and hybrid methods that pair a base forecaster with additional variables or a second model to absorb nonlinearity that ARIMA-family models cannot. ~\cite{ranaweera2023crop} benchmarked Linear Regression, SVM, MLP, Random Forest, and M5P trees for vegetable price forecasting in Sri Lanka, incorporating weather, fuel, and production variables. ~\cite{murugesan2023extrapolative} combined ARIMA with SVR by modeling ARIMA residuals. In contrast, ~\cite{purohit2021time} evaluated additive and multiplicative hybrids pairing Exponential Smoothing with SVM, ANN, and LSTM on monthly wholesale and retail prices. ~\cite{suresha2021indian} conducted a broad comparison spanning Auto-ARIMA, RNN, LSTM, VAR, Random Forest, and XGBoost on retail crop prices, and ~\cite{manogna2025enhancing} extended this to APMC mandi data, evaluating models ranging from SVR to GRUs and Echo State Networks. 

\paragraph{Deep Learning Architectures.}
A further wave of work has pursued purely data-driven deep learning methods, most of which pair a sequence model with an auxiliary decomposition, attention, or ensembling mechanism to capture non-linear price dynamics. ~\cite{yin2020stl} proposed STL-ATTLSTM, which combines seasonal-trend decomposition with an attention-based LSTM. Hybrid temporal convolutional architectures have also been explored: ~\cite{zhang2025avocado} combined TCN with MLP and attention for avocado prices, ~\cite{zhao2025hybrid} paired TCN with XGBoost for volatility prediction, and ~\cite{guo2022agricultural} proposed AttLSTM-ARIMA-BP for corn price forecasting. For crops with strongly periodic dynamics, ~\cite{zhang2025patchtst} introduced PatchTST-DME for potato prices, incorporating spectral residual enhancement and a dynamic mixture-of-experts design. ~\cite{nayak2024exogenous} further demonstrated that weather-aware models such as NBEATSX~\citep{olivares2023neural} and TransformerX~\citep{bundak2025computationally} substantially outperform classical baselines, particularly when local price history alone is insufficient .

\paragraph{Spatial and Market Interdependence.}
Since geographically proximate markets are connected through transportation networks, trader behavior, and regional demand, prices across nearby mandis often move in concert. ~\cite{bharadwaj2023} exploited this structure by modeling APMC mandi relationships with Graph Neural Networks, showing that explicitly encoding spatial connectivity improves robustness. ~\cite{madaan2019price} similarly explored market interdependence by jointly modeling wholesale mandi and retail city prices for onion and potato, and also contributed an anomaly detection system to identify hoarding behavior among traders.

\subsection{APMC Market Data: Quality and Preprocessing}

Indian APMC mandi price records introduce challenges that go well beyond standard forecasting difficulty. These datasets frequently suffer from prolonged missing intervals and several data qualities, resulting in sparse datasets. Several studies have identified and addressed these challenges. ~\cite{jain2020framework} presented a comprehensive framework that explicitly quantifies APMC mandi data quality, fills gaps via spline interpolation, and demonstrated that data quality issues significantly degrade ARIMA, SARIMA, and Prophet. In contrast, models incorporating explicit data quality features achieve substantial improvements. ~\cite{bharadwaj2023} similarly proposed preprocessing strategies combining spline interpolation and anomaly handling to improve predictive stability on noisy APMC mandi price records. ~\cite{madaan2019price} restricted analysis to markets with no more than 60 continuous days of missing data and at least 65\% daily coverage, highlighting that raw APMC mandi data is too sparse for most mandis to support reliable modeling without aggressive filtering.

Several other studies used APMC data without adequately addressing these quality concerns. ~\cite{murugesan2023extrapolative} averaged daily observations to monthly granularity, discarding intramonth volatility that is central to practical decision-making. ~\cite{guo2022agricultural} similarly aggregated to weekly averages to handle sparse and repeated daily price observations. \cite{nayak2024exogenous} evaluated mean, KNN, and Kalman smoothing imputation methods but provided no metric-based justification for their final selection. These choices collectively illustrate that the field has yet to converge on a principled preprocessing standard for APMC mandi data.

\subsection{Imputation Techniques}

When working with daily agricultural price records, data is often incomplete, making reliable imputation of missing values an essential first step before forecasting. Traditional approaches to this problem have relied on well-established statistical interpolation methods. Techniques such as cubic splines~\citep{de1978practical}, Piecewise Cubic Hermite Interpolating Polynomials (PCHIP)~\citep{fritsch1980monotone}, and Kalman filtering~\citep{kalman1960new} have long been popular in econometrics and signal processing. Their appeal lies in their computational simplicity, their ability to preserve the natural shape of a price curve, and their tendency to produce stable estimates even in highly volatile sequences without introducing artificial anomalies.
 
More recently, deep learning has opened up new possibilities for imputation by capturing complex, non-linear patterns across time and space. As surveyed by ~\cite{wang2025tsreview}, these modern methods generally fall into two camps. The first consists of predictive models, which produce a single deterministic estimate by minimizing reconstruction error. Among these, attention-based models~\citep{du2023saits, deepMVI2021, imputeformer2024} are highly effective at capturing long-range temporal dependencies, while Graph Neural Networks (GNNs)~\citep{cini2022filling, HSPGNN2024} model relationships between connected variables to understand how prices at different locations or markets influence one another. The second camp consists of generative models~\citep{liu2019naomi, gpvaefortuin2020, kim2023probabilistic, FGTI2024} that learn the full probability distribution over the data, thereby accounting for uncertainty in the presence of missing values. Diffusion-based models~\citep{tashiro2021csdi, SADI2024, MTSCI2024} have proven especially effective at handling complex and volatile patterns through a step-by-step conditional denoising process.
 
These advanced methods have shown strong results in domains like energy grids and traffic networks, where data is dense, regular, and well-structured. Agricultural commodity markets, however, are quite different: APMC mandi price records tend to be noisy, unevenly sampled, and frequently disrupted by sudden external shocks. It is therefore unclear whether the added complexity of deep learning models actually pays off here, or whether simpler, well-established classical methods remain the more practical choice in settings where data is scarce and irregular.

\subsection{Time Series Forecasting Architectures}

A central question in our study is how much predictive signal can be extracted from price history alone. This partially reflects a structural reality of Indian agricultural markets: while the causal drivers of prices are qualitatively understood, they are quantitatively unavailable or available only sparsely and in machine-unreadable form. Our benchmark is therefore price-only.

Early evidence that univariate modeling can be highly competitive came from ~\cite{Oreshkin2020:N-BEATS}, whose N-BEATS framework demonstrated strong performance across diverse benchmarks through hierarchical trend and seasonality decomposition. ~\cite{manogna2025enhancing} showed that univariate LSTM architectures trained solely on historical agricultural commodity prices significantly outperformed ARIMA-based approaches for Indian spot price prediction, indicating that sequential neural models can capture non-linear temporal dependencies without external variables.

More recently, a wave of transformer-based, MLP-based, and state-space architectures has pushed the state of the art on forecasting benchmarks. Models like Autoformer~\citep{wu2021autoformer} and FEDformer~\citep{zhou2022fedformer} integrate seasonal-trend decomposition directly into the network, using autocorrelation and frequency-domain (Fourier/Wavelet) transformations to capture global temporal patterns efficiently. Crossformer~\citep{zhang2023crossformer} introduced a two-dimensional attention mechanism to capture cross-variable dependencies explicitly. Concurrently, non-transformer models have proven highly competitive; TiDE~\citep{das2023longterm} demonstrated that simple, dense MLP-based encoder-decoders can match transformer accuracy at a fraction of the computational cost, while State Space Models (SSMs) like Mamba~\citep{gu2023mamba} have introduced efficient, linear-time sequence modeling. 

Building on these foundational advancements, several architectures have emerged as leading candidates for our benchmark: PatchTST~\citep{nie2023a} introduced patch-based tokenization to capture local temporal structure while reducing the quadratic complexity of self-attention. iTransformer~\citep{liu2024itransformer} proposed an inverted attention mechanism that models inter-variate dependencies in the embedding space rather than across time steps. TimesNet~\citep{wu2023timesnet} transforms one-dimensional time series into two-dimensional representations to exploit multi-period temporal structure through frequency-aware convolutions.

xLSTM-Mixer~\citep{kraus2026xlstm} combines an extended LSTM backbone with a channel-mixing mechanism, revisiting recurrent architectures with modern gating and matrix-memory extensions to jointly model temporal dynamics and cross-variate interactions. Alongside the choice of architecture, the training objective itself plays a role in shaping forecast quality. While these architectures have demonstrated state-of-the-art results on canonical benchmarks, their effectiveness on agricultural commodity data remains poorly understood.

\subsection{Time Series Foundation Models}

A parallel line of work has pursued general-purpose time-series foundation models, pretrained on large, heterogeneous corpora spanning multiple domains, and then applied zero-shot to unseen series without task-specific fine-tuning. Chronos~\citep{ansari2024chronos} tokenizes scaled and quantized time series values into a fixed vocabulary and trains a T5-style encoder-decoder to treat forecasting as a language modeling problem, producing probabilistic forecasts via sampling. Moirai~\citep{woo2024unified} instead adopts a masked encoder architecture trained on the large-scale LOTSA corpus, using multi-patch projection layers and an any-variate attention mechanism to handle arbitrary frequency and dimensionality within a single model. TimesFM~\citep{das2023decoder} employs a decoder-only architecture trained autoregressively on patched inputs across a large corpus of real and synthetic time series, enabling variable-length zero-shot forecasting in a manner analogous to large language models. TOTO~\citep{khwaja2026toto} extends this paradigm to high-dimensional, high-frequency observability data, combining causal patch embeddings with a proportional factorized attention mechanism to jointly model temporal and cross-channel dependencies at scale. 

While these models have reported strong zero-shot performance on canonical benchmarks such as the Monash archive \citep{godahewa2021monash} and GIFT-Eval \citep{aksu2024gift}, similarly, their applicability to Indian agricultural commodity markets remains untested. It is therefore unclear whether the broad temporal patterns learned during large-scale pretraining transfer meaningfully to this setting.

\subsection{Gaps in the Literature}

Despite a growing body of work on agricultural price forecasting, significant gaps remain in daily APMC mandi data. Most existing studies sidestep the data quality challenges inherent in daily records by aggregating observations to weekly or monthly granularity~\citep{murugesan2023extrapolative, guo2022agricultural}, rather than confronting these issues directly. Only a small number of studies have attempted to work at daily resolution~\citep{bharadwaj2023, jain2020framework}.

Two further gaps remain unaddressed. First, no study has systematically addressed the data quality issues and data imputation strategies of APMC mandi price records. Second, state-of-the-art deep learning forecasting architectures have not been rigorously evaluated in this setting.

This work addresses both gaps within a unified pipeline that explicitly handles data cleaning and imputation. For imputation, we benchmark Spline \citep{de1978practical}, Kalman Smoothing \citep{kalman1960new}, GARCH \citep{bollerslev1986generalized}, PCHIP \citep{carlson1985monotone}, GRIN  \citep{cini2022filling}, GRUD \citep{che2018recurrent}, GEDI \citep{chen2022gedi}, MICE \citep{van2011mice}, and BCGNN \citep{zhang2025enhancing}.

For forecasting, we evaluate across three model families:  \emph{\textbf{deep time-series architectures}} namely PatchTST \citep{nie2023a}, iTransformer \citep{liu2024itransformer}, N-BEATS \citep{Oreshkin2020:N-BEATS}, xLSTM-Mixer \citep{kraus2026xlstm}, TimesNet \cite{wu2023timesnet}; \emph{\textbf{time-series foundation models}} Chronos-2 \citep{ansari2025chronos}, Moirai-2.0 \citep{liu2025moirai}, Timer-S1 \citep{liu2026timer}, TimesFM-2.5 \citep{das2023decoder}, TiRex-2 \citep{podest2026tirex}, Toto-2.0 \citep{khwaja2026toto}, Timestral \citep{petralia2026timestral} in zero-shot setting; and \emph{\textbf{classical baselines}}  (Linear, Gradient boosting, DLinear)  on a decade of daily APMC mandi price records.
Together, these experiments establish a rigorous empirical baseline for agricultural price forecasting.

\section{DATASETS}
\label{sec:data}

\subsection{Data Sources}

The scale and structural problems of crop price data vary by state, market, and how consistently a mandi reports prices. To construct a benchmark that reflects this, we construct a multi-year dataset spanning 2014-2025, comprising daily modal prices (in Rs.\ per quintal) for 10 crops sourced from APMC mandis across the top three producing states for each crop, as summarized in Table~\ref{tab:crop_states}\citep{goi2026horticulture, goi2026economicsurvey, rmsi2022groundnut, pib2026cultivationmaize}. We restrict each crop to its leading producing states to ensure that the included markets are economically representative and contain the maximum number of data points. The raw data is obtained from the Agmarknet portal\footnote{\url{https://agmarknet.gov.in}}, the primary public repository of mandi-level price records initiated by the Department of Agriculture \& Farmers Welfare, Government of India.

\begin{table}[ht]
\centering
\small
\begin{tabular}{@{}ll@{}}
\toprule
\textbf{Crop} & \textbf{States} \\
\midrule
Arecanut & \textbf{Karnataka}, \textbf{Kerala}, Assam \\
Bengal Gram & \textbf{Maharashtra}, \textbf{Madhya Pradesh}, \textbf{Rajasthan} \\
Cotton & Maharashtra, \textbf{Gujarat}, Telangana \\
Groundnut & \textbf{Gujarat}, Rajasthan, Andhra Pradesh \\
Maize & Karnataka, \textbf{Madhya Pradesh}, Maharashtra \\
Onion & \textbf{Maharashtra}, \textbf{Madhya Pradesh}, Karnataka \\
Paddy & \textbf{Uttar Pradesh}, Telangana, \textbf{West Bengal} \\
Potato & \textbf{Uttar Pradesh}, \textbf{West Bengal}, Bihar \\
Soyabean & \textbf{Madhya Pradesh}, \textbf{Maharashtra}, \textbf{Rajasthan} \\
Tomato & \textbf{Madhya Pradesh}, \textbf{Karnataka}, \textbf{Uttar Pradesh} \\
\bottomrule
\end{tabular}
\caption{Crop-State coverage of \textsc{AgriPriceSeries}. States in \textbf{bold} are the ones retained after the threshold check.}
\label{tab:crop_states}
\end{table}

Initially, 30 crop-state combinations (10 crops across 3 states each) are considered. However, many of these exhibit extreme data sparsity, with prolonged gaps in reporting and only a handful of markets contributing consistent records. To ensure that the retained series are dense enough for reliable forecasting, we set a retention threshold: a crop-state combination is kept only if it has more than four markets, each with at least 50\% data availability across the entire 2014-2025 period. 
% Availability here refers to the fraction of days on which a market reports a modal price. 
Combinations that fail this check are excluded from the benchmark, and the retained ones are shown in bold in Table~\ref{tab:crop_states}.

\subsection{Data Preprocessing Pipeline}

\begin{figure}[H]
    \centering
    \includegraphics[width=0.9\linewidth,height=0.4\textheight,keepaspectratio]{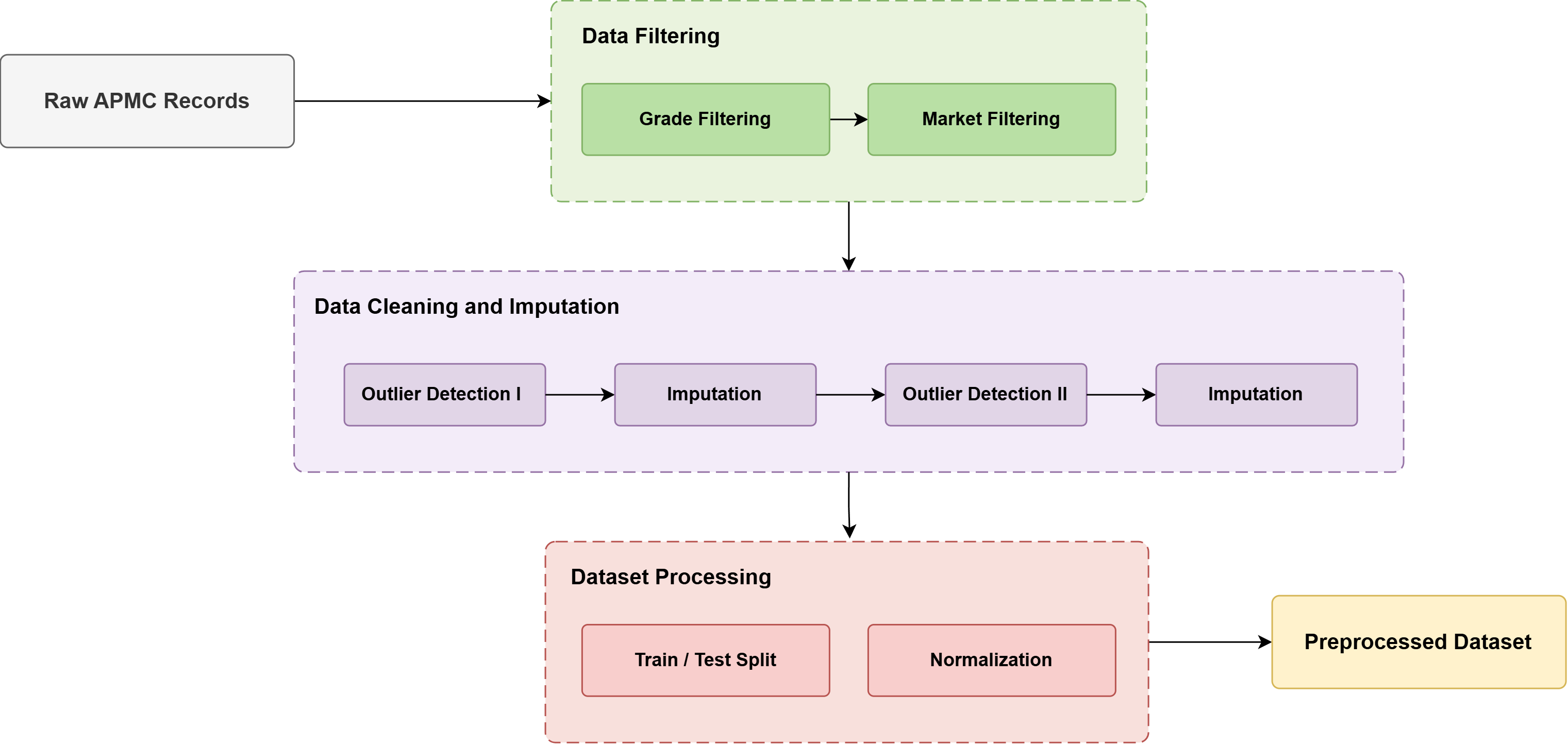}
    \caption{Data Preprocessing Pipeline}
    \label{fig:preprocessing}
\end{figure}

A preprocessing pipeline, as illustrated in Figure~\ref{fig:preprocessing}, was designed to transform the raw APMC mandi price records into clean, continuous, model-ready time-series data. The pipeline consists of three sequential stages: i) \textit{data filtering}, ii) \textit{data cleaning and imputation}, and iii) \textit{dataset processing}.

\paragraph{Data Filtering:} 
Each record carries a quality-grade label assigned at the point of sale, and across the dataset, the predominant label is \textit{FAQ} (Fair Average Quality). At certain time points, however, FAQ entries disappear entirely and a ``Local'' grade (or a similarly named label) begins appearing consistently from that point onward. We identified this as a relabelling event rather than a genuine shift in produce quality, a reading corroborated by independent sources such as Krishi Marata Vahini, and standardized grade labels accordingly to avoid spurious discontinuities in the price series.

Beyond grading inconsistencies, many APMC markets report too sporadically to support meaningful temporal modeling. To address this without discarding markets prematurely, each market's daily price record was first expanded to a full calendar date range, with newly inserted days left as missing values; non-positive values ($\leq 0$) were likewise treated as missing. Markets missing more than 50\% of historical daily records following grade filtering were excluded entirely, a threshold chosen to retain only those markets for which a meaningful temporal signal could plausibly be recovered through imputation rather than fabricated by it.

The retained series then underwent a four-phase data-cleaning procedure: correcting anomalous observed values, filling structural gaps, validating the filled values against each market's historical range and transition behavior, and refilling any values invalidated by that check.

\paragraph{Outlier Detection I:}

This step screens for anomalous entries indicative of typographical errors, such as an accidental extra zero or a missing digit. At each timestep $i$, a rolling 7-day mean was computed over the preceding observations:
 
\begin{equation}
    \bar{p}_{i} \;=\; \frac{1}{\min(i,\,7)} \sum_{j=i-\min(i,7)}^{i-1} p_j
    \label{eq:rolling_mean}
\end{equation}
 
\noindent A data point $p_i$ was flagged as anomalous if it deviated from $\bar{p}_{i}$ by a factor of $10\times$ or more, i.e., if $p_i \geq 10\bar{p}_{i}$ or $p_i \leq \bar{p}_{i}/10$. Such entries were corrected by scaling accordingly; dividing by 10 in the case of an inflated entry, or multiplying by 10 in the case of a deflated one, on the assumption that the error was a single-digit transcription mistake. This approach is conservative by design: only values that are an order of magnitude away from the recent local average are modified, leaving genuine price shocks undisturbed. A similar preprocessing step was used by ~\cite{bharadwaj2023}.

\paragraph{Imputation:}

\begin{figure}[ht]
    \centering
    \includegraphics[width=0.9\linewidth]{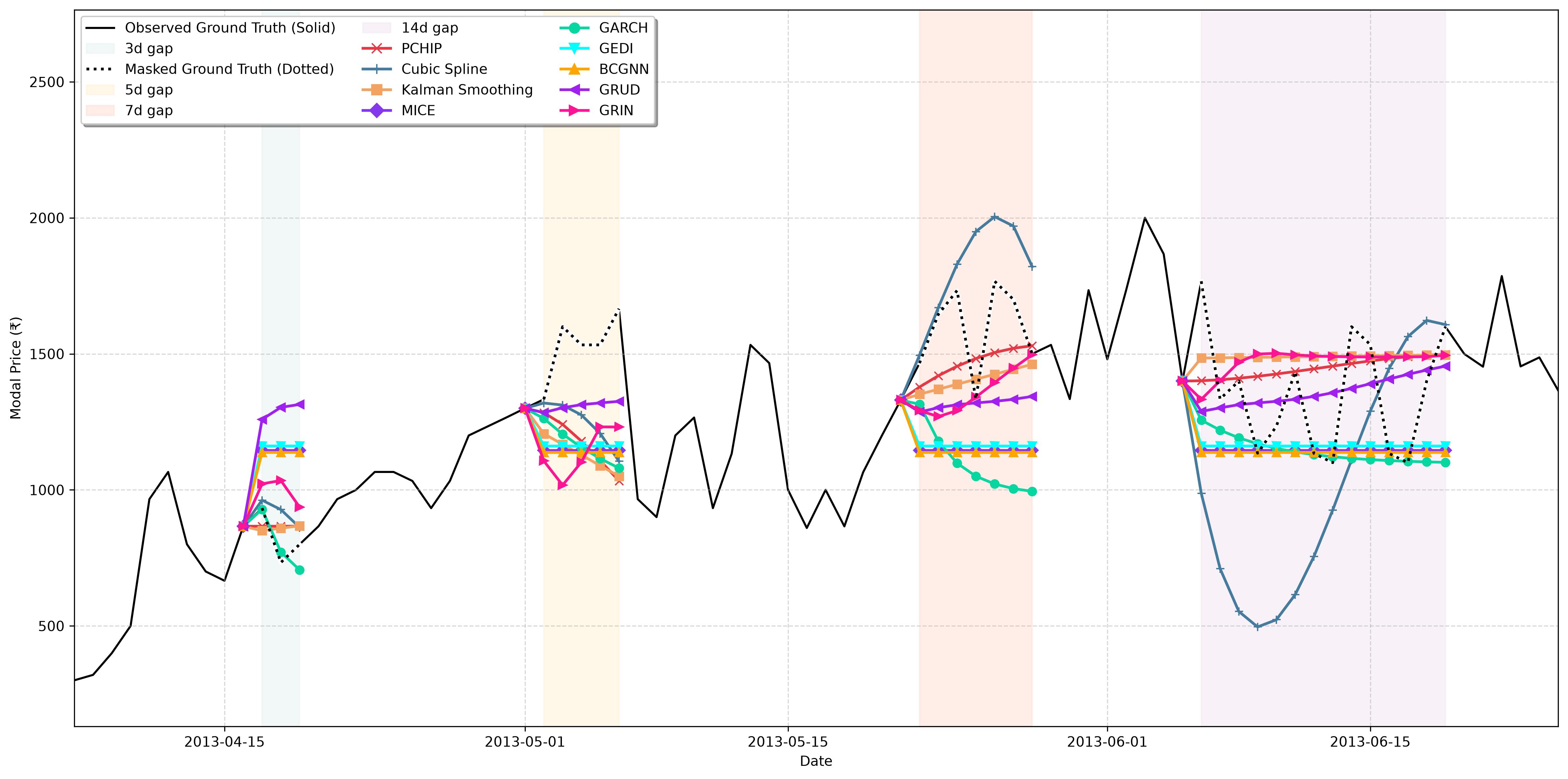}
    \caption{Visual comparison of imputation methods on artificially masked 3-, 5-, 7- and 14-day gaps.}
    \label{fig:Interpolation_Graph}
\end{figure}

Missing values due to non-reporting days and negative values require robust imputation to reconstruct the volatile price series. To determine the most effective approach, we conducted a block-masking experiment on high-density segments of the training set. Contiguous blocks of 3-, 5-, 7-, and 14-day gaps were artificially masked, temporarily hiding nearly 18\% of the ground-truth data. 
We then evaluated nine imputation strategies: PCHIP, Kalman Smoothing, GRIN, GARCH, Cubic Spline, GRU-D, GEDI, MICE, and BCGNN on their ability to reconstruct these artificial gaps. Performance was evaluated using Mean Absolute Error (MAE) and Root Mean Squared Error (RMSE) against the hidden ground truth (Table~\ref{tab:imputation_metrics}, Figure~\ref{fig:Interpolation_Graph}). PCHIP achieved the lowest error (MAE = 205.0, RMSE = 233.5), outperforming both classical statistical methods (Kalman Smoothing, GARCH, Cubic Spline, MICE) and deep-learning-based imputation techniques (GRIN, GRU-D, GEDI, BCGNN).

\begin{table}[ht]
\centering
\small
\begin{tabular}{@{}lcc@{}}
\toprule
\textbf{Method} & \textbf{MAE} & \textbf{RMSE} \\
\midrule
\textbf{PCHIP} & \textbf{205.0} & \textbf{233.5} \\
Kalman Smoothing & 229.9 & 255.4 \\
GRIN & 269.3 & 315.1 \\
GARCH & 281.7 & 322.3 \\
Cubic Spline & 272.9 & 324.5 \\
GRUD & 330.2 & 358.9 \\
GEDI & 341.2 & 370.7 \\
MICE & 345.3 & 375.8 \\
BCGNN & 355.4 & 386.7 \\
\bottomrule
\end{tabular}
\caption{Imputation validation metrics on artificially masked gaps (Rs./quintal).}
\label{tab:imputation_metrics}
\end{table}

\begin{figure}[ht]
    \centering
    \includegraphics[width=0.8\linewidth]{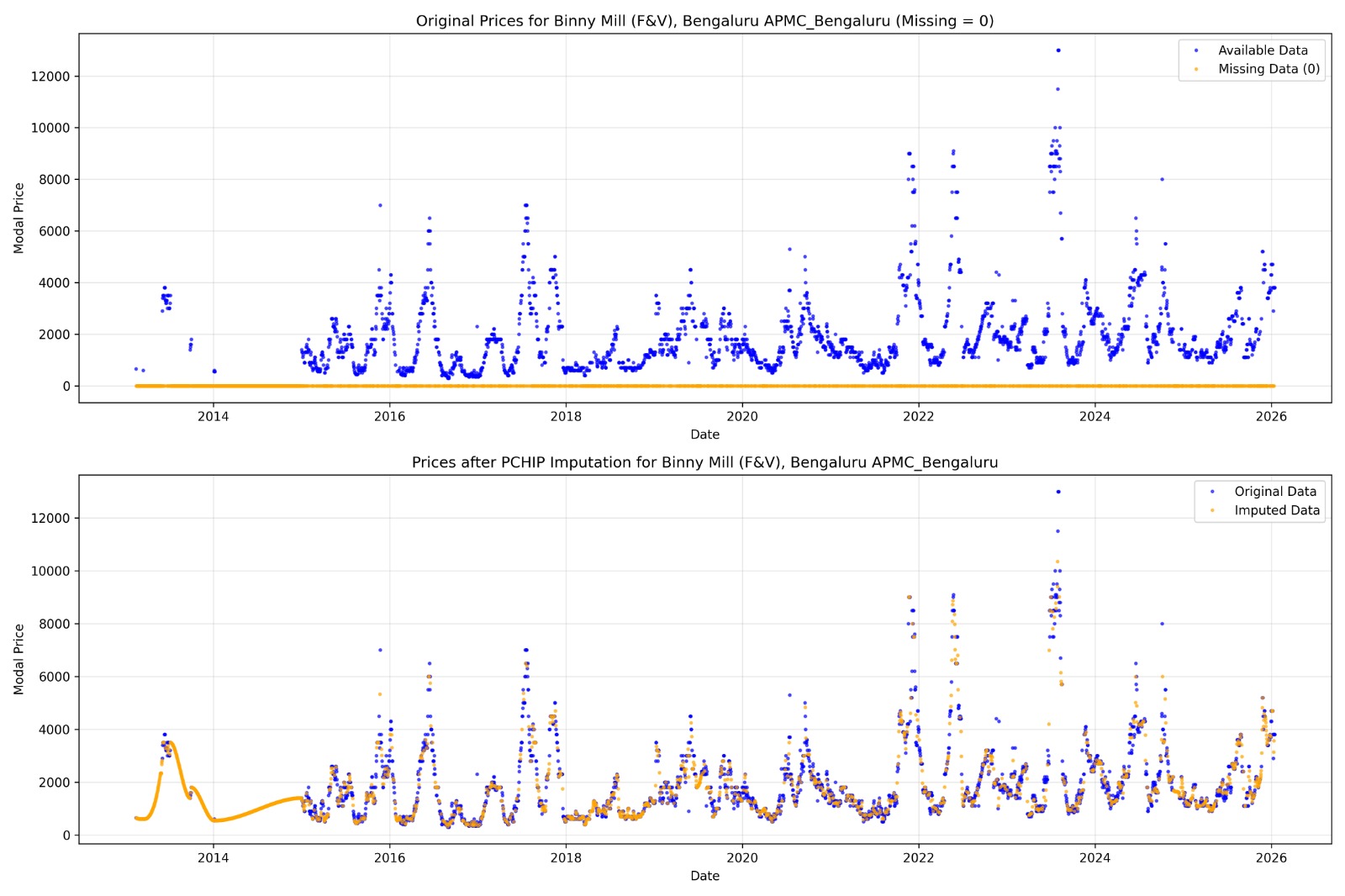}
    \caption{Market-level view of the Binny-Mill dataset before and after PCHIP imputation.}
    \label{fig:Kalman_Macro}
\end{figure}

Having benchmarked these techniques, we selected PCHIP for the full pipeline. Beyond its empirical performance, PCHIP is shape-preserving by construction. Unlike a plain cubic spline, it does not overshoot or oscillate beyond the range defined by the data points bracketing a gap. This property proves particularly valuable for the subsequent outlier-validation step, since it substantially limits the extent to which interpolation alone can produce implausible values. PCHIP was applied across the entire historical sequence to impute all missing values, including gaps from non-reporting days as well as those introduced by degenerate-value removal and Outlier Detection I. Figure~\ref{fig:Kalman_Macro} shows the before-and-after effect of this step for the Binny Mill market. Gaps of this kind are common: the raw Kolar market series, for instance, has 1320 missing days against 2799 available days.

\paragraph{Outlier Detection II:}

Imputation itself can introduce artifacts, particularly across longer gaps where interpolation may bridge two dissimilar price regimes with an implausible intermediate trajectory. We therefore applied a secondary validation specifically to the newly imputed values, combining a historical range check with a transition-plausibility check.

\textit{Range check.} For each imputed point $\hat{p}_i$ in market $m$, we require

\begin{equation}
    p_{\min}(m) \leq \hat{p}_i \leq p_{\max}(m)
    \label{eq:range_check}
\end{equation}

\noindent where $p_{\min}(m)$ and $p_{\max}(m)$ denote the minimum and maximum prices observed for market $m$ after Outlier Detection I. This bound is intentionally loose so values remain within the market's historically demonstrated range.

\textit{Rate-of-change check.} We additionally screen for spurious peak-to-dip or dip-to-peak artifacts within the imputed span. The day-over-day change is defined as
 
\begin{equation}
    \Delta_i = \left| \frac{\hat{p}_i - \hat{p}_{i-1}}{\hat{p}_{i-1}} \right|
    \label{eq:rate_of_change}
\end{equation}
 
\noindent and $\Delta_{\max}(m)$ is the largest day-over-day absolute percentage change observed historically in market $m$'s cleaned (non-imputed) series. An imputed point $\hat{p}_i$ was flagged if both $\Delta_i > \Delta_{\max}(m)$ and $\Delta_{i+1} > \Delta_{\max}(m)$ with the sign of change reversing between the two steps, indicating a sharp reversal rather than a sustained directional move. Since $\Delta_i$ reflects the transition into $\hat p_i$ and $\Delta_{i+1}$ reflects the transition out of $\hat p_i$, a flagged reversal implicates $\hat p_i$ itself as the pivot of the anomaly, while its neighbors $\hat p_{i-1}$ and $\hat p_{i+1}$ are each consistent with only one of the two large transitions and are not flagged. This targets spurious spike or trough artifacts specifically, while allowing genuine steep but monotonic price movements to remain.
 
Only the pivot point $\hat{p}_{i} $ was reverted to missing under this check; its neighbors were left unchanged. In cases where a contiguous run of imputed points each satisfied the flagging condition, every such pivot point was independently reverted. Imputed values failing either the range check or the rate-of-change check were reverted to missing.

\paragraph{Re-imputation:}
Points that were reverted to missing by Outlier Detection II were refilled with a second application of PCHIP. A single re-imputation pass was applied, with no iterative re-validation.

\paragraph{Normalization and Splits:}
The preprocessed time series for each market were chronologically partitioned into training, validation, and test subsets. For each crop-state combination, the split was defined as training (2014-01-01 to 2022-12-31), validation (2023-01-01 to 2023-12-31), and test (2024-01-01 to 2025-12-31).

Following the split, prices are transformed with $\log(1+y)$ before training, and each model normalizes its input windows with reversible instance normalization (RevIN), so no statistics are computed from the validation or test periods. Forecasts are transformed back to the original scale before evaluation. In contrast, the foundation models receive the raw price series directly in zero-shot evaluation.

\subsection{Dataset Coverage and Volatility}
\label{sec:coverage_volatility}

Table~\ref{tab:volatility_comparison} reports the coefficient of variation (CV), daily volatility, kurtosis, and skew for each of the 20 crop-state combinations to characterize the difficulty of the benchmark and motivate why classical stationarity assumptions are unlikely to hold. Tomato, Onion, and Potato are the most volatile by CV, consistent with their reputation in Indian policy discourse. All combinations are positively skewed and most show positive excess kurtosis, indicating frequent sharp upward price spikes. The exceptions are Arecanut, Maize, and Paddy (West Bengal), which have light tails, and Groundnut, which is close to zero. 
% The high daily volatility of Cotton--Gujarat stems from two markets that record prices of Rs.~1 per quintal in 2013--2014, towards which the imputed values are interpolated; these values lie in the training period and do not affect the test window. Across all combinations, only 217 daily values (about 0.01\%) fall below 10\% of their market's median price, and we flag them in the released data.

\begin{table}[ht]
    \centering
    
    \small
    \begin{tabular}{@{}llcccc@{}}
        \toprule
        \textbf{Crop} &
        \textbf{State} &
        \textbf{CV (\%)} &
        \textbf{Daily Std (\%)} &
        \textbf{Kurtosis} &
        \textbf{Skew} \\
        \midrule
        Tomato & Karnataka & 81.67 & 21.60 & 10.31 & 2.58 \\
        Tomato & Uttar Pradesh & 62.23 & 8.58 & 5.92 & 1.90 \\
        Tomato & Madhya Pradesh & 75.08 & 18.64 & 14.80 & 2.87 \\
        Onion & Maharashtra & 67.66 & 10.89 & 5.09 & 1.81 \\
        Onion & Madhya Pradesh & 66.41 & 14.68 & 4.11 & 1.84 \\
        Potato & West Bengal & 49.66 & 6.19 & 1.24 & 1.00 \\
        Potato & Uttar Pradesh & 48.23 & 7.66 & 2.18 & 1.28 \\
        Arecanut & Kerala & 33.28 & 8.74 & -0.62 & 0.43 \\
        Arecanut & Karnataka & 39.72 & 2.97 & -0.79 & 0.31 \\
        Bengal Gram & Maharashtra & 30.15 & 5.19 & 2.31 & 1.02 \\
        Bengal Gram & Rajasthan & 28.85 & 4.24 & 3.20 & 1.18 \\
        Bengal Gram & Madhya Pradesh & 32.56 & 6.18 & 4.51 & 1.49 \\
        Cotton & Gujarat & 29.29 & 139.00 & 1.30 & 0.63 \\
        Soyabean & Rajasthan & 28.48 & 3.77 & 3.40 & 1.68 \\
        Soyabean & Maharashtra & 27.72 & 2.99 & 2.68 & 1.52 \\
        Soyabean & Madhya Pradesh & 28.25 & 5.72 & 3.30 & 1.62 \\
        Maize & Madhya Pradesh & 26.07 & 7.97 & -0.54 & 0.62 \\
        Groundnut & Gujarat & 23.87 & 4.62 & 0.01 & 0.45 \\
        Paddy & West Bengal & 21.82 & 4.46 & -0.42 & 0.09 \\
        Paddy & Uttar Pradesh & 19.76 & 3.22 & 1.56 & 0.61 \\
        \midrule
        \multicolumn{2}{l}{\textbf{Average (Agri Datasets)}}
        & \textbf{41.04}
        & \textbf{14.36}
        & \textbf{3.18}
        & \textbf{1.25} \\
        \bottomrule
    \end{tabular}
    \caption{Statistical volatility of the 20 crop--state combinations.}
    \label{tab:volatility_comparison}
\end{table}

\newpage
\section{EXPERIMENTAL SETUP}
\label{sec:setup}

This section describes the cross-market forecasting setup, the training protocol, the evaluation strategy, and the metrics used to score forecasts. It then introduces the three groups of models we benchmark: five deep learning architectures, seven time series foundation models, and four classical baselines.

\subsection{Cross-Market Setting}

For each crop--state combination, we train a separate model on the price histories of the $M$ markets in that state. This allows the model to exploit shared temporal patterns and latent price correlations across geographically proximate markets rather than treating each market in isolation. 

At forecast origin $t$, the model receives the concatenated price sequences $\mathbf{P}_{t-L:t}^{(1:M)} \in \mathbb{R}^{M \times L}$ spanning a lookback window of length $L$, and produces forecasts $\hat{\mathbf{P}}_{t:t+H}^{(1:M)} \in \mathbb{R}^{M \times H}$ for all $M$ markets simultaneously over horizon $H$:
\begin{equation}
    \hat{\mathbf{P}}_{t:t+H}^{(1:M)} = \mathcal{F}_{\theta}(\mathbf{P}_{t-L:t}^{(1:M)}).
\end{equation}

\begin{figure}[H]
    \centering
    \includegraphics[width=0.9\linewidth,height=0.4\textheight,keepaspectratio]{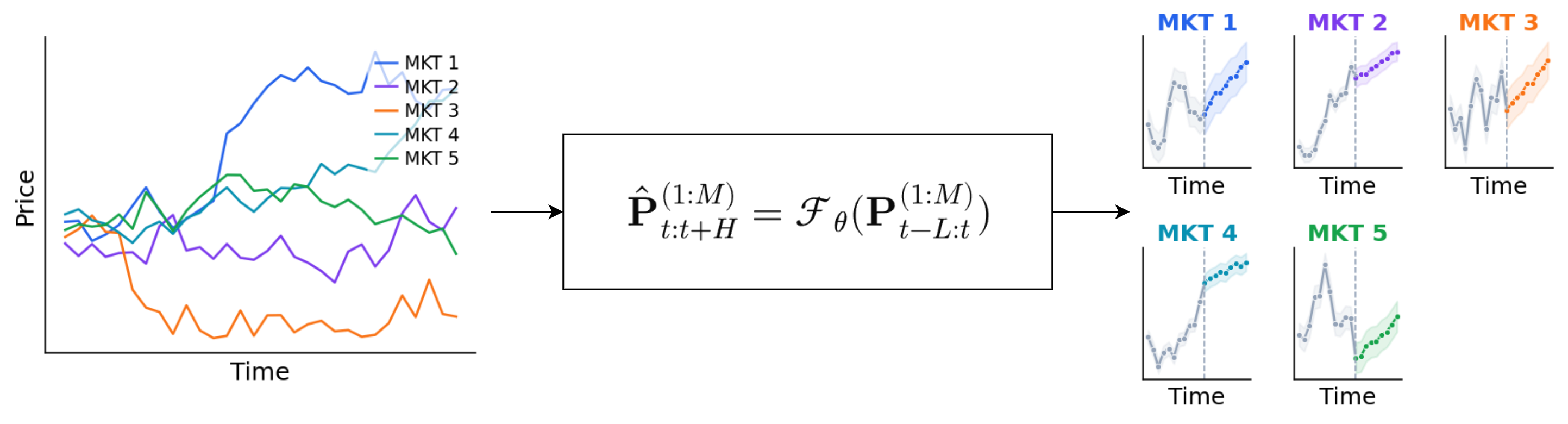}
    \caption{Cross-market forecasting setup.}
    \label{fig:my_diagram}
\end{figure}

\subsection{Training Protocol}

The trained models are fitted, validated, and tested on the chronological splits described in Section~\ref{sec:data}, and all of them are trained with the mean squared error (MSE) loss. The foundation models are evaluated zero-shot and are not trained. The trained models use a lookback of $L=96$ days and the foundation models a context of 512 days, the standard input length for each model family. All models use direct multi-step forecasting with $H\in\{7,15,30,60,120\}$ days, where 7, 15, and 30 days are treated as short-term horizons and 60 and 120 days as long-term horizons.

Every trained model uses the same hyperparameters across all crop--state combinations: AdamW optimizer, learning rate $10^{-3}$, weight decay $10^{-4}$, batch size 32, at most 20 epochs, $d_{\text{model}}=64$, $d_{\text{ff}}=128$, 4 attention heads, 2 encoder layers, dropout 0.1, and RevIN normalization. The exceptions are iTransformer, which uses a batch size of 2, and xLSTM-Mixer, which uses $d_{\text{model}}=256$. No per-combination hyperparameter tuning is performed.

\subsection{Evaluation Strategy}
\label{sec:eval_strategy}

We assess forecasts under two protocols, \emph{all-days} and \emph{$H$-day} evaluation. Both use the same trained models and the same rolling-origin backtest, in which the forecast origin is advanced one day at a time. They differ only in which forecast steps are scored. For both protocols, the scored target dates are those from 2024-01-01 to 2025-12-31, denoted $\mathcal{T}_{\text{test}}$, and these are the same for the trained models, the foundation models, and the baselines.

Let $y_{m,t}$ denote the observed price of market $m$ on day $t$, and let $\hat y^{(k)}_{m,t}$ denote the forecast of $y_{m,t}$ issued $k$ days ahead, i.e.\ the $k$-th step of the forecast made at origin $t-k$, with $k\in\{1,\dots,H\}$. Since origins are one day apart, each target date $t$ is predicted $H$ times, at leads $1,\dots,H$.

\paragraph{H-day evaluation.}
Under $H$-day evaluation, only the final step $k=H$ of each forecast is scored, which gives one daily series of $H$-day-ahead forecasts per market:
\begin{equation}
    \hat y^{(H)}_{m,t}, \qquad t \in \mathcal{T}_{\text{test}},
    \label{eq:hstep}
\end{equation}
which is compared with the observed price $y_{m,t}$. This matches how forecasts are used in policy and market-intervention settings, where the question is not how accurate forecasts are on average over the next $H$ days, but what the price will be exactly $H$ days from now. It also allows direct visual inspection: for each forecast horizon $H$, we plot the observed price against the $H$-day-ahead forecast over the full test window.

\paragraph{All-days evaluation.}
Under all-days evaluation, every step of every forecast window is scored, so each target date contributes $H$ errors, one per lead $k=1,\dots,H$, and these are pooled into a single number. This is the convention followed by most of the deep forecasting literature, so it makes our results comparable to prior work. However, it mixes errors from short and long leads and therefore does not describe accuracy at any particular lead.

% Unless stated otherwise, all results in this paper use $H$-day evaluation, and all-days results are reported separately for comparison with prior work.

\subsection{Evaluation Metrics}
\label{sec:metrics}

All metrics are defined over a set of evaluation points $\mathcal{E}$, where each point is a triple $e=(m,t,k)$ of market, target date, and lead. The two protocols differ only in this set:
\begin{align}
    \mathcal{E}_{h}   &= \{(m,t,h) : m \in \text{markets},\ t \in \mathcal{T}_{\text{test}}\}, \label{eq:E_h}\\
    \mathcal{E}_{\text{all}} &= \{(m,t,k) : m \in \text{markets},\ t \in \mathcal{T}_{\text{test}},\ k=1,\dots,H\}. \label{eq:E_all}
\end{align}
Let $N=\lvert\mathcal{E}\rvert$. For a point $e=(m,t,k)$, write $y_e = y_{m,t}$ for the observed price, $\hat y_e=\hat y^{(k)}_{m,t}$ for the forecast issued $k$ days ahead, $\tilde y_e = y_{m,t-k}$ for the $k$-step persistence (naive) forecast, and $\bar y = \frac{1}{N}\sum_{e\in\mathcal{E}} y_e$ for the mean of the targets. Every metric below is computed on $\mathcal{E}_h$ for $h$-day evaluation and on $\mathcal{E}_{\text{all}}$ for all-days evaluation, with the same formula. All metrics are computed in the original price units (Rs.\ per quintal) after inverting the $\log(1+y)$ transform and the RevIN normalization. They are computed on the same target dates for every model and the lagged value $y_{m,t-k}$ is taken from the full price series.

\paragraph{Mean Absolute Error (MAE).}
The average absolute deviation between forecast and target, in price units:
\begin{equation}
    \text{MAE} = \frac{1}{N}\sum_{e\in\mathcal{E}} \lvert y_e - \hat y_e\rvert .
    \label{eq:mae}
\end{equation}
MAE is easy to interpret and treats all errors linearly, so it is less sensitive to price spikes than RMSE.

\paragraph{Root Mean Squared Error (RMSE).}
The square root of the average squared error, also in price units:
\begin{equation}
    \text{RMSE} = \sqrt{\frac{1}{N}\sum_{e\in\mathcal{E}} \left(y_e - \hat y_e\right)^2} .
    \label{eq:rmse}
\end{equation}
Because errors are squared, RMSE penalizes large misses disproportionately, which matters for volatile crops such as tomato and onion, where price spikes are common.

\paragraph{Mean Absolute Percentage Error (MAPE).}
The average absolute error relative to the observed price, in percent:
\begin{equation}
    \text{MAPE} = \frac{100}{N}\sum_{e\in\mathcal{E}} \left\lvert \frac{y_e - \hat y_e}{y_e} \right\rvert .
    \label{eq:mape}
\end{equation}
MAPE is scale-free and therefore comparable across crops and states with very different price levels. 

\paragraph{Coefficient of determination ($R^2$).}
The share of target variance explained by the forecast, pooled over all markets in $\mathcal{E}$:
\begin{equation}
    R^2 = 1 - \frac{\sum_{e\in\mathcal{E}} \left(y_e - \hat y_e\right)^2}{\sum_{e\in\mathcal{E}} \left(y_e - \bar y\right)^2} .
    \label{eq:r2}
\end{equation}
$R^2=1$ indicates a perfect forecast, $R^2=0$ a forecast no better than predicting the mean $\bar y$, and $R^2<0$ a forecast worse than that.

\paragraph{Mean Absolute Scaled Error (MASE).}
MASE scales the model's absolute error by that of the persistence forecast $\tilde y_e = y_{m,t-k}$ at the same lead and on the same evaluation points~\citep{hyndman2006another}:
\begin{equation}
    \text{MASE} = \frac{\sum_{e\in\mathcal{E}} \lvert y_e - \hat y_e\rvert}{\sum_{e\in\mathcal{E}} \lvert y_e - \tilde y_e\rvert} .
    \label{eq:mase}
\end{equation}
For $h$-day evaluation this reduces to $\text{MASE}_h$, whose denominator is the $h$-day persistence error. For all-days evaluation the denominator pools the persistence errors over all leads, so each lead is scaled by its own naive forecast. $\text{MASE}<1$ means the model beats persistence, and $\text{MASE}=1$ means it matches it.

\subsection{Deep Learning Models}
\label{sec:dl_models}

We benchmark five deep learning architectures spanning distinct paradigms: transformer-based (PatchTST, iTransformer), decomposition-based (N-BEATS), recurrent (xLSTM-Mixer), and convolutional (TimesNet). They differ substantially in how they encode temporal structure and cross-market dependence, which is central to our setting, since each model is trained jointly on the $M$ markets of a crop--state combination. Table~\ref{tab:model_summary} summarizes each model's core mechanism.

\begin{table}[ht]
\centering
\small
\begin{tabular}{@{}p{3cm}p{10cm}@{}}
\toprule
\textbf{Model} & \textbf{Core Mechanism} \\
\midrule
PatchTST &
Segments each market's series into patches, tokenizes them, and passes them through a channel-independent Transformer encoder. \\
\addlinespace
iTransformer &
Embeds each market's full lookback window as a single token; attention operates across market tokens. \\
\addlinespace
N-BEATS &
Stacks fully connected blocks with doubly residual stacking, decomposing each series into forecast and backcast components. \\
\addlinespace
xLSTM-Mixer &
Alternates extended-LSTM temporal mixing with feed-forward channel mixing across markets. \\
\addlinespace
TimesNet &
Reshapes each series into 2D tensors via FFT-detected periods, processed with 2D convolutions. \\
\bottomrule
\end{tabular}
\caption{Summary of benchmarked deep learning architectures.}
\label{tab:model_summary}
\end{table}

These architectures span channel-independent designs (PatchTST, N-BEATS), which forecast each market from its own history but share parameters across markets, and channel-mixing designs (iTransformer, xLSTM-Mixer, TimesNet), which model cross-market correlations through their input embeddings or mixing layers. 
% All five are trained with the protocol of Section~\ref{sec:setup}.

\subsection{Foundation Models}
\label{sec:fm}
We additionally report seven time series foundation models evaluated zero-shot, spanning encoder-only (Chronos-2), decoder-only (Moirai 2.0, TimesFM-2.5, Toto 2.0), sparse mixture-of-experts (Timer-S1), recurrent (TiRex-2), and causal patch-based (Timestral) designs. Each is pretrained on large, largely non-agricultural corpora and applied directly to the APMC price series without fine-tuning. Table~\ref{tab:fm_summary} summarizes them.
\begin{table}[ht]
\centering
\small
\begin{tabular}{@{}p{2cm}p{1cm}p{10cm}@{}}
\toprule
\textbf{Model} & \textbf{Size} & \textbf{Core Mechanism} \\
\midrule
Chronos-2 & 120M &
Encoder-only transformer alternating time and group attention for in-context multivariate, covariate-informed forecasting. \\
\addlinespace
Moirai 2.0 & 11.4M &
Decoder-only transformer with fixed-length patching, quantile loss, and multi-token prediction to limit long-horizon error accumulation. \\
\addlinespace
Timer-S1 & 8.3B &
Decoder-only sparse MoE (TimeMoE blocks) with Serial-Token Prediction (TimeSTP) for multi-step forecasts without rolling autoregression. \\
\addlinespace
TimesFM-2.5 & 200M &
Decoder-only patch-based transformer with 16K-token context and an optional quantile head for probabilistic forecasts. \\
\addlinespace
Timestral & 209M &
Causal patch-based transformer forecasting from separate prediction tokens, with a head of 21 non-crossing quantiles per time step. \\
\addlinespace
TiRex-2 & 82.5M &
Recurrent xLSTM combining a bidirectional time mixer with an asymmetric variate mixer; supports covariates with constant-cost streaming inference. \\
\addlinespace
Toto 2.0 & 2.5B &
Decoder-only transformer alternating time- and variate-axis attention, with contiguous patch masking, a quantile head, and u-$\mu$P training. \\
\bottomrule
\end{tabular}
\caption{Summary of evaluated time series foundation models.}
\label{tab:fm_summary}
\end{table}

\subsection{Classical Baselines}
\label{sec:baselines}

We complement the deep and foundation models with three classical baseline models.

\paragraph{Linear.} A ridge regression of the $h$-day change in log price on (i) the price level at the forecast origin relative to its trailing 90- and 365-day means, and (ii) two harmonics of the target day of year, which encode annual seasonality.

\paragraph{Gradient boosting.} A histogram-based gradient-boosted regression tree ensemble on the same features, augmented with 7- and 30-day momentum and the market identity. This allows non-linear interactions between price level, momentum, and season, and lets a single model be shared across the markets of a state.

For both models, the ridge penalty and the number of boosting iterations are selected on the 2023 validation targets, after which the model is refitted on all targets up to 2023-12-31. A separate model is fitted for each horizon $h$.

\paragraph{DLinear.} DLinear~\citep{zeng2023transformers} was proposed as a deliberately simple baseline against Transformer-based forecasters. The input window is decomposed into a trend component, obtained with a moving average, and a remainder (seasonal) component, obtained as the difference between the window and its trend. Each component is mapped from the lookback window to the forecast horizon by its own single linear layer, and the two outputs are summed to give the forecast. 

\paragraph{Seasonal naive.} 
Seasonal naive predicts the price of the same day one year earlier, $\hat y_t = y_{t-365}$.

% \subsection{Classical Baselines}
% \label{sec:baselines}

% We report four classic baselines.
% 

% \emph{Gradient boosting} is a histogram gradient-boosted regression tree ensemble on the same features plus 7- and 30-day momentum and the market identity.
% For both, the ridge penalty and the number of boosting iterations are chosen on the 2023 validation targets, and the model is then refitted on all targets up to 2023-12-31.
% \emph{DLinear}~\citep{zeng2023transformers} needs to be explained here.

\section{RESULTS}
\label{sec:benchmark}

This section evaluates all models on the test window and is organised in three parts. First we examine three representative crop-state combinations covering Tomato, Onion and Bengalgram crops. Second we rank models per crop, aggregating over the states of each crop, to show how the benefit of each model family varies with the nature of the price series. Finally we ablate the training loss function for the five trained architectures.

Unless stated otherwise, results follow the all-days protocol. Results under the $h$-day protocol are given in the appendix. Trained models use the MSE loss, and foundation models are evaluated zero-shot.

\subsection{Representative Crop--State Results}
Tables~\ref{tab:rep_Madhya_Pradesh_Onion_allstep}, \ref{tab:rep_Maharashtra_Bengal_Gram_Gram__Whole__allstep} and \ref{tab:rep_tomato_madhya_pradesh_2008_2026_allstep} report RMSE, MAPE and MASE for three representative crop--state combinations under all-days evaluation. All 20 crop-state combinations are reported in Appendix~\ref{sec:appendix}.

\begin{table}[!htbp]
\centering
\caption{Results for Onion -- Madhya Pradesh (MSE loss, all-days evaluation).}
\label{tab:rep_Madhya_Pradesh_Onion_allstep}
\scriptsize
\setlength{\tabcolsep}{1.5pt}
\renewcommand{\arraystretch}{0.92}
\begin{tabular*}{\textwidth}{@{\extracolsep{\fill}}l *{15}{c}@{}}
\toprule
 & \multicolumn{3}{c}{\textbf{7-day}} & \multicolumn{3}{c}{\textbf{15-day}} & \multicolumn{3}{c}{\textbf{30-day}} & \multicolumn{3}{c}{\textbf{60-day}} & \multicolumn{3}{c}{\textbf{120-day}} \\
\cmidrule(lr){2-4} \cmidrule(lr){5-7} \cmidrule(lr){8-10} \cmidrule(lr){11-13} \cmidrule(lr){14-16}
\textbf{Model} & RMSE & MAPE & MASE & RMSE & MAPE & MASE & RMSE & MAPE & MASE & RMSE & MAPE & MASE & RMSE & MAPE & MASE \\
\midrule
xLSTM-Mixer & 40.31 & 0.015 & 1.56 & 58.11 & 0.026 & 2.00 & 66.57 & 0.032 & 1.57 & 75.33 & 0.039 & 1.23 & 98.62 & 0.064 & 1.09 \\
TimesNet & 65.04 & 0.022 & 2.47 & 87.23 & 0.028 & 2.29 & 132.9 & 0.044 & 2.35 & 99.94 & 0.045 & 1.45 & 156.4 & 0.094 & 1.65 \\
DLinear & 55.62 & 0.027 & 2.85 & 80.73 & 0.043 & 3.27 & 78.70 & 0.047 & 2.36 & 107.7 & 0.078 & 2.50 & 194.6 & 0.154 & 2.77 \\
N-BEATS & 46.00 & 0.025 & 2.63 & 57.73 & 0.029 & 2.27 & 73.81 & 0.053 & 2.46 & 152.4 & 0.131 & 4.06 & 177.7 & 0.163 & 2.64 \\
iTransformer & 96.68 & 0.046 & 4.94 & 92.88 & 0.044 & 3.53 & 90.28 & 0.048 & 2.52 & 100.9 & 0.060 & 1.89 & 140.7 & 0.094 & 1.61 \\
PatchTST & 72.38 & 0.042 & 5.17 & 59.66 & 0.040 & 2.88 & 165.2 & 0.085 & 5.45 & 130.0 & 0.079 & 2.73 & 193.4 & 0.150 & 2.64 \\
Linear (level + season) & 66.10 & 0.033 & 4.13 & 88.57 & 0.048 & 4.22 & 128.8 & 0.074 & 4.25 & 195.8 & 0.113 & 4.10 & 267.2 & 0.159 & 3.24 \\
Gradient boosting & 69.52 & 0.029 & 3.73 & 105.2 & 0.043 & 3.96 & 160.6 & 0.072 & 4.43 & 252.4 & 0.120 & 4.59 & 293.0 & 0.161 & 3.41 \\
Seasonal naive & 696.1 & 0.442 & 45.52 & 699.5 & 0.445 & 32.97 & 706.4 & 0.454 & 22.39 & 721.4 & 0.468 & 14.42 & 764.4 & 0.505 & 8.74 \\
% Naive (persistence) & 35.63 & 0.009 & 1.00 & 41.21 & 0.013 & 1.00 & 50.03 & 0.020 & 1.00 & 64.02 & 0.032 & 1.00 & 95.14 & 0.058 & 1.00 \\
\midrule
\multicolumn{16}{@{}l}{\textit{foundation models}} \\
\textbf{Toto 2.0} & \textbf{34.61} & \textbf{0.007} & \textbf{0.75} & \textbf{38.30} & \textbf{0.008} & \textbf{0.63} & \textbf{44.28} & \textbf{0.011} & \textbf{0.53} & \textbf{52.08} & \textbf{0.015} & \textbf{0.45} & \textbf{56.33} & \textbf{0.020} & \textbf{0.35} \\
Timestral & 46.45 & 0.012 & 0.77 & 52.01 & 0.014 & 0.67 & 58.82 & 0.018 & 0.57 & 66.70 & 0.024 & 0.50 & 70.55 & 0.033 & 0.44 \\
TimesFM-2.5 & 37.25 & 0.008 & 0.87 & 43.14 & 0.010 & 0.75 & 53.37 & 0.015 & 0.71 & 65.28 & 0.022 & 0.64 & 62.01 & 0.026 & 0.44 \\
TiRex-2 & 36.42 & 0.009 & 0.95 & 40.78 & 0.010 & 0.80 & 47.18 & 0.014 & 0.68 & 56.91 & 0.020 & 0.63 & 60.82 & 0.027 & 0.48 \\
Chronos-2 & 37.81 & 0.010 & 1.02 & 41.37 & 0.011 & 0.86 & 51.68 & 0.016 & 0.80 & 64.50 & 0.025 & 0.78 & 93.78 & 0.043 & 0.82 \\
Timer-S1 & 41.06 & 0.012 & 1.32 & 44.67 & 0.014 & 1.10 & 51.16 & 0.017 & 0.85 & 61.57 & 0.023 & 0.73 & 71.70 & 0.033 & 0.58 \\
Moirai 2.0 & 37.03 & 0.011 & 1.19 & 42.29 & 0.013 & 1.06 & 50.03 & 0.018 & 0.94 & 62.70 & 0.027 & 0.88 & 82.93 & 0.045 & 0.82 \\
\bottomrule
\end{tabular*}
\end{table}

\begin{table}[!htbp]
\centering
\caption{Results for Bengal Gram -- Maharashtra (MSE loss, all-days evaluation).}
\label{tab:rep_Maharashtra_Bengal_Gram_Gram__Whole__allstep}
\scriptsize
\setlength{\tabcolsep}{1.5pt}
\renewcommand{\arraystretch}{0.92}
\begin{tabular*}{\textwidth}{@{\extracolsep{\fill}}l *{15}{c}@{}}
\toprule
 & \multicolumn{3}{c}{\textbf{7-day}} & \multicolumn{3}{c}{\textbf{15-day}} & \multicolumn{3}{c}{\textbf{30-day}} & \multicolumn{3}{c}{\textbf{60-day}} & \multicolumn{3}{c}{\textbf{120-day}} \\
\cmidrule(lr){2-4} \cmidrule(lr){5-7} \cmidrule(lr){8-10} \cmidrule(lr){11-13} \cmidrule(lr){14-16}
\textbf{Model} & RMSE & MAPE & MASE & RMSE & MAPE & MASE & RMSE & MAPE & MASE & RMSE & MAPE & MASE & RMSE & MAPE & MASE \\
\midrule
xLSTM-Mixer & 281.5 & 0.026 & 1.13 & 310.2 & 0.030 & 1.10 & 354.2 & 0.037 & 1.12 & 391.8 & 0.041 & 1.04 & 519.0 & 0.063 & 1.13 \\
N-BEATS & 282.9 & 0.025 & 1.11 & 310.9 & 0.030 & 1.12 & 361.4 & 0.037 & 1.13 & 496.1 & 0.060 & 1.52 & 509.3 & 0.062 & 1.10 \\
Linear (level + season) & 291.5 & 0.028 & 1.26 & 327.7 & 0.034 & 1.32 & 379.9 & 0.042 & 1.35 & 445.8 & 0.052 & 1.39 & 578.5 & 0.075 & 1.43 \\
TimesNet & 311.8 & 0.031 & 1.35 & 336.7 & 0.035 & 1.28 & 461.9 & 0.050 & 1.51 & 492.4 & 0.054 & 1.36 & 621.0 & 0.077 & 1.36 \\
PatchTST & 355.9 & 0.042 & 1.84 & 326.8 & 0.033 & 1.25 & 409.0 & 0.047 & 1.50 & 466.9 & 0.055 & 1.44 & 497.4 & 0.059 & 1.10 \\
Gradient boosting & 279.7 & 0.025 & 1.12 & 325.2 & 0.034 & 1.27 & 413.6 & 0.047 & 1.47 & 602.0 & 0.067 & 1.77 & 731.8 & 0.085 & 1.60 \\
iTransformer & 401.7 & 0.044 & 1.95 & 417.7 & 0.046 & 1.73 & 447.3 & 0.050 & 1.53 & 521.9 & 0.061 & 1.55 & 618.6 & 0.078 & 1.43 \\
DLinear & 410.3 & 0.046 & 2.03 & 428.3 & 0.048 & 1.81 & 469.0 & 0.055 & 1.67 & 505.5 & 0.059 & 1.50 & 614.6 & 0.078 & 1.39 \\
Seasonal naive & 1091.3 & 0.149 & 6.76 & 1100.1 & 0.151 & 5.81 & 1117.1 & 0.153 & 4.83 & 1138.3 & 0.156 & 4.09 & 1165.5 & 0.156 & 2.94 \\
% \textbf{Naive (persistence)} & 275.4 & 0.023 & 1.00 & 297.2 & \textbf{0.027} & \textbf{1.00} & \textbf{333.5} & \textbf{0.033} & \textbf{1.00} & \textbf{377.1} & \textbf{0.039} & \textbf{1.00} & \textbf{466.6} & \textbf{0.055} & \textbf{1.00} \\
\midrule
\multicolumn{16}{@{}l}{\textit{foundation models}} \\
Toto 2.0 & \textbf{262.5} & \textbf{0.022} & \textbf{0.94} & \textbf{295.3} & \textbf{0.027} & \textbf{1.00} & 339.9 & 0.034 & 1.03 & 389.9 & 0.041 & 1.05 & 489.4 & 0.059 & 1.07 \\
Timestral & 271.8 & 0.023 & 0.96 & 303.0 & 0.028 & 1.02 & 345.1 & 0.035 & 1.06 & 408.3 & 0.044 & 1.09 & 500.9 & 0.058 & 1.12 \\
TiRex-2 & 269.5 & \textbf{0.022} & 0.97 & 302.6 & \textbf{0.027} & 1.02 & 349.6 & 0.035 & 1.06 & 407.5 & 0.043 & 1.10 & 523.1 & 0.063 & 1.14 \\
Moirai 2.0 & 269.0 & 0.023 & 1.00 & 302.3 & 0.028 & 1.04 & 350.2 & 0.035 & 1.07 & 410.7 & 0.044 & 1.12 & 524.9 & 0.062 & 1.13 \\
TimesFM-2.5 & 269.2 & 0.023 & 0.99 & 303.6 & 0.028 & 1.04 & 352.0 & 0.035 & 1.07 & 412.8 & 0.044 & 1.13 & 531.7 & 0.062 & 1.15 \\
Chronos-2 & 274.3 & 0.023 & 1.02 & 306.5 & 0.028 & 1.06 & 354.4 & 0.036 & 1.10 & 415.2 & 0.045 & 1.14 & 519.2 & 0.062 & 1.13 \\
Timer-S1 & 267.8 & 0.023 & 0.99 & 307.4 & 0.028 & 1.06 & 367.3 & 0.037 & 1.14 & 451.9 & 0.050 & 1.28 & 623.0 & 0.072 & 1.36 \\
\bottomrule
\end{tabular*}
\end{table}

\begin{table}[!htbp]
\centering
\caption{Results for Tomato -- Madhya Pradesh (MSE loss, all-days evaluation).}
\label{tab:rep_tomato_madhya_pradesh_2008_2026_allstep}
\scriptsize
\setlength{\tabcolsep}{1.5pt}
\renewcommand{\arraystretch}{0.92}
\begin{tabular*}{\textwidth}{@{\extracolsep{\fill}}l *{15}{c}@{}}
\toprule
 & \multicolumn{3}{c}{\textbf{7-day}} & \multicolumn{3}{c}{\textbf{15-day}} & \multicolumn{3}{c}{\textbf{30-day}} & \multicolumn{3}{c}{\textbf{60-day}} & \multicolumn{3}{c}{\textbf{120-day}} \\
\cmidrule(lr){2-4} \cmidrule(lr){5-7} \cmidrule(lr){8-10} \cmidrule(lr){11-13} \cmidrule(lr){14-16}
\textbf{Model} & RMSE & MAPE & MASE & RMSE & MAPE & MASE & RMSE & MAPE & MASE & RMSE & MAPE & MASE & RMSE & MAPE & MASE \\
\midrule
xLSTM-Mixer & 118.2 & 0.028 & 1.30 & 147.1 & 0.041 & 1.31 & 194.0 & 0.053 & 1.21 & 247.2 & 0.068 & 1.28 & 154.3 & 0.077 & 1.19 \\
DLinear & 141.1 & 0.039 & 1.75 & 184.3 & 0.056 & 1.79 & 217.1 & 0.064 & 1.43 & 265.7 & 0.077 & 1.44 & 172.9 & 0.121 & 1.83 \\
TimesNet & 173.1 & 0.054 & 2.24 & 188.6 & 0.059 & 1.81 & 254.1 & 0.076 & 1.65 & 278.2 & 0.079 & 1.44 & 173.5 & 0.114 & 1.62 \\
N-BEATS & 116.9 & 0.046 & 1.70 & 138.8 & 0.064 & 1.68 & 180.3 & 0.096 & 1.62 & 256.3 & 0.147 & 2.12 & 187.8 & 0.217 & 2.78 \\
iTransformer & 210.9 & 0.066 & 2.85 & 250.7 & 0.074 & 2.44 & 292.4 & 0.079 & 1.86 & 314.0 & 0.093 & 1.72 & 175.1 & 0.087 & 1.34 \\
Linear (level + season) & 118.2 & 0.069 & 2.41 & 156.2 & 0.103 & 2.60 & 217.1 & 0.162 & 2.65 & 320.0 & 0.267 & 3.33 & 374.7 & 0.393 & 4.96 \\
Gradient boosting & 125.4 & 0.057 & 2.21 & 159.5 & 0.091 & 2.40 & 227.2 & 0.155 & 2.64 & 340.4 & 0.282 & 3.49 & 447.0 & 0.463 & 5.75 \\
PatchTST & 135.7 & 0.059 & 2.49 & 171.8 & 0.094 & 2.63 & 205.4 & 0.136 & 2.25 & 303.5 & 0.302 & 3.33 & 385.2 & 0.515 & 5.85 \\
Seasonal naive & 1486.5 & 0.870 & 25.83 & 1502.5 & 0.884 & 19.30 & 1533.5 & 0.911 & 13.39 & 1603.0 & 0.976 & 11.25 & 1745.0 & 1.138 & 14.38 \\
% Naive (persistence) & \textbf{105.0} & 0.022 & 1.00 & \textbf{131.8} & 0.030 & 1.00 & \textbf{178.0} & 0.045 & 1.00 & \textbf{211.3} & 0.052 & 1.00 & \textbf{149.4} & 0.063 & 1.00 \\
\midrule
\multicolumn{16}{@{}l}{\textit{foundation models}} \\
\textbf{Toto 2.0} & 108.4 & \textbf{0.020} & \textbf{0.98} & 135.3 & \textbf{0.027} & \textbf{0.96} & 182.3 & \textbf{0.040} & \textbf{0.95} & 213.2 & \textbf{0.043} & \textbf{0.91} & 153.8 & \textbf{0.042} & \textbf{0.76} \\
Timestral & 134.3 & 0.030 & 1.00 & 167.3 & 0.039 & 0.98 & 221.0 & 0.055 & \textbf{0.95} & 308.8 & 0.084 & 0.96 & 398.7 & 0.124 & 1.04 \\
TiRex-2 & 111.9 & 0.023 & 1.08 & 140.4 & 0.031 & 1.06 & 186.5 & 0.045 & 1.02 & 223.6 & 0.051 & 1.02 & 154.5 & 0.059 & 0.97 \\
Moirai 2.0 & 122.6 & 0.027 & 1.26 & 159.3 & 0.037 & 1.26 & 216.0 & 0.053 & 1.20 & 245.7 & 0.062 & 1.17 & 166.5 & 0.076 & 1.14 \\
TimesFM-2.5 & 118.1 & 0.024 & 1.14 & 149.2 & 0.033 & 1.13 & 201.5 & 0.053 & 1.15 & 263.6 & 0.086 & 1.36 & 222.8 & 0.098 & 1.38 \\
Chronos-2 & 119.2 & 0.027 & 1.23 & 146.5 & 0.034 & 1.15 & 195.3 & 0.054 & 1.14 & 266.0 & 0.097 & 1.44 & 297.6 & 0.130 & 1.87 \\
Timer-S1 & 121.5 & 0.029 & 1.32 & 157.9 & 0.038 & 1.29 & 210.9 & 0.049 & 1.16 & 281.7 & 0.077 & 1.39 & 268.6 & 0.131 & 1.77 \\
\bottomrule
\end{tabular*}
\end{table}

\subsubsection*{Insights.}

\paragraph{Volatile crops.} On Onion and Tomato, foundation models clearly outperform trained models. On Onion, Toto~2.0 achieves the lowest RMSE at every horizon and a MASE below 1 throughout (0.75 to 0.35), against 1.09 or higher for every trained model. Its RMSE at 120 days is 56.3 versus 98.6 for the best trained model (xLSTM-Mixer), a 43\% reduction. On Tomato, Toto~2.0 has the lowest MAPE at every horizon and the only MASE below 1 at all horizons. The advantage is not uniform across foundation models: Chronos-2, Timer-S1 and TimesFM-2.5 degrade sharply at 120 days (RMSE 297.6, 268.6, 222.8 vs.\ 153.8 for Toto~2.0).

\paragraph{Stable crops.} On Bengal Gram, all model families lie close together. Toto~2.0 still has the lowest RMSE at every horizon, but its margin over the best alternative is only 1.6--6.1\%, and its MASE stays near 1 (0.94--1.07). Foundation models also lose ground as the horizon grows.

\paragraph{Takeaway.} Foundation models are consistently competitive, but their benefit scales with price volatility: large on Onion and Tomato, and marginal on Bengal Gram. No trained model matches the leading foundation models on any crop-state combination.

\subsection{Crop-Level Variation}
Table~\ref{tab:crop_top5_allstep} ranks the trained and foundation models per crop by mean MASE over the five horizons. Per-horizon MASE is averaged across the states of a crop, weighted by market count.

\begin{table}[!htbp]
\centering
\caption{Top-5 approaches per crop ranked by mean MASE over the five horizons under all-days evaluation (lower is better). The best approach per crop is in \textbf{bold}.}
\label{tab:crop_top5_allstep}
\scriptsize
\setlength{\tabcolsep}{3pt}
\begin{tabular}{@{}l ll ll ll ll ll@{}}
\toprule
\multirow{2}{*}{\textbf{Crop}} & \multicolumn{2}{c}{\textbf{1st}} & \multicolumn{2}{c}{\textbf{2nd}} & \multicolumn{2}{c}{\textbf{3rd}} & \multicolumn{2}{c}{\textbf{4th}} & \multicolumn{2}{c}{\textbf{5th}} \\
\cmidrule(lr){2-3} \cmidrule(lr){4-5} \cmidrule(lr){6-7} \cmidrule(lr){8-9} \cmidrule(l){10-11}
& \textit{Model} & \textit{MASE} & \textit{Model} & \textit{MASE} & \textit{Model} & \textit{MASE} & \textit{Model} & \textit{MASE} & \textit{Model} & \textit{MASE} \\
\midrule
Onion & \textbf{Toto 2.0} & \textbf{0.808} & Timestral & 0.820 & TimesFM-2.5 & 0.893 & TiRex-2 & 0.907 & Chronos-2 & 0.918 \\
Potato & \textbf{Toto 2.0} & \textbf{0.832} & xLSTM-Mixer & 0.920 & Timestral & 0.926 & TiRex-2 & 0.946 & TimesFM-2.5 & 0.977 \\
Tomato & \textbf{Toto 2.0} & \textbf{0.837} & TiRex-2 & 0.892 & Timestral & 0.892 & Moirai 2.0 & 0.916 & TimesFM-2.5 & 0.935 \\
Paddy & \textbf{Toto 2.0} & \textbf{0.878} & Timestral & 0.932 & TimesFM-2.5 & 0.964 & TiRex-2 & 0.973 & Chronos-2 & 0.979 \\
Bengal Gram & \textbf{Toto 2.0} & \textbf{0.937} & Timestral & 0.980 & TiRex-2 & 0.995 & Moirai 2.0 & 1.013 & TimesFM-2.5 & 1.022 \\
Arecanut & \textbf{Toto 2.0} & \textbf{0.950} & Timestral & 0.977 & Moirai 2.0 & 0.992 & TiRex-2 & 0.994 & Chronos-2 & 0.998 \\
Cotton & \textbf{Timestral} & \textbf{0.965} & Toto 2.0 & 0.984 & TiRex-2 & 0.994 & Chronos-2 & 1.010 & TimesFM-2.5 & 1.016 \\
Groundnut & \textbf{Toto 2.0} & \textbf{0.979} & Chronos-2 & 1.035 & Timestral & 1.048 & TiRex-2 & 1.048 & Moirai 2.0 & 1.056 \\
Maize & \textbf{Toto 2.0} & \textbf{0.996} & Chronos-2 & 1.037 & xLSTM-Mixer & 1.048 & N-BEATS & 1.062 & TimesFM-2.5 & 1.064 \\
Soyabean & \textbf{Toto 2.0} & \textbf{0.997} & Timestral & 1.009 & TiRex-2 & 1.020 & Chronos-2 & 1.021 & xLSTM-Mixer & 1.042 \\
\bottomrule
\end{tabular}
\end{table}
% ---- Crop-Level Variation ----
\subsubsection*{Insights.}

\paragraph{Leading Models.} Toto~2.0 ranks first on nine of ten crops (mean MASE 0.808--0.997), and Timestral wins Cotton (0.965) and is in the top three on nine crops. xLSTM-Mixer is the only trained model to reach a top three (second on Potato, third on Maize); on every other crop, foundation models fill the top three.

\paragraph{Crop dependence.} Toto~2.0 is strongest on Onion, Potato and Tomato (MASE 0.808, 0.832, 0.837), beating the Potato runner-up (xLSTM-Mixer, 0.920) by 0.09. On Groundnut, Maize and Soyabean its MASE is close to 1 (0.979--0.997) and the top five models lie within 0.08 of each other, so the choice among them matters little.

\paragraph{Takeaway.} Foundation-model gains are largest on volatile crops and their advantage diminshes for stable crops.

\subsection{Ablation: Loss Functions}
Table~\ref{tab:ablation_loss_allstep} compares the MSE loss used in the main tables with TILDE-Q~\citep{lee2022tilde}, a shape-aware loss, for the five trained models under all-days evaluation.

\begin{table}[!htbp]
\centering
\caption{Training loss: MSE vs.\ TILDE-Q, averaged over all 20 crop-state combinations (all-days evaluation). The better loss per model and column is in \textbf{bold}.}
\label{tab:ablation_loss_allstep}
\footnotesize
\setlength{\tabcolsep}{0.8pt}
\begin{tabular*}{\textwidth}{@{\extracolsep{\fill}}ll ccc ccc ccc ccc ccc@{}}
\toprule
 & & \multicolumn{3}{c}{\textbf{7-day}} & \multicolumn{3}{c}{\textbf{15-day}} & \multicolumn{3}{c}{\textbf{30-day}} & \multicolumn{3}{c}{\textbf{60-day}} & \multicolumn{3}{c}{\textbf{120-day}} \\
\cmidrule(lr){3-5} \cmidrule(lr){6-8} \cmidrule(lr){9-11} \cmidrule(lr){12-14} \cmidrule(lr){15-17}
\textbf{Model} & \textbf{Loss} & MASE & MAPE & $R^2$ & MASE & MAPE & $R^2$ & MASE & MAPE & $R^2$ & MASE & MAPE & $R^2$ & MASE & MAPE & $R^2$ \\
\midrule
PatchTST & MSE & \textbf{3.02} & \textbf{0.067} & \textbf{0.67} & \textbf{2.44} & \textbf{0.072} & \textbf{0.69} & \textbf{2.10} & \textbf{0.083} & \textbf{0.65} & \textbf{2.16} & \textbf{0.118} & \textbf{0.38} & \textbf{2.06} & \textbf{0.159} & \textbf{0.18} \\
 & TILDE-Q & 4.12 & 0.074 & 0.57 & 3.24 & 0.087 & 0.51 & 2.94 & 0.105 & 0.25 & 2.63 & 0.140 & 0.03 & 2.51 & 0.173 & -0.27 \\
\addlinespace
iTransformer & MSE & 2.57 & 0.084 & 0.67 & 2.05 & 0.087 & 0.63 & \textbf{1.65} & \textbf{0.095} & \textbf{0.59} & \textbf{1.43} & \textbf{0.123} & \textbf{0.47} & \textbf{1.30} & \textbf{0.174} & \textbf{0.28} \\
 & TILDE-Q & \textbf{2.38} & \textbf{0.074} & \textbf{0.69} & \textbf{2.00} & \textbf{0.084} & \textbf{0.65} & 1.70 & 0.107 & 0.55 & 1.47 & 0.133 & 0.43 & 1.32 & 0.176 & 0.26 \\
\addlinespace
N-BEATS & MSE & 1.29 & 0.039 & \textbf{0.87} & 1.28 & 0.051 & 0.82 & 1.28 & 0.070 & 0.74 & 1.34 & 0.103 & 0.62 & 1.28 & 0.133 & 0.47 \\
 & TILDE-Q & \textbf{1.23} & \textbf{0.036} & \textbf{0.87} & \textbf{1.16} & \textbf{0.047} & \textbf{0.83} & \textbf{1.16} & \textbf{0.065} & \textbf{0.76} & \textbf{1.13} & \textbf{0.093} & \textbf{0.63} & \textbf{1.14} & \textbf{0.130} & \textbf{0.48} \\
\addlinespace
xLSTM-Mixer & MSE & 1.15 & 0.035 & 0.87 & 1.16 & 0.047 & 0.83 & 1.12 & 0.063 & 0.76 & 1.06 & \textbf{0.083} & 0.66 & \textbf{1.06} & \textbf{0.127} & \textbf{0.52} \\
 & TILDE-Q & \textbf{1.06} & \textbf{0.033} & \textbf{0.88} & \textbf{1.07} & \textbf{0.045} & \textbf{0.84} & \textbf{1.07} & \textbf{0.061} & \textbf{0.77} & \textbf{1.04} & 0.085 & \textbf{0.67} & \textbf{1.06} & 0.129 & 0.50 \\
\addlinespace
TimesNet & MSE & 1.85 & 0.055 & \textbf{0.79} & \textbf{1.63} & \textbf{0.065} & \textbf{0.74} & \textbf{1.48} & \textbf{0.082} & \textbf{0.65} & 1.33 & \textbf{0.105} & 0.53 & 1.21 & 0.148 & \textbf{0.42} \\
 & TILDE-Q & \textbf{1.79} & \textbf{0.054} & 0.78 & 1.64 & 0.068 & 0.73 & 1.49 & 0.086 & 0.63 & \textbf{1.29} & 0.106 & \textbf{0.55} & \textbf{1.20} & \textbf{0.142} & \textbf{0.42} \\
\bottomrule
\end{tabular*}
\end{table}

\subsubsection*{Insights.}

\paragraph{Gains.} TILDE-Q helps the best trained models. N-BEATS improves at every horizon (MASE 1.13--1.23 vs.\ 1.28--1.34), and xLSTM-Mixer improves at 7--60 days (1.04--1.07 vs.\ 1.06--1.16) and is unchanged at 120 days (1.06).

\paragraph{Architecture dependence.} PatchTST degrades at every horizon on all three metrics (e.g.\ MASE 3.02 to 4.12 at 7 days), iTransformer improves only at 7--15 days, and TimesNet changes by at most 0.06 MASE. At 120 days, $R^2$ barely moves for the best models (N-BEATS 0.47 to 0.48, xLSTM-Mixer 0.52 to 0.50), while PatchTST falls from 0.18 to $-0.27$.

\paragraph{Takeaway.} A shape-aware loss gives a small gain for the best trained architectures, but even xLSTM-Mixer with TILDE-Q (MASE 1.04--1.07) stays above the leading foundation models.

\section{Case Study: The October 2024 Tomato Price Spike in Kolar}
\label{sec:casestudy}

Tomato prices in Karnataka rose significantly in September 2024, then fell sharply in October 2024. This trend was most pronounced in the Kolar market, a major tomato trading center in the state~\citep{pib2024a}. The modal price increased from \rupee1,130 per quintal on 10 September to \rupee2,860 on 5 October, representing a 153\% rise, before declining to \rupee1,000 by 30 October. This event provides an opportunity to evaluate how forecasting models capture both price increases and subsequent declines across different time horizons. Additionally, the analysis considers how these forecasts could inform decisions on market intervention.

\paragraph{Setup.}
Five deep learning architectures and seven foundational models described in Section~\ref{sec:dl_models}, are utilized. The deep learning models are trained in a cross-market setting using data from 12 tomato markets in Karnataka, employing the same lookback periods, setups, and hyperparameters as in the benchmarking. The foundation models were used to generate forecasts in a zero-shot setting. All forecast windows end on 14 October 2024, shortly after the peak, and each forecast is issued on the day before its window begins. The 30-day forecast, issued on 14 September, covers the price increase and the peak (15 September 14 October); the 15-day forecast, issued on 29 September, covers the peak and the start of the decline (30 September--14 October); and the 7-day forecast, issued on 7 October, covers the first week of the decline (8--14 October).

\paragraph{Selection and metrics.}
For each forecast horizon, we select the configuration with the lowest MAPE at Kolar during the evaluation window. The configurations include five architectures trained with MSE and TILDE-Q losses. We exclude configurations that produce nearly flat forecasts, since they provide no information about price movements. At the 7-day horizon the foundational model TOTO 2.0 demonstrates the best performance. Because the best configuration is selected based on its performance during the event, the results represent the highest observed performance among the tested configurations. This approach enables examination of the extent to which the tested price-only models capture the events. Forecast accuracy is evaluated using MAPE and MASE, with MASE computed relative to persistence, which maintains the price at the forecast origin constant over the window.

% \footnote{We do not report $R^2$ for these single-origin forecast windows because it can be difficult to interpret over short periods. For example, at $H=30$, $R^2$ is $-0.26$ despite the forecast outperforming persistence (MASE = 0.46).}

\begin{table}[ht]
\centering
\small
\setlength{\tabcolsep}{6pt}
\begin{tabular}{@{}rllcc@{}}
\toprule
$H$ & \textbf{Window} & \textbf{Model (loss)} & \textbf{MAPE (\%)} & \textbf{MASE} \\
\midrule
7   & 8--14 Oct       & TOTO 2.0   & 14.3 & 0.59 \\
15  & 30 Sep--14 Oct  & PatchTST (MSE)          & 10.2 & 0.88 \\
30  & 15 Sep--14 Oct  & xLSTM-Mixer (TILDE-Q) & 13.9 & 0.46 \\
\bottomrule
\end{tabular}
\caption{Forecast performance at the Kolar tomato market during the October 2024 price spike.}
\label{tab:kolar_case}
\end{table}

\subsection{Forecasts During the Price Spike}
\label{sec:case_short}

Across all the horizons, the reported forecasts outperform persistence, with MASE values ranging from 0.46 and 0.88. The performace margin is greatest at 30 days and smallest at 15 days, where the observed price was already close to its peak at the forecast origin. %Since all three forecast windows end on 14 October, the days from 30 September onward were forecast more than once, at different lead times.

\begin{figure}[ht]
    \centering
    \includegraphics[width=\linewidth,height=0.3\textheight,keepaspectratio]{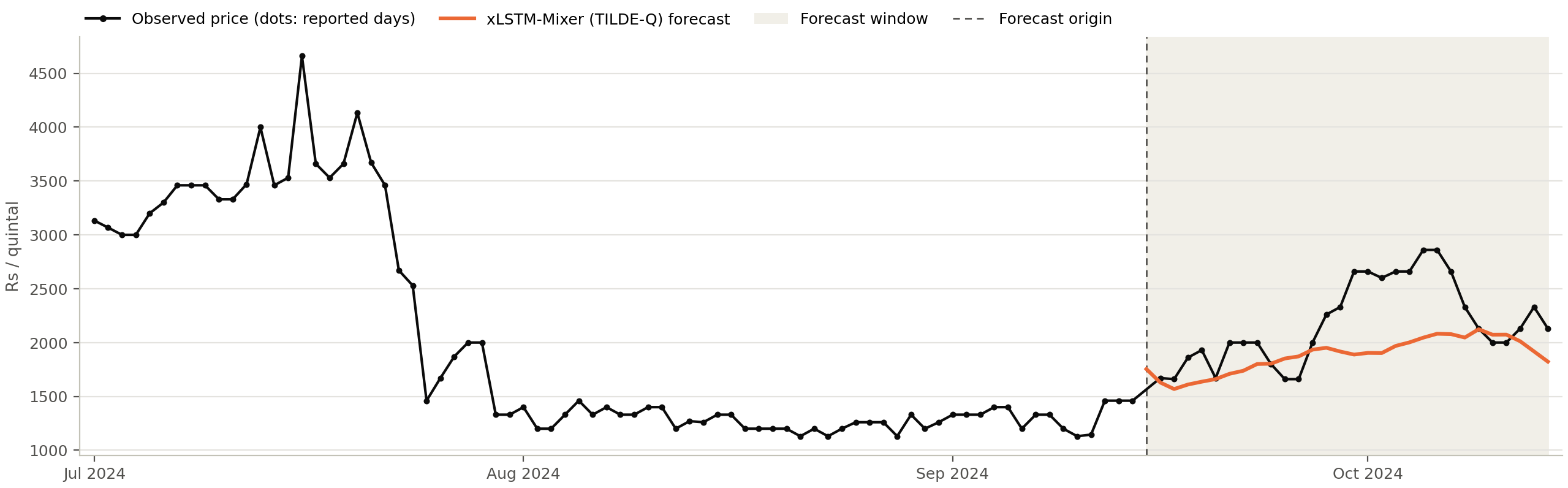}\\[2pt]
    {\small (a) $H=30$: xLSTM-Mixer (TILDE-Q), origin 14 September}

    \vspace{0.6em}
    \begin{minipage}[t]{0.49\textwidth}
        \centering
        \includegraphics[width=\linewidth,height=0.2\textheight,keepaspectratio]{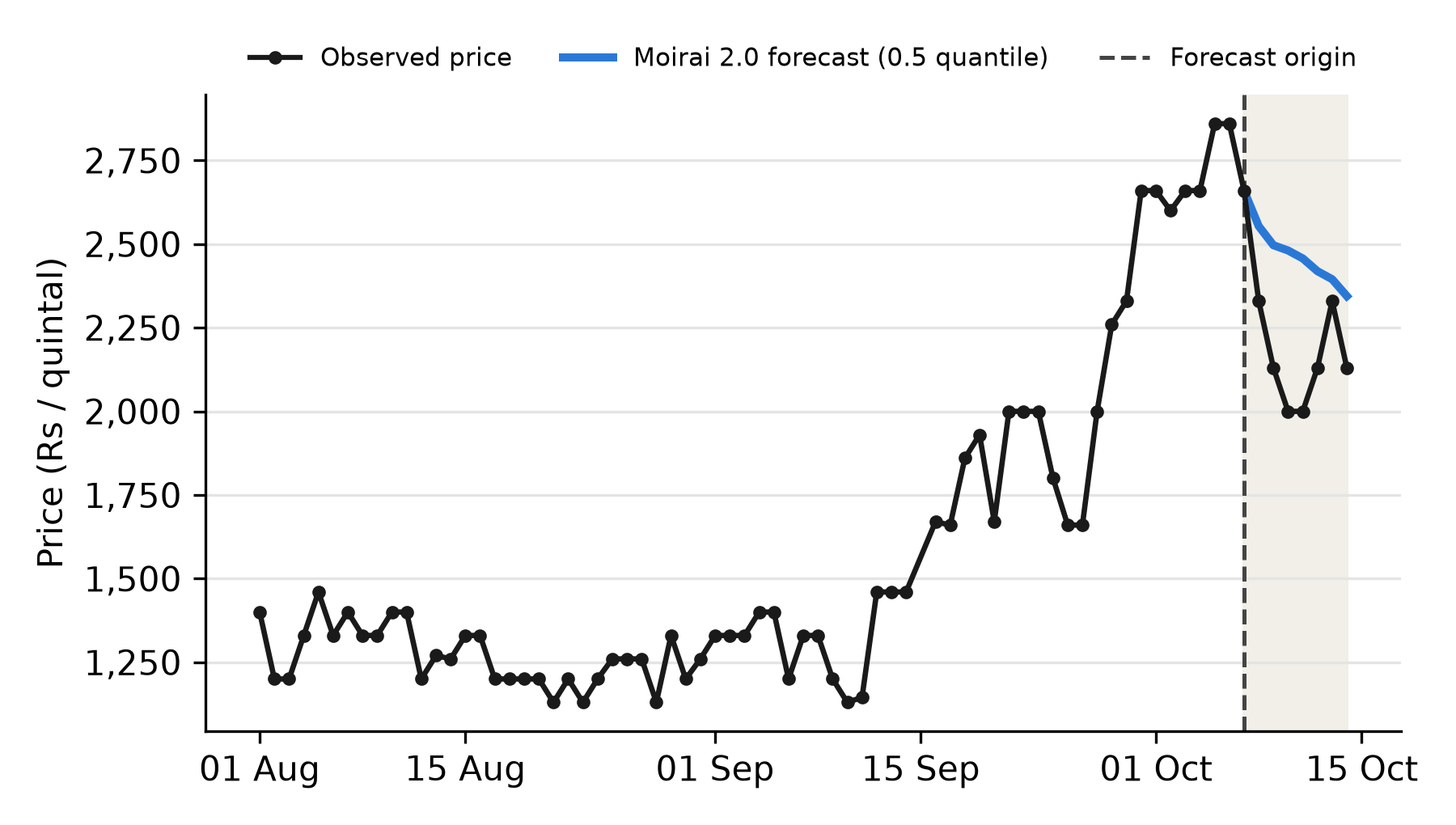}\\[2pt]
        {\small (b) $H=7$: TOTO-2.0 , origin 7 October}
    \end{minipage}\hfill
    \begin{minipage}[t]{0.49\textwidth}
        \centering
        \includegraphics[width=\linewidth,height=0.2\textheight,keepaspectratio]{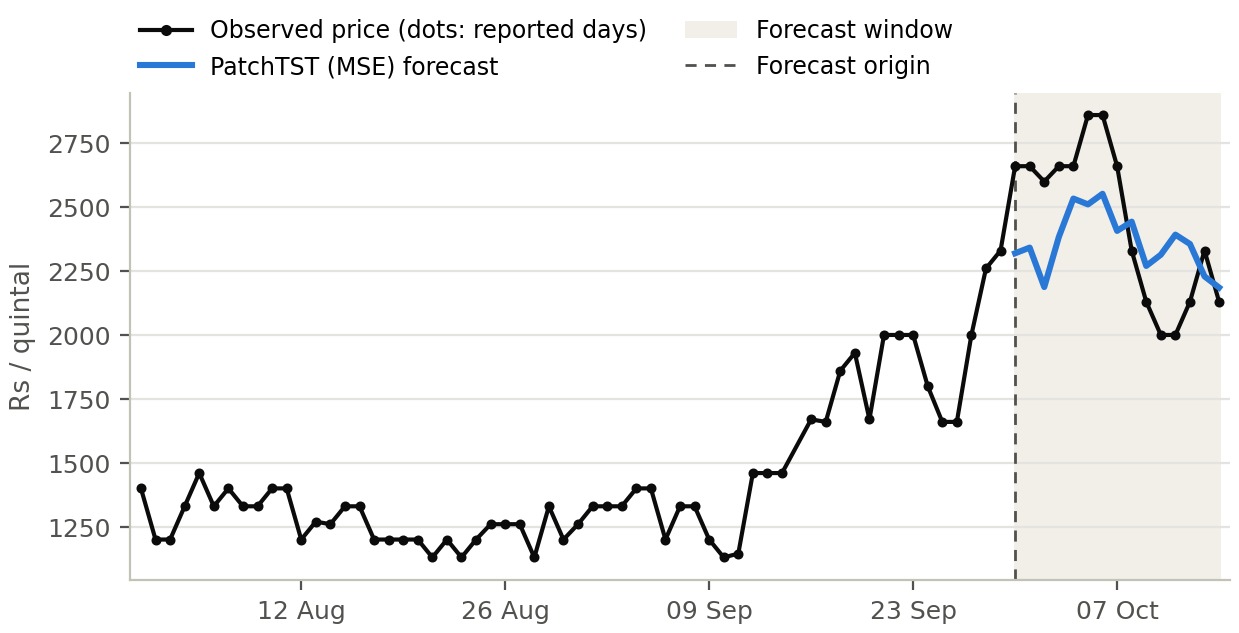}\\[2pt]
        {\small (c) $H=15$: PatchTST (MSE), origin 29 September}
    \end{minipage}
    \caption{Forecasts for Kolar. The dashed line marks the forecast origin and the shaded region the forecast window; each forecast uses only prices observed up to its origin. Dots mark days with a reported price.}
    \label{fig:kolar_short}
\end{figure}

\paragraph{Price increase and peak ($H=30$).} The forecast issued on 14 September, when the price was \rupee 1,460 per quintal, (up from \rupee 1,130 on 10 September (Figure~\ref{fig:kolar_short}a) initially indicated a decline, followed by a steady increase to \rupee 2,123 on 9 October, and then a decrease to \rupee 1,823 by 14 October. In comparison, the observed price reached \rupee 2,660 on 30 September, peaked at \rupee 2,860 on 5-6 October, and declined to \rupee 2,130 by 14 October. 
The forecast captured the overall upward trend and subsequent decline, though the predicted peak occurred several days later than the observed peak. It also underestimated the magnitude of the increase, predicting \rupee 2,045 on 5 October, approximately 28\% below the observed price. Nevertheless, the forecast outperformed persistence, with a MAPE of 13.9\% and MASE of 0.46.

\paragraph{Peak and start of the decline ($H=15$).} The 15-day forecast was issued on 29 September, when the price was \rupee 2,330 per quintal, up from \rupee 1,660 on 26 September (Figure~\ref{fig:kolar_short}c). The forecast predicted a further increase to a maximum of \rupee 2,552 on 6 October, followed by a decline to \rupee 2,185 by 14 October. The observed price rose to \rupee 2,660 on 30 September, peaked at \rupee 2,860 on 5--6 October, and declined to \rupee 2,000 on 10--11 October before recovering to \rupee 2,130 on 14 October. The forecast therefore anticipated both the timing of the peak and the subsequent decline, but underestimated the peak by about 11\% and did not capture the full extent of the decline. It outperformed persistence only marginally (MAPE 10.2\%, MASE 0.88), since the price at the origin was already close to the October level.

\paragraph{Start of the decline ($H=7$).} The 7-day forecast was issued on 7 October, the day after the peak, when the price had fallen from \rupee 2,860 to \rupee 2,660 (Figure~\ref{fig:kolar_short}b). Moirai 2.0 predicted a gradual decline from about \rupee \chk{2,560} on 8 October to about \rupee \chk{2,340} on 14 October. The observed price fell more sharply, to \rupee 2,330 on 8 October and \rupee 2,000 on 10--11 October, before recovering to \rupee 2,130 on 14 October. The forecast correctly indicated that prices would decline after the peak, but underestimated the speed and size of the decline (MAPE 14.3\%, MASE 0.59).

\subsection{Market Developments During the Price Spike}
\label{sec:case_event}

Based on observed prices at Kolar and official reports, market developments between July and November 2024 can be divided into three phases.

\begin{itemize}
    \item \textbf{Price decline (mid-July to mid-September).} Following the price spikes in June and July, the modal price at Kolar declined from \rupee 4,660 per quintal on 16 July to \rupee 1,460 on 25 July. Prices subsequently remained between \rupee 1,130 and \rupee 1,460 from 2 August to mid-September.

    \item \textbf{Price increase and peak (mid-September to 6 October).} The modal price at Kolar increased from \rupee 1,130 per quintal on 10 September to \rupee 2,860 on 5--6 October. According to the Department of Consumer Affairs, prolonged monsoon rainfall and high humidity in major producing states, including Andhra Pradesh, Karnataka and Maharashtra, raised concerns about tomato quality. The Department also noted that retail prices had increased despite adequate arrivals in wholesale markets and that the possible role of market intermediaries during the period of high festive demand could not be ruled out~\citep{pib2024intermediaries}. During this period, on 18 September, the Union Cabinet approved the expansion of the Market Intervention Scheme (MIS) under PM-AASHA to cover transportation and storage expenses incurred by central nodal agencies for tomato, onion and potato, with the objective of reducing price differences between producing and consuming states~\citep{pib2024pmaasha}.

    \item \textbf{Price correction (7 October to November).} At Kolar, the modal price remained around \rupee 2,000 per quintal for much of October before declining to \rupee 1,000 on 30 October. Prices subsequently remained between \rupee 1,200 and \rupee 1,460 during November. A local report published on 10 October attributed the decline in tomato production in Kolar to adverse weather conditions, disease incidence and poor-quality seedlings. Despite higher prices, local farmers could not fully benefit because of reduced production. The report indicated that 60--70\% of tomato arrivals at Kolar APMC originated from other districts and states, while overall arrivals remained below normal~\citep{vijayakarnataka2024tomato}. Meanwhile, in response to rising retail prices, the National Cooperative Consumers' Federation (NCCF) initiated subsidized tomato sales at \rupee 65 per kg across 50 locations in Delhi-NCR on 7 October, procuring tomatoes directly from wholesale markets~\citep{pib2024intermediaries}. At the national level, the average retail price declined by 22.4\%, from \rupee 67.50 per kg on 14 October to \rupee 52.35 on 14 November. During the same period, the modal price at Delhi's Azadpur market declined from \rupee 5,883 to \rupee 2,969 per quintal, with similar declines reported at Kolar, Madanapalle and Pimpalgaon. The Department of Consumer Affairs attributed the broader price decline to improved supplies from Maharashtra, Madhya Pradesh and Gujarat, despite reduced arrivals at Kolar and Madanapalle~\citep{pib2024a}.
\end{itemize}

In October 2024, the average modal price at Kolar was approximately 60\% higher than its October average during 2014--2023. Official and local reports associated the price increase with adverse weather conditions, disease incidence, reduced local production and concerns about tomato seedling quality, while also noting high festive demand and the possible role of market intermediaries. These market developments provide a context for assessing the performance of price-only forecasting models during this period.

\begin{enumerate}
    \item \textbf{Forecasts capture ongoing price movements.} The 30-day forecast, issued on 14 September after prices had begun to rise, predicted a further increase in the following weeks. This suggests that price-only models can identify an ongoing price increase once its effects become visible in the observed price series.

    \item \textbf{Limitations in predicting the magnitude of price increases.} Although the 30-day forecast captured the upward price movement, it underestimated the observed peak by 28\%. This suggests that forecasts can correctly identify the direction of a price movement without accurately estimating its magnitude, which is important when determining the scale of market interventions.

    \item \textbf{Anticipating the turning point.} The 15-day forecast, issued approximately a week before the observed peak, predicted a peak on 6 October followed by a decline, closely matching the timing of the observed peak on 5--6 October. At the 7-day horizon, the forecasts issued on 7 October showed that most trained configurations extrapolated the preceding increase and none outperformed persistence. Only the zero-shot Moirai 2.0 forecast indicated a decline, although it underestimated its magnitude. These results highlight the difficulty of anticipating price reversals following sharp increases using price-only models.
\end{enumerate}

\subsection{Implications for Market Interventions}
\label{sec:case_policy}

The forecasting results provide an opportunity to examine how price 
predictions could support market intervention decisions. As the forecast 
horizon decreases from 30 to 15 and 7 days, updated price predictions 
could help policymakers modify, introduce or withdraw interventions 
in response to anticipated price movements. We discuss these possibilities 
with reference to the interventions presented in 
Table~\ref{tab:forecast_interventions}.

\begin{itemize}
    \item \textbf{Early warning.} The 30-day forecast issued on 14 September predicted a price increase from \rupee 1,460 to \rupee 2,123 per quintal by 9 October, an increase of approximately 45\%. This forecast could have provided an early warning to assess supply conditions in Kolar and other major producing markets and plan the movement of tomatoes from surplus to deficit markets.

    \item \textbf{Magnitude of the price increase.} The 30-day 
    forecast underestimated the observed peak by 28\%, indicating 
    that its main value was in providing an early warning of rising 
    prices rather than accurately predicting the peak. Subsequent 
    price forecasts, combined with market arrival data, could help 
    reassess the expected magnitude of the price increase and 
    accordingly modify the scale of procurement, subsidized sales 
    and transport support planned based on the 30-day forecast.

    \item \textbf{Scale and duration of interventions.} The 15-day forecast issued on 29 September predicted a price peak on 6 October followed by a decline. This could have helped policymakers reassess the scale and duration of the interventions planned based on the 30-day forecast. The 7-day forecast generated by Moirai 2.0 on 7 October also indicated a decline, providing a further signal to reassess the need for continued supply-side interventions. Such decisions could be supported by updated forecasts, market arrivals, and price information from other producing and consuming markets. Continuing interventions intended to reduce prices during a declining market could place additional downward pressure on prices received by farmers. Since the forecasts underestimated the magnitude of the decline, interventions would need to be reassessed as new price data become available.
\end{itemize}

\subsection{Takeaway}
\label{sec:case_limits}
The October 2024 price spike highlights the limitations of forecasting based solely on historical prices. Factors such as weather conditions, market arrivals and changes in demand are not directly included in these models. Consequently, sudden price movements associated with these factors may be difficult to anticipate before their effects become visible in the price series. This was most evident at the 7-day horizon: issued the day after the peak, none of the trained configurations anticipated the decline, and the zero-shot forecast that did so may have been pre-trained on data covering this period. Including additional market and supply-related information could potentially improve forecasting performance, although this requires further evaluation. Since this case study examines a single event at one market, the findings cannot be generalized to all market conditions.

\section{Case Study: The 2025 Maize Price Crash in Karnataka}
\label{sec:casestudy_maize}

Maize prices in Karnataka remained below the Minimum Support Price (MSP) of \rupee 2,400 per quintal during September and October 2025~\citep{pib_msp_2025}. At the Davanagere market, the average modal price on reported days fell from \rupee 2,140 per quintal during 18 August--16 September to \rupee 1,915 during 17 September--13 October, a decline of 10.5\%. Davanagere was selected for this case study because of its importance in maize production, with 1.74 lakh hectares under maize cultivation~\citep{prakash2023growth}. Given that maize is a storable crop with an MSP, anticipating a sustained price decline during the harvest season could help in planning price-support measures. We examine how forecasts, had they been available in September 2025, could have supported earlier market interventions.

\paragraph{Setup.}
All forecasts are issued on 13 September 2025 using only prices observed up to that day, and cover the following 7, 15 and 30 days (Table~\ref{tab:davanagere_case}).

\paragraph{Selection and metrics.}
As in the tomato case study, for each horizon we report the configuration with the lowest MAPE at Davanagere over the forecast window. Moirai~2.0 \citep{liu2025moirai}, with its context length tuned for this period, gave the best results among all tested models at every horizon and is reported throughout. Moirai~2.0 forecasts each market's series independently, and the median (0.5 quantile) is taken as the point forecast. Since the configuration is selected on the evaluation window, the results represent the best observed performance among the tested configurations rather than an operational model-selection procedure. With the context length used in the benchmark, the foundation models produce near-flat forecasts that do not outperform persistence on this event (MASE 1.10--1.50). MAPE and MASE are computed on days with a reported price only, with MASE relative to persistence from the forecast origin.

\begin{table}[ht]
\centering
\small
\setlength{\tabcolsep}{6pt}
\begin{tabular}{@{}rllcc@{}}
\toprule
$H$ & \textbf{Window} & \textbf{Model (loss)}
    & \textbf{MAPE (\%)} & \textbf{MASE} \\
\midrule
7   & 14--20 Sep     & MOIRAI 2.0
    & \chk{6.3} & \chk{0.72} \\
15  & 14--28 Sep     & MOIRAI 2.0
    & \chk{7.3} & \chk{0.67} \\
30  & 14 Sep--13 Oct & MOIRAI 2.0
    & \chk{7.2} & \chk{0.71} \\
\bottomrule
\end{tabular}
\caption{Forecast performance at the Davanagere maize market during the 2025 price decline.}
\label{tab:davanagere_case}
\end{table}

\begin{figure}[ht]
    \centering
    \includegraphics[
        width=\linewidth,
        height=0.3\textheight,
        keepaspectratio
    ]{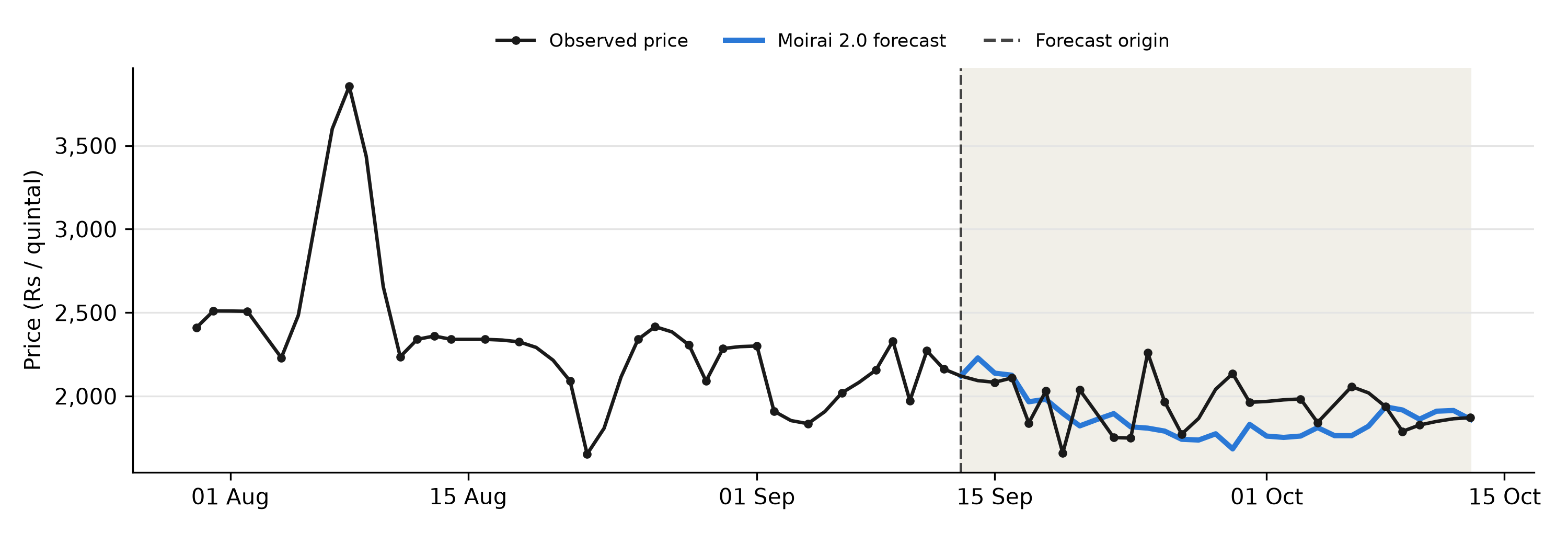}\\[2pt]
    {\small (a) $H=30$: MOIRAI 2.0,
    origin 13 September}

    \vspace{0.6em}
    \begin{minipage}[t]{0.49\textwidth}
        \centering
        \includegraphics[
            width=\linewidth,
            height=0.2\textheight,
            keepaspectratio
        ]{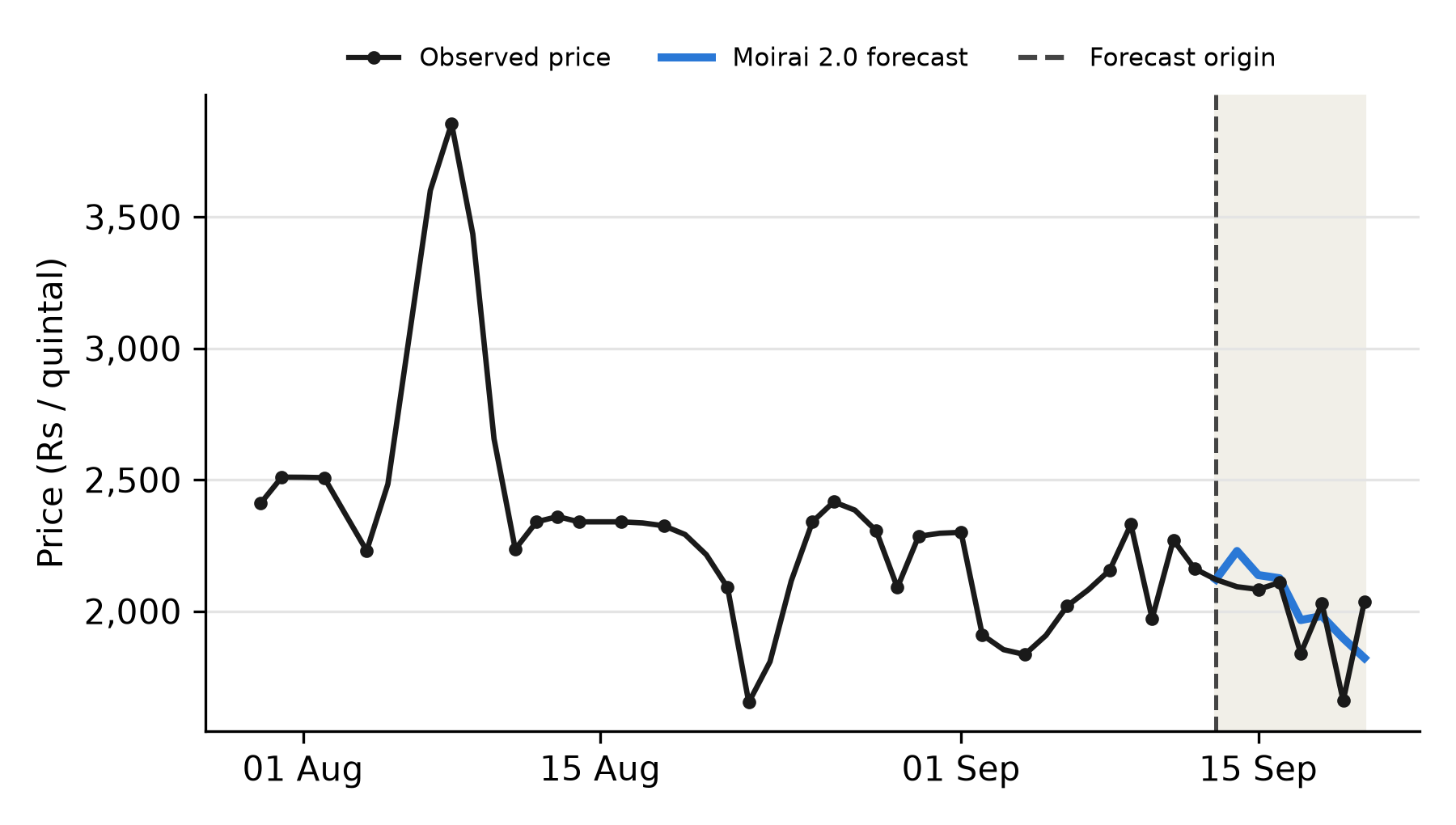}\\[2pt]
        {\small (b) $H=7$: MOIRAI 2.0,
        origin 13 September}
    \end{minipage}\hfill
    \begin{minipage}[t]{0.49\textwidth}
        \centering
        \includegraphics[
            width=\linewidth,
            height=0.2\textheight,
            keepaspectratio
        ]{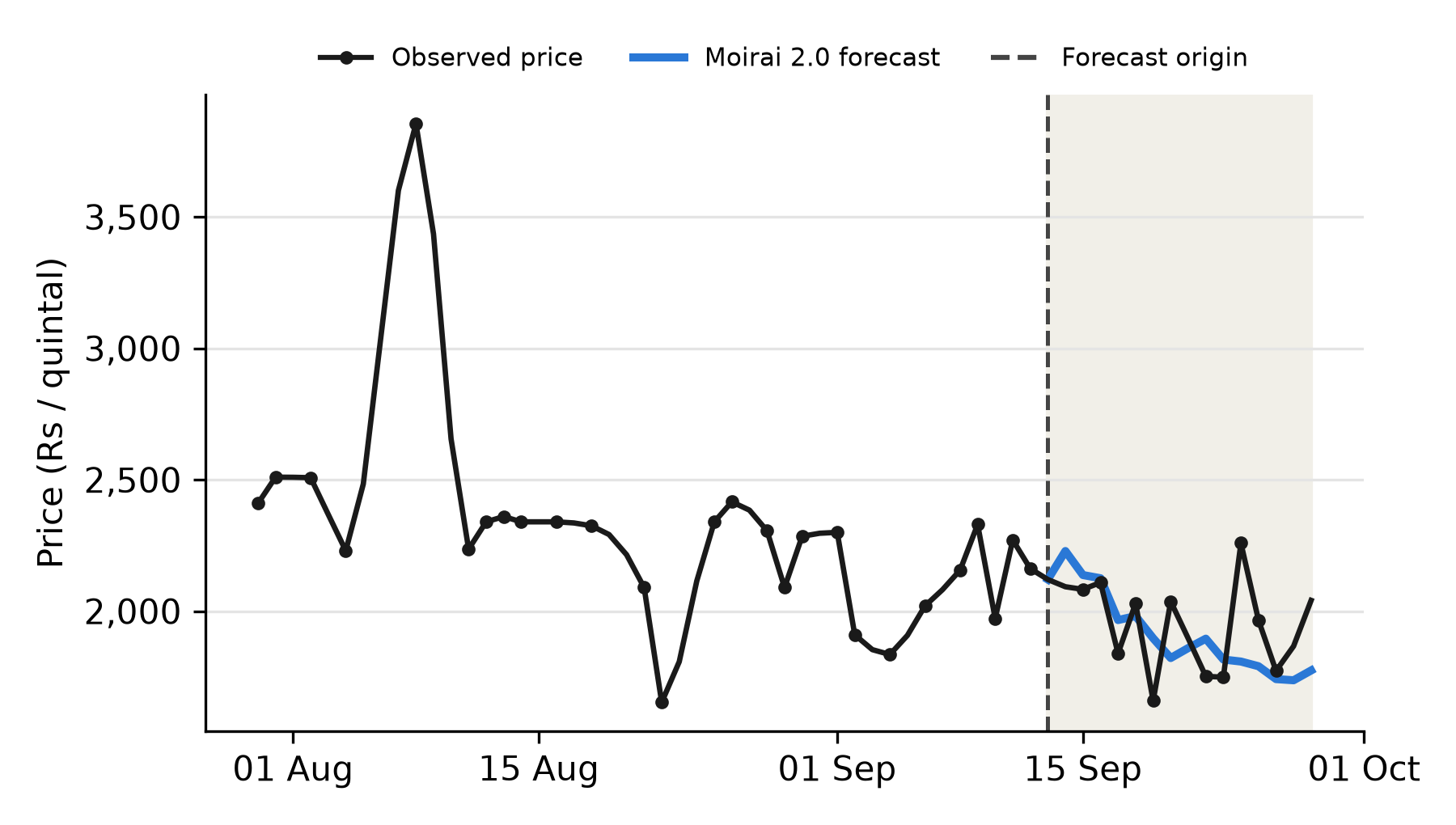}\\[2pt]
        {\small (c) $H=15$: MOIRAI 2.0,
        origin 13 September}
    \end{minipage}
    \caption{Forecasts for Davanagere. The dashed line marks the forecast origin and the shaded region the forecast window; each forecast uses only prices observed up to its origin. Dots mark days with a reported price.}
    \label{fig:davanagere_short}
\end{figure}

\subsection{Forecasts During the Price Crash}
\label{sec:davanagere_short}

The forecasts generated on 13 September indicated a further decline in maize prices across all three horizons. The selected forecasts outperformed persistence, with MASE values ranging between \chk{0.67} and \chk{0.72} (Table~\ref{tab:davanagere_case}).

\paragraph{$H=30$: Decline into the harvest season.}
The forecast was issued on 13 September, when the last reported price was \rupee 2,162 per quintal, recorded on 12 September (Figure~\ref{fig:davanagere_short}a). After a brief rise to \rupee 2,229 on 14 September, it predicted a decline to about \rupee 1,800 by late September and prices between \rupee 1,753 and \rupee 1,936 during 1--13 October. The forecast therefore indicated that prices would fall further and remain well below the MSP as the harvest season progressed.

On reported days, the observed price fluctuated between \rupee 1,659 and \rupee 2,259 during 15--30 September and between \rupee 1,789 and \rupee 2,057 during 1--13 October. During 1--13 October, the forecast averaged \rupee 1,845 on reported days, compared with an observed average of \rupee 1,901. The forecast captured the decline and the October price level, but not the sharp day-to-day movements: it underestimated the temporary recoveries on 24 and 29 September (by 20\% and 21\%) and on 6 October (by 14\%), and overestimated the drop on 19 September (by 14\%). It achieved a MAPE of 7.2\% and a MASE of 0.71.

\paragraph{$H=7$ and $H=15$: Start of the decline.}
Both forecasts were issued on 13 September and follow the same path over their first seven days. The 7-day forecast predicted a decline from \rupee 2,137 on 15 September to \rupee 1,822 on 20 September, while observed prices on reported days ranged between \rupee 1,659 and \rupee 2,109 (MAPE 6.3\%, MASE 0.72) (Figure~\ref{fig:davanagere_short}b). The 15-day forecast continued the decline to between \rupee 1,737 and \rupee 1,816 during 23--28 September (Figure~\ref{fig:davanagere_short}c). Its average over reported days, \rupee 1,907, was close to the observed average of \rupee 1,932, although observed prices varied between \rupee 1,659 and \rupee 2,259 and the forecast did not capture the brief rise to \rupee 2,259 on 24 September (MAPE 7.3\%, MASE 0.67). Together with the 30-day forecast, these forecasts indicated both an immediate decline and the persistence of below-MSP prices over the following weeks.

\subsection{Market Developments During the Price Crash}
\label{sec:davanagere_event}

We examine four phases of the maize price crash based on observed
prices at Davanagere and news reports.

\begin{itemize}
    \item \textbf{Expansion of maize acreage and production in Karnataka (2025--26).} Following weak chilli prices in 2024--25, farmers in Karnataka shifted cultivation toward alternative crops, including maize~\citep{businessline2025chilli}. By the completion of the 2025--26 Kharif season, total cultivated maize area in the state increased by 9.15\% year-on-year, rising from 15.85 lakh hectares in 2024--25 to 17.30 lakh hectares in 2025--26, while Kharif output increased by 15.31\%, from 49.65 to 57.25 lakh tonnes~\citep{upag2026maize}.

    \item \textbf{Prices before the harvest (18 August to 16 September).} The modal price at Davanagere fluctuated between \rupee \chk{1,650} and \rupee \chk{2,410} per quintal,
    averaging \rupee \chk{2,140}, approximately 11\% below the MSP (\rupee \chk{2400} per quintal).

    \item \textbf{Price crash (17 September to November).} The modal price at Davanagere fell to \rupee \chk{1,660} on 19 September and averaged \rupee \chk{1,890} during 1--13 October, approximately \chk{21\%} below the MSP (\rupee \chk{2400} per quintal). Early arrivals had high moisture content and sold at lower prices~\citep{informist_nov2025}. According to the Chief Minister, Karnataka's maize production was estimated at 54.74 lakh tonnes, with a marketable surplus of 32 lakh tonnes that exceeded the purchasing capacity of local industries~\citep{pti_maize_surplus_2025}. Limited ethanol allocations further constrained demand from distilleries~\citep{chinimandi2025ethanol}. By November, prices in Karnataka had declined to \rupee 1,600--1,800 per quintal ~\citep{tnm2025maize}.

    \item \textbf{Post-crash interventions (November--December 2025).} On 21 November, the Chief Minister of Karnataka sought procurement at the MSP by central agencies ~\citep{dh_cm_letter_2025}. The state subsequently authorized procurement, initially limited to five quintals per farmer and later increased to 50 quintals ~\citep{express2025procurement,dh_cap_2025}. Ethanol producers agreed to purchase maize at the MSP, and poultry feed manufacturers were subsequently permitted to procure directly from farmers at MSP-linked prices ~\citep{dh_ethanol_maize_2025,karnataka_poultry_maize_2025}.
\end{itemize}

The documented procurement interventions followed several weeks of below-MSP prices.

\subsection{Implications for Market Interventions}
\label{sec:davanagere_policy}

Because modal maize prices in Karnataka were already trading below the 2025--26 MSP (\rupee 2,400 per quintal)~\citep{cacp_msp_2026} in early September, the 11--13 September forecasts showing a deeper harvest-season downturn served as an actionable early warning. Left unaddressed, a steep price fall alongside expanding acreage makes distress sales virtually inevitable. Acting on the September signal pointed directly to six logical, pre-emptive interventions:

\begin{itemize}

    \item \textbf{Securing higher ethanol allocations before tender deadlines.} Because oil marketing companies invited bids on 23 September for 1,050 crore litres of ethanol (including 478 crore litres from maize at \rupee 71.86 per litre)~\citep{ethanol_tender_sep2025, dataful_ethanol_2026, nie_ethanol_nov2025}, waiting until November meant missing the primary allocation window. Given Karnataka's 272 crore litre installed distillery capacity~\citep{nie_ethanol_nov2025} and expanding maize supply, immediately requesting an enhanced state quota and activating farmer procurement via NAFED and NCCF~\citep{pib_maize_2024} was the most direct way to lock in institutional demand.

    \item \textbf{Mobilizing animal feed demand ahead of arrivals.} With poultry and livestock feed mills absorbing 50--60\% of Karnataka's maize output~\citep{dh_feed_dec2025} and expected Kharif production rising 10.25\% to 54.74 lakh tonnes (up from 49.65 lakh tonnes in 2024--25)~\citep{upag2026maize}, domestic feed demand is the state's largest natural market sink. Coordinating early through the Department of Agricultural Marketing, KSAMB, and the Department of Animal Husbandry to link feed manufacturers directly with FPOs, following proven collective marketing models in Bihar~\citep{jeevika_maize_2015}, was essential to absorb the incoming harvest before mandi congestion depressed prices.

    \item \textbf{Subsidized industrial off-take to prevent buyer delays.} When fixed downstream rates, such as the \rupee 71.86 per litre ethanol price~\citep{dataful_ethanol_2026}, squeeze processor margins at the full \rupee 2,400 MSP, rational industrial buyers delay purchases to wait for cheaper distress arrivals. Offering forward contracts at a discounted industrial floor aligned with the forecast 15--20\% price decline (\rupee 1,920--2,040 per quintal) while compensating farmers for the price gap via Direct Benefit Transfer (DBT) directly resolves this incentive mismatch and clears surplus stock early.

    \item \textbf{Activating storage credit to break forced harvest sales.} Without immediate liquidity at harvest, smallholders are forced to sell into a falling market regardless of price. Promoting temporary warehousing under Karnataka's existing Pledge Loan Scheme, which already provides up to \rupee 2.00 lakh for 180 days with interest-free credit for the first 90 days~\citep{karnataka_pledge_loan, dawf_pledge_finance}, offered a ready-made mechanism to help farmers stagger sales, as demonstrated in Kenyan maize markets~\citep{burke2019sell}, even though the forecasts could not pinpoint the exact timing of price recovery.

    \item \textbf{Initiating MSP procurement readiness early.} Since central approvals, farmer registration, and procurement centre setup require weeks of lead time, waiting until peak arrivals guarantees that price support arrives too late. Forecasts projecting prices \chk{15--20\%} below MSP in early October, combined with Kharif acreage reaching 17.30 lakh hectares (up 9.15\%) and output hitting 57.25 lakh tonnes (up 15.31\%)~\citep{upag2026maize}, made initiating registration and centre identification with the Karnataka State Cooperative Marketing Federation (KSCMF) in mid-September an urgent administrative necessity, subject to approvals and storage capacity.

    \item \textbf{Pre-positioning drying and grading infrastructure.} High-moisture harvest arrivals cannot enter institutional procurement channels and suffer steep spot discounts. Because poultry feed buyers enforce a strict 12\% moisture ceiling compared with 14\% for MSP procurement~\citep{karnataka_poultry_maize_2025, krama_faq}, arranging mechanical drying, moisture testing, and grading through KSAMB and APMCs before peak arrivals was a prerequisite for enabling farmers to access institutional buyers and avoid distress sales.

\end{itemize}

The 30-day forecast issued on 13 September, together with information on expanding maize acreage in Karnataka, could have supported advance planning of MSP procurement, ethanol allocations and industrial demand. The 15-day and 7-day forecasts, which indicated a decline to below \rupee 1,850 per quintal by 20 September, could have helped prioritize immediate measures such as mobilizing animal feed demand, activating storage credit and pre-positioning drying and grading infrastructure. As new price, production and arrival data became available, updated forecasts could have informed the introduction, expansion, modification or withdrawal of interventions depending on the magnitude and persistence of the predicted decline.

The forecast generated on 13 September preceded the state's formal procurement request of 21 November by approximately ten weeks. Although rolling forecast updates would have been required beyond mid-October, the September signal provided the lead time needed to operationalize these six complementary measures. While such interventions could not alter aggregate supply fundamentals, acting early would have substantially reduced farmers' exposure to trough harvest prices and distress sales. Quantifying their exact fiscal cost and welfare impact remains an avenue for future research.

\subsection{Takeaway}
\label{sec:davanagere_limits}

Although the forecasts captured the overall decline, they did not
capture sharp daily price fluctuations. Observed prices changed
by up to \rupee \chk{500} per quintal between consecutive reported
days, while the 30-day forecast overestimated prices by up to
\chk{25\%} on days with sharp declines. Incorporating information
on production, market arrivals, produce quality and industrial
demand could help capture such movements. These factors, along
with procurement and storage capacity, are also important for
determining the scale and feasibility of interventions.

Furthermore, the forecast origins and best-performing configurations
were selected retrospectively. The results therefore illustrate the
potential use of forecasts in market decisions, while their operational
performance requires further evaluation across markets and events.

\section{CONCLUSION AND FUTURE WORK}
\subsection{Conclusion}

This paper addressed two obstacles to agricultural price forecasting in India: the poor quality of APMC mandi records, and the open question of whether modern deep and foundation forecasting models suit volatile, non-stationary commodity prices. For the first, we built a preprocessing pipeline covering variety harmonization, data imputation, and a two-stage outlier validation, and released the resulting 20 crop--state combinations of daily prices as \textsc{AgriPriceSeries}. For the second, we benchmarked five deep forecasting architectures, seven zero-shot foundation models, and lightweight baselines at horizons from 7 to 120 days, all scored on the same target dates.

Zero-shot foundation models generally form the strongest group. Toto 2.0 achieves the lowest mean MASE across forecast horizons under $h$-day evaluation (0.86–0.90) and ranks first on nine of the ten crops under all-days evaluation. Although individual models outperform it in some crop–horizon settings (Appendix), Toto 2.0 demonstrates the strongest overall performance across the evaluated horizons. Models trained on individual datasets do not consistently match the leading foundation models: xLSTM-Mixer with the TILDE-Q loss is the best-performing trained configuration (MASE 0.96–0.99), while the baselines perform worse. The benefit of foundation models is largest for volatile crops such as Onion, Potato, and Tomato, and nearly vanishes for Soybean, Maize, and Groundnut.

Two case studies, the October 2024 tomato price spike at Kolar and the 2025 maize price crash in Karnataka, show that price-only forecasts follow price movements once they enter the series and recover the level at which prices settle, but misestimate the timing and magnitude of abrupt changes.
% \subsection{Limitations}

% The trained models share hyperparameters across datasets without per-dataset tuning, and the main results are for a single training seed. The benchmark covers 20 crop--state combinations from the leading producing states only. Trained models and foundation models differ in input length (96 and 512 days) and in input scaling (a $\log(1+y)$ transform with RevIN against raw prices). PCHIP-imputed values are included in the evaluation targets: about 45\% of target days are imputed on average, and up to 93\% for Madhya Pradesh onion. 

\subsection{Future Work}
\label{sec:future}
This work forecasts from price histories alone. Price-only models can follow a shock once it appears in the price series, but they cannot anticipate shocks that originate elsewhere in the supply chain. A natural extension is to add exogenous covariates that lead prices. All covariates must be restricted to information available at the forecast origin.

\paragraph{Supply-side covariates.}
\begin{itemize}
    \item \textbf{Weather.} District-level rainfall, temperature and humidity from reanalysis datasets such as ERA5~\citep{hersbach2020era5}, together with operational weather forecasts, can signal weather-driven supply disruptions and quality concerns before they reach market prices. For perishables such as tomatoes, prolonged rain and humidity can affect supply and quality well before the price response~\citep{pti2024nccf}.

    \item \textbf{Crop conditions and remote sensing.} Satellite vegetation indices, soil moisture, reservoir levels and crop-health indicators give early signals of crop stress and expected production. Combined with district-level agricultural data, they could help identify emerging shocks before harvest volumes and market prices are affected.

    \item \textbf{Acreage and yield.} Acreage estimates, sowing progress, crop-cutting estimates and yield forecasts would allow models to anticipate seasonal production and the resulting gluts or shortages months ahead. These variables matter most for long-horizon forecasts, where price-only models are weakest.

    \item \textbf{Market arrivals.} Daily arrivals, traded quantities and unsold stocks, recorded alongside prices on platforms such as Agmarknet, are direct indicators of local supply--demand conditions. Arrival changes reach prices only after they reach the mandis, as in the November 2024 correction attributed to increased arrivals~\citep{air2024tomato}, and in the 2025 Karnataka maize crash that coincided with new-crop arrivals~\citep{informist_nov2025}.
\end{itemize}

\paragraph{Market-structure and demand covariates.}
\begin{itemize}
    \item \textbf{Inter-state trade and logistics.} Price disruptions propagate across connected markets. Cross-market price panels, origin--destination commodity flows, transport costs, and disruptions to logistics or market access could capture how supply shocks transmit between mandis, and could enter as time-varying predictors.

    \item \textbf{Demand.} Retail demand, consumption trends, seasonal festivals, institutional purchases and food-processing requirements can serve as market-level explanatory variables for demand-driven price movements.

    \item \textbf{Policy signals.} Export--import policy, tariffs, minimum support prices, procurement announcements, buffer-stock levels and market interventions can be encoded as time-varying predictors, so that models capture how policy decisions move prices.

    \item \textbf{Trader behaviour.} Trader inventories, market concentration, hoarding, expectations and bargaining power are important but largely unobserved drivers of prices. Indicators built from trader surveys, transaction records, and market-level trading data could explain fluctuations that supply-side variables cannot account for.
\end{itemize}

\paragraph{Modelling directions.}
Forecasts tend to lag realized prices, so training objectives and evaluation metrics that explicitly penalize delayed responses may help models anticipate price turns rather than follow them. Leading covariates should be paired with such objectives. Beyond covariates, we identify four further directions: (i) fine-tuning foundation models and evaluating them on event studies once their pre-training cutoffs can be verified; (ii) tuning trained models for individual datasets; (iii) producing probabilistic forecasts of price spikes; and (iv) extending event studies to longer horizons, so that forecasts can be assessed for strategic decisions such as procurement planning, trade measures, and acreage advisories.

\subsubsection*{ACKNOWLEDGMENTS}
The authors thank Prof. Lalith Achoth, Prof. Soma Dhavala, Prof. Vedamurthy, Ravi Trivedi, and Inavamsi for their valuable suggestions and agronomic insights.

In the preparation of this document, the authors utilized various AI-powered language models and assistants, including GPT and Claude, to improve writing quality, summarize source materials, and obtain additional insights. All AI-generated content and information were carefully reviewed and independently verified by the authors to ensure factual accuracy and integrity.

Additionally, the authors independently designed and developed the system architectures before employing AI-assisted development tools, including Claude, Antigravity, Cursor, and OpenCode, to support the subsequent coding and implementation process. The generated code and suggestions were diligently reviewed by the authors to ensure correctness, reliability, and adherence to the originally designed architectures.

\bibliography{tmlr}
\bibliographystyle{tmlr}

\clearpage
\appendix

\section{Evaluation Protocols and Aggregate Results}

\subsection{h-day aggregate results} 
\begin{table}[!htbp]
\centering
\caption{Forecasting performance averaged over all 20 crop--state datasets (MSE loss, $h$-day evaluation). Best value per column across all rows in \textbf{bold}.}
\label{tab:results_all}
\footnotesize
\setlength{\tabcolsep}{1.2pt}
\begin{tabular*}{\textwidth}{@{\extracolsep{\fill}}l ccc ccc ccc ccc ccc@{}}
\toprule
 & \multicolumn{3}{c}{\textbf{7-day}} & \multicolumn{3}{c}{\textbf{15-day}} & \multicolumn{3}{c}{\textbf{30-day}} & \multicolumn{3}{c}{\textbf{60-day}} & \multicolumn{3}{c}{\textbf{120-day}} \\
\cmidrule(lr){2-4} \cmidrule(lr){5-7} \cmidrule(lr){8-10} \cmidrule(lr){11-13} \cmidrule(lr){14-16}
\textbf{Model} & MASE & MAPE & $R^2$ & MASE & MAPE & $R^2$ & MASE & MAPE & $R^2$ & MASE & MAPE & $R^2$ & MASE & MAPE & $R^2$ \\
\midrule
xLSTM-Mixer & 1.07 & 0.049 & 0.81 & 1.06 & 0.072 & 0.70 & 1.05 & 0.103 & 0.52 & 1.02 & 0.151 & 0.20 & 1.09 & 0.229 & -0.33 \\
N-BEATS & 1.12 & 0.052 & 0.80 & 1.12 & 0.076 & 0.69 & 1.15 & 0.115 & 0.47 & 1.13 & 0.180 & 0.09 & 1.12 & 0.214 & -0.19 \\
Linear (level + season) & 1.19 & 0.052 & 0.79 & 1.24 & 0.077 & 0.69 & 1.20 & 0.112 & 0.52 & 1.14 & 0.157 & 0.25 & 1.13 & 0.197 & -0.12 \\
Gradient boosting & 1.19 & 0.052 & 0.79 & 1.23 & 0.076 & 0.68 & 1.22 & 0.114 & 0.45 & 1.19 & 0.158 & 0.04 & 1.24 & 0.208 & -0.56 \\
TimesNet & 1.48 & 0.065 & 0.74 & 1.35 & 0.088 & 0.62 & 1.25 & 0.122 & 0.36 & 1.10 & 0.160 & 0.13 & 1.13 & 0.241 & -0.40 \\
DLinear & 1.69 & 0.070 & 0.69 & 1.25 & 0.079 & 0.64 & 1.30 & 0.122 & 0.41 & 1.10 & 0.165 & 0.21 & 1.11 & 0.245 & -0.24 \\
iTransformer & 1.87 & 0.090 & 0.62 & 1.54 & 0.103 & 0.54 & 1.23 & 0.125 & 0.40 & 1.06 & 0.169 & 0.19 & 1.07 & 0.235 & -0.18 \\
PatchTST & 2.41 & 0.082 & 0.54 & 2.11 & 0.100 & 0.49 & 1.65 & 0.123 & 0.36 & 1.62 & 0.175 & -0.04 & 1.40 & 0.202 & -0.22 \\
Seasonal naive & 7.67 & 0.310 & -1.41 & 5.26 & 0.310 & -1.41 & 3.38 & 0.310 & -1.41 & 2.24 & 0.310 & -1.41 & 1.68 & 0.310 & -1.41 \\
Naive (persistence) & 1.00 & 0.048 & 0.77 & 1.00 & 0.069 & 0.66 & 1.00 & 0.103 & 0.46 & 1.00 & 0.156 & 0.14 & 1.00 & 0.212 & -0.17 \\
\midrule
\multicolumn{16}{@{}l}{\textit{foundation models (zero-shot)}} \\
Toto 2.0 & \textbf{0.86} & \textbf{0.041} & \textbf{0.83} & \textbf{0.87} & \textbf{0.061} & \textbf{0.73} & \textbf{0.89} & \textbf{0.092} & \textbf{0.57} & \textbf{0.90} & \textbf{0.138} & \textbf{0.31} & \textbf{0.88} & \textbf{0.176} & \textbf{0.12} \\
Timestral & 0.89 & 0.045 & 0.80 & 0.90 & 0.066 & 0.71 & 0.91 & 0.099 & 0.53 & 0.92 & 0.147 & 0.25 & 0.93 & 0.190 & -0.01 \\
TiRex-2 & 0.91 & 0.044 & 0.81 & 0.93 & 0.064 & 0.71 & 0.93 & 0.096 & 0.55 & 0.93 & 0.141 & 0.30 & 0.94 & 0.187 & 0.03 \\
TimesFM-2.5 & 0.93 & 0.045 & 0.81 & 0.95 & 0.067 & 0.71 & 0.97 & 0.102 & 0.53 & 0.99 & 0.155 & 0.23 & 1.02 & 0.210 & -0.13 \\
Moirai 2.0 & 0.95 & 0.045 & 0.81 & 0.96 & 0.067 & 0.71 & 0.97 & 0.101 & 0.51 & 0.98 & 0.150 & 0.21 & 1.02 & 0.205 & -0.16 \\
Chronos-2 & 0.95 & 0.046 & 0.81 & 0.96 & 0.068 & 0.70 & 0.98 & 0.103 & 0.51 & 1.00 & 0.157 & 0.19 & 1.02 & 0.210 & -0.13 \\
Timer-S1 & 0.99 & 0.047 & 0.81 & 1.00 & 0.069 & 0.71 & 1.01 & 0.104 & 0.51 & 1.05 & 0.159 & 0.18 & 1.15 & 0.219 & -0.31 \\
\bottomrule
\end{tabular*}
\end{table}

\subsection{h-day crop-level ranking} 
\begin{table}[!htbp]
\centering
\caption{Top-3 approaches per crop ranked by mean MASE over the five horizons under $h$-day evaluation. The best approach per crop is in \textbf{bold}.}
\label{tab:crop_top3}
\small
\begin{tabular}{@{}l ll ll ll@{}}
\toprule
\multirow{2}{*}{\textbf{Crop}} & \multicolumn{2}{c}{\textbf{1st}} & \multicolumn{2}{c}{\textbf{2nd}} & \multicolumn{2}{c}{\textbf{3rd}} \\
\cmidrule(lr){2-3} \cmidrule(lr){4-5} \cmidrule(l){6-7}
& \textit{Model} & \textit{MASE} & \textit{Model} & \textit{MASE} & \textit{Model} & \textit{MASE} \\
\midrule
Onion & \textbf{Timestral} & \textbf{0.815} & Toto 2.0 & 0.824 & TimesFM-2.5 & 0.874 \\
Soyabean & \textbf{Toto 2.0} & \textbf{0.854} & TiRex-2 & 0.884 & Timestral & 0.885 \\
Potato & \textbf{Toto 2.0} & \textbf{0.860} & Gradient boosting & 0.910 & Linear (level + season) & 0.930 \\
Groundnut & \textbf{Toto 2.0} & \textbf{0.864} & TiRex-2 & 0.930 & Timestral & 0.946 \\
Paddy & \textbf{Toto 2.0} & \textbf{0.865} & Timestral & 0.913 & Moirai 2.0 & 0.962 \\
Maize & \textbf{Gradient boosting} & \textbf{0.865} & Toto 2.0 & 0.870 & Linear (level + season) & 0.897 \\
Tomato & \textbf{Toto 2.0} & \textbf{0.871} & Gradient boosting & 0.889 & TiRex-2 & 0.905 \\
Cotton & \textbf{Timestral} & \textbf{0.880} & Toto 2.0 & 0.884 & TiRex-2 & 0.890 \\
Bengal Gram & \textbf{Toto 2.0} & \textbf{0.927} & Timestral & 0.952 & TiRex-2 & 0.957 \\
Arecanut & \textbf{Toto 2.0} & \textbf{0.941} & Timestral & 0.943 & Moirai 2.0 & 0.960 \\
\bottomrule
\end{tabular}
\end{table}

\newpage
\section{Loss Function Ablation}
\begin{table}[!htbp]
\centering
\caption{Training loss: MSE vs.\ TILDE-Q, averaged over all 20 crop--state datasets ($h$-day evaluation). The better loss per model and column is in \textbf{bold}.}
\label{tab:ablation_loss}
\footnotesize
\setlength{\tabcolsep}{0.8pt}
\begin{tabular*}{\textwidth}{@{\extracolsep{\fill}}ll ccc ccc ccc ccc ccc@{}}
\toprule
 & & \multicolumn{3}{c}{\textbf{7-day}} & \multicolumn{3}{c}{\textbf{15-day}} & \multicolumn{3}{c}{\textbf{30-day}} & \multicolumn{3}{c}{\textbf{60-day}} & \multicolumn{3}{c}{\textbf{120-day}} \\
\cmidrule(lr){3-5} \cmidrule(lr){6-8} \cmidrule(lr){9-11} \cmidrule(lr){12-14} \cmidrule(lr){15-17}
\textbf{Model} & \textbf{Loss} & MASE & MAPE & $R^2$ & MASE & MAPE & $R^2$ & MASE & MAPE & $R^2$ & MASE & MAPE & $R^2$ & MASE & MAPE & $R^2$ \\
\midrule
PatchTST & MSE & \textbf{2.41} & \textbf{0.082} & \textbf{0.54} & \textbf{2.11} & \textbf{0.100} & \textbf{0.49} & \textbf{1.65} & \textbf{0.123} & \textbf{0.36} & \textbf{1.62} & \textbf{0.175} & \textbf{-0.04} & \textbf{1.40} & \textbf{0.202} & \textbf{-0.22} \\
 & TILDE-Q & 3.27 & 0.096 & 0.30 & 3.05 & 0.110 & 0.13 & 1.69 & 0.128 & 0.33 & 1.78 & 0.182 & -0.24 & 1.51 & \textbf{0.202} & -0.48 \\
\addlinespace
iTransformer & MSE & 1.87 & 0.090 & 0.62 & 1.54 & 0.103 & \textbf{0.54} & \textbf{1.23} & \textbf{0.125} & \textbf{0.40} & \textbf{1.06} & \textbf{0.169} & \textbf{0.19} & \textbf{1.07} & 0.235 & \textbf{-0.18} \\
 & TILDE-Q & \textbf{1.83} & \textbf{0.086} & \textbf{0.63} & \textbf{1.47} & \textbf{0.100} & \textbf{0.54} & 1.25 & 0.130 & 0.39 & 1.08 & 0.172 & 0.17 & \textbf{1.07} & \textbf{0.234} & -0.19 \\
\addlinespace
N-BEATS & MSE & 1.12 & 0.052 & \textbf{0.80} & 1.12 & 0.076 & 0.69 & 1.15 & 0.115 & 0.47 & 1.13 & 0.180 & 0.09 & 1.12 & \textbf{0.214} & -0.19 \\
 & TILDE-Q & \textbf{1.09} & \textbf{0.049} & \textbf{0.80} & \textbf{1.02} & \textbf{0.071} & \textbf{0.70} & \textbf{1.02} & \textbf{0.104} & \textbf{0.50} & \textbf{1.01} & \textbf{0.157} & \textbf{0.22} & \textbf{1.03} & 0.216 & \textbf{-0.10} \\
\addlinespace
xLSTM-Mixer & MSE & 1.07 & 0.049 & \textbf{0.81} & 1.06 & 0.072 & 0.70 & 1.05 & 0.103 & 0.52 & 1.02 & 0.151 & 0.20 & 1.09 & 0.229 & -0.33 \\
 & TILDE-Q & \textbf{0.98} & \textbf{0.047} & \textbf{0.81} & \textbf{0.99} & \textbf{0.067} & \textbf{0.72} & \textbf{0.98} & \textbf{0.099} & \textbf{0.53} & \textbf{0.96} & \textbf{0.147} & \textbf{0.26} & \textbf{0.98} & \textbf{0.202} & \textbf{-0.07} \\
\addlinespace
TimesNet & MSE & 1.48 & 0.065 & \textbf{0.74} & 1.35 & 0.088 & \textbf{0.62} & 1.25 & 0.122 & 0.36 & 1.10 & \textbf{0.160} & \textbf{0.13} & 1.13 & 0.241 & -0.40 \\
 & TILDE-Q & \textbf{1.40} & \textbf{0.063} & \textbf{0.74} & \textbf{1.30} & \textbf{0.085} & \textbf{0.62} & \textbf{1.18} & \textbf{0.116} & \textbf{0.42} & \textbf{1.09} & 0.165 & \textbf{0.13} & \textbf{1.06} & \textbf{0.225} & \textbf{-0.23} \\
\bottomrule
\end{tabular*}
\end{table}

% tighter table spacing so two result tables fit on each appendix page
\setlength{\aboverulesep}{0.2ex}
\setlength{\belowrulesep}{0.2ex}
\setlength{\floatsep}{10pt plus 2pt minus 4pt}

\section{Per Crop-State Results}
\label{sec:appendix}
% This section reports all metrics for every model and crop--state combination.
\subsection{Arecanut - Karnataka}

\begin{table}[!htbp]
\centering
\caption{Results for Arecanut -- Karnataka (MSE loss, $h$-day evaluation).}
\label{tab:appendix_Karnataka_Arecanut_Betelnut_Supari_}
\scriptsize
\setlength{\tabcolsep}{1.2pt}
\renewcommand{\arraystretch}{0.86}
\begin{tabular*}{\textwidth}{@{\extracolsep{\fill}}l *{15}{c}@{}}
\toprule
 & \multicolumn{5}{c}{\textbf{7-day}} & \multicolumn{5}{c}{\textbf{15-day}} & \multicolumn{5}{c}{\textbf{30-day}} \\
\cmidrule(lr){2-6} \cmidrule(lr){7-11} \cmidrule(lr){12-16}
\textbf{Model} & MAE & RMSE & $R^2$ & MAPE & MASE & MAE & RMSE & $R^2$ & MAPE & MASE & MAE & RMSE & $R^2$ & MAPE & MASE \\
\midrule
Linear (level + season) & 1015.8 & 2220.2 & 0.96 & 0.027 & 1.03 & 1293.8 & 2432.9 & 0.95 & 0.034 & 1.04 & 1736.0 & 2789.2 & 0.94 & 0.046 & 1.06 \\
Gradient boosting & 976.4 & 2037.8 & \textbf{0.97} & 0.026 & 0.99 & 1289.3 & 2316.6 & \textbf{0.96} & 0.034 & 1.04 & 1676.2 & 2630.1 & \textbf{0.95} & 0.044 & 1.02 \\
N-BEATS & 1003.1 & 1983.8 & \textbf{0.97} & 0.027 & 1.02 & 1285.1 & 2270.4 & \textbf{0.96} & 0.034 & 1.03 & 1752.0 & 2799.7 & 0.94 & 0.046 & 1.07 \\
xLSTM-Mixer & 1014.7 & 2077.1 & \textbf{0.97} & 0.027 & 1.03 & 1387.5 & 2326.5 & \textbf{0.96} & 0.036 & 1.12 & 1932.6 & 3035.7 & 0.93 & 0.051 & 1.18 \\
TimesNet & 1326.0 & 2286.9 & 0.96 & 0.035 & 1.35 & 1526.1 & 2458.2 & 0.95 & 0.041 & 1.23 & 1933.2 & 2969.5 & 0.93 & 0.051 & 1.18 \\
iTransformer & 1413.2 & 2523.6 & 0.95 & 0.038 & 1.44 & 1640.2 & 2778.0 & 0.94 & 0.043 & 1.32 & 1891.4 & 2928.3 & 0.93 & 0.049 & 1.15 \\
\bottomrule
\end{tabular*}
\end{table}

\begin{table}[!htbp]
\centering
\caption{Results for Arecanut -- Karnataka (MSE loss, all-days evaluation).}
\label{tab:appendix_Karnataka_Arecanut_Betelnut_Supari__allstep}
\scriptsize
\setlength{\tabcolsep}{1.2pt}
\renewcommand{\arraystretch}{0.86}
\begin{tabular*}{\textwidth}{@{\extracolsep{\fill}}l *{15}{c}@{}}
\toprule
 & \multicolumn{5}{c}{\textbf{7-day}} & \multicolumn{5}{c}{\textbf{15-day}} & \multicolumn{5}{c}{\textbf{30-day}} \\
\cmidrule(lr){2-6} \cmidrule(lr){7-11} \cmidrule(lr){12-16}
\textbf{Model} & MAE & RMSE & $R^2$ & MAPE & MASE & MAE & RMSE & $R^2$ & MAPE & MASE & MAE & RMSE & $R^2$ & MAPE & MASE \\
\midrule
N-BEATS & 833.3 & 1686.8 & \textbf{0.98} & 0.022 & 1.18 & 1031.5 & 1855.5 & 0.97 & 0.027 & 1.19 & 1253.9 & 2091.2 & \textbf{0.97} & 0.033 & 1.15 \\
xLSTM-Mixer & 805.7 & 1706.9 & \textbf{0.98} & 0.022 & 1.14 & 1045.7 & 1876.7 & 0.97 & 0.027 & 1.20 & 1332.3 & 2217.1 & 0.96 & 0.035 & 1.22 \\
Linear (level + season) & 789.9 & 1683.0 & \textbf{0.98} & 0.021 & 1.11 & 1003.2 & 1801.6 & 0.97 & 0.026 & 1.15 & 1311.8 & 2074.7 & \textbf{0.97} & 0.034 & 1.20 \\
Gradient boosting & 799.7 & 1629.0 & \textbf{0.98} & 0.021 & 1.13 & 1119.7 & 1970.2 & 0.97 & 0.028 & 1.29 & 1481.2 & 2349.0 & 0.96 & 0.037 & 1.36 \\
TimesNet & 1134.1 & 2042.4 & 0.97 & 0.030 & 1.60 & 1248.0 & 2142.1 & 0.96 & 0.034 & 1.44 & 1519.9 & 2466.7 & 0.95 & 0.041 & 1.39 \\
iTransformer & 1273.1 & 2233.3 & 0.96 & 0.034 & 1.80 & 1391.1 & 2397.8 & 0.96 & 0.038 & 1.60 & 1462.1 & 2369.4 & 0.96 & 0.039 & 1.34 \\
\bottomrule
\end{tabular*}
\end{table}
\clearpage
\subsection{Arecanut - Kerala}

\begin{table}[!htbp]
\centering
\caption{Results for Arecanut -- Kerala (MSE loss, $h$-day evaluation).}
\label{tab:appendix_Kerala_ArecanutBetelnutSupari}
\scriptsize
\setlength{\tabcolsep}{1.5pt}
\renewcommand{\arraystretch}{0.86}
\begin{tabular*}{\textwidth}{@{\extracolsep{\fill}}l *{15}{c}@{}}
\toprule
 & \multicolumn{5}{c}{\textbf{7-day}} & \multicolumn{5}{c}{\textbf{15-day}} & \multicolumn{5}{c}{\textbf{30-day}} \\
\cmidrule(lr){2-6} \cmidrule(lr){7-11} \cmidrule(lr){12-16}
\textbf{Model} & MAE & RMSE & $R^2$ & MAPE & MASE & MAE & RMSE & $R^2$ & MAPE & MASE & MAE & RMSE & $R^2$ & MAPE & MASE \\
\midrule
xLSTM-Mixer & 1205.8 & 2681.9 & 0.77 & 0.036 & 1.29 & 1696.2 & 3547.4 & 0.59 & 0.051 & 1.14 & 2445.2 & 4218.8 & 0.42 & 0.072 & 1.09 \\
Linear (level + season) & 1203.6 & 2655.9 & 0.77 & 0.036 & 1.29 & 1687.8 & 3369.9 & 0.63 & 0.050 & 1.13 & 2392.0 & 4099.1 & 0.46 & 0.071 & 1.06 \\
N-BEATS & 1125.0 & 2642.0 & 0.77 & 0.034 & 1.20 & 1684.1 & 3509.4 & 0.60 & 0.051 & 1.13 & 2393.3 & 4441.4 & 0.36 & 0.072 & 1.07 \\
TimesNet & 1683.5 & 3116.9 & 0.69 & 0.050 & 1.80 & 2190.7 & 3902.5 & 0.51 & 0.066 & 1.47 & 2795.9 & 4779.8 & 0.26 & 0.083 & 1.24 \\
iTransformer & 1887.7 & 3392.2 & 0.63 & 0.057 & 2.02 & 2153.9 & 3893.9 & 0.51 & 0.065 & 1.44 & 2682.8 & 4467.9 & 0.35 & 0.080 & 1.19 \\
Gradient boosting & 1231.1 & 2843.4 & 0.74 & 0.037 & 1.32 & 1797.3 & 3553.4 & 0.59 & 0.054 & 1.20 & 3088.3 & 5274.5 & 0.10 & 0.090 & 1.37 \\
\bottomrule
\end{tabular*}
\end{table}

\begin{table}[!htbp]
\centering
\caption{Results for Arecanut -- Kerala (MSE loss, all-days evaluation).}
\label{tab:appendix_Kerala_ArecanutBetelnutSupari_allstep}
\scriptsize
\setlength{\tabcolsep}{1.5pt}
\renewcommand{\arraystretch}{0.86}
\begin{tabular*}{\textwidth}{@{\extracolsep{\fill}}l *{15}{c}@{}}
\toprule
 & \multicolumn{5}{c}{\textbf{7-day}} & \multicolumn{5}{c}{\textbf{15-day}} & \multicolumn{5}{c}{\textbf{30-day}} \\
\cmidrule(lr){2-6} \cmidrule(lr){7-11} \cmidrule(lr){12-16}
\textbf{Model} & MAE & RMSE & $R^2$ & MAPE & MASE & MAE & RMSE & $R^2$ & MAPE & MASE & MAE & RMSE & $R^2$ & MAPE & MASE \\
\midrule
xLSTM-Mixer & 891.6 & 2101.1 & 0.86 & 0.027 & 1.45 & 1151.7 & 2566.9 & 0.79 & 0.035 & 1.28 & 1540.3 & 2970.0 & 0.72 & 0.045 & 1.19 \\
N-BEATS & 853.8 & 2070.0 & 0.86 & 0.025 & 1.39 & 1189.2 & 2556.7 & 0.79 & 0.035 & 1.32 & 1561.1 & 3011.9 & 0.71 & 0.046 & 1.20 \\
Linear (level + season) & 918.4 & 1965.5 & \textbf{0.88} & 0.026 & 1.49 & 1246.2 & 2377.2 & 0.82 & 0.036 & 1.39 & 1691.4 & 2923.3 & 0.72 & 0.049 & 1.30 \\
Gradient boosting & 863.4 & 2185.3 & 0.85 & 0.026 & 1.40 & 1265.4 & 2696.2 & 0.77 & 0.037 & 1.41 & 1691.7 & 3128.6 & 0.68 & 0.049 & 1.30 \\
TimesNet & 1462.6 & 2802.2 & 0.75 & 0.043 & 2.37 & 1733.7 & 3261.3 & 0.66 & 0.051 & 1.93 & 1976.3 & 3580.5 & 0.59 & 0.058 & 1.52 \\
iTransformer & 1684.9 & 3041.0 & 0.70 & 0.050 & 2.73 & 1909.7 & 3550.0 & 0.60 & 0.057 & 2.13 & 2069.7 & 3665.5 & 0.57 & 0.061 & 1.59 \\
\bottomrule
\end{tabular*}
\end{table}
\clearpage
\subsection{Bengal Gram - Madhya Pradesh}

\begin{table}[!htbp]
\centering
\caption{Results for Bengal Gram -- Madhya Pradesh (MSE loss, $h$-day evaluation).}
\label{tab:appendix_Madhya_Pradesh_Bengal_Gram_Gram__Whole_}
\scriptsize
\setlength{\tabcolsep}{1.5pt}
\renewcommand{\arraystretch}{0.86}
\begin{tabular*}{\textwidth}{@{\extracolsep{\fill}}l *{15}{c}@{}}
\toprule
 & \multicolumn{5}{c}{\textbf{7-day}} & \multicolumn{5}{c}{\textbf{15-day}} & \multicolumn{5}{c}{\textbf{30-day}} \\
\cmidrule(lr){2-6} \cmidrule(lr){7-11} \cmidrule(lr){12-16}
\textbf{Model} & MAE & RMSE & $R^2$ & MAPE & MASE & MAE & RMSE & $R^2$ & MAPE & MASE & MAE & RMSE & $R^2$ & MAPE & MASE \\
\midrule
Linear (level + season) & 348.3 & 607.0 & 0.87 & 0.066 & 1.10 & 443.8 & 730.0 & 0.81 & 0.084 & 1.06 & 585.1 & 910.3 & 0.71 & 0.110 & 1.05 \\
Gradient boosting & 360.6 & 611.2 & 0.87 & 0.068 & 1.14 & 450.5 & 730.7 & 0.81 & 0.085 & 1.08 & 625.8 & 989.2 & 0.66 & 0.117 & 1.13 \\
N-BEATS & 358.0 & 583.7 & 0.88 & 0.070 & 1.13 & 440.9 & 698.4 & 0.83 & 0.084 & 1.05 & 596.6 & 892.9 & 0.72 & 0.114 & 1.07 \\
xLSTM-Mixer & 369.4 & 604.9 & 0.87 & 0.069 & 1.16 & 461.9 & 735.8 & 0.81 & 0.087 & 1.10 & 681.7 & 1019.8 & 0.64 & 0.129 & 1.23 \\
PatchTST & 428.9 & 640.4 & 0.86 & 0.082 & 1.35 & 510.4 & 784.8 & 0.79 & 0.094 & 1.22 & 634.5 & 908.7 & 0.71 & 0.118 & 1.14 \\
TimesNet & 479.6 & 739.6 & 0.81 & 0.091 & 1.51 & 582.4 & 900.9 & 0.72 & 0.113 & 1.39 & 718.3 & 1087.9 & 0.59 & 0.131 & 1.29 \\
\bottomrule
\end{tabular*}
\end{table}

\begin{table}[!htbp]
\centering
\caption{Results for Bengal Gram -- Madhya Pradesh (MSE loss, all-days evaluation).}
\label{tab:appendix_Madhya_Pradesh_Bengal_Gram_Gram__Whole__allstep}
\scriptsize
\setlength{\tabcolsep}{1.5pt}
\renewcommand{\arraystretch}{0.86}
\begin{tabular*}{\textwidth}{@{\extracolsep{\fill}}l *{15}{c}@{}}
\toprule
 & \multicolumn{5}{c}{\textbf{7-day}} & \multicolumn{5}{c}{\textbf{15-day}} & \multicolumn{5}{c}{\textbf{30-day}} \\
\cmidrule(lr){2-6} \cmidrule(lr){7-11} \cmidrule(lr){12-16}
\textbf{Model} & MAE & RMSE & $R^2$ & MAPE & MASE & MAE & RMSE & $R^2$ & MAPE & MASE & MAE & RMSE & $R^2$ & MAPE & MASE \\
\midrule
Linear (level + season) & 248.9 & 450.2 & 0.93 & 0.045 & 1.15 & 310.2 & 515.6 & 0.91 & 0.056 & 1.12 & 390.5 & 615.8 & 0.87 & 0.070 & 1.10 \\
xLSTM-Mixer & 288.6 & 497.0 & 0.91 & 0.054 & 1.33 & 335.5 & 565.9 & 0.89 & 0.063 & 1.22 & 476.1 & 725.3 & 0.82 & 0.090 & 1.34 \\
Gradient boosting & 281.6 & 484.6 & 0.92 & 0.051 & 1.30 & 384.2 & 614.8 & 0.87 & 0.069 & 1.39 & 483.0 & 751.1 & 0.81 & 0.087 & 1.36 \\
N-BEATS & 328.2 & 518.8 & 0.91 & 0.064 & 1.51 & 376.5 & 580.4 & 0.88 & 0.075 & 1.36 & 459.8 & 679.9 & 0.84 & 0.088 & 1.29 \\
PatchTST & 325.6 & 498.7 & 0.91 & 0.062 & 1.50 & 376.1 & 596.8 & 0.88 & 0.068 & 1.36 & 472.9 & 667.4 & 0.85 & 0.092 & 1.33 \\
TimesNet & 410.5 & 650.8 & 0.85 & 0.078 & 1.89 & 474.8 & 733.1 & 0.82 & 0.091 & 1.72 & 549.2 & 872.2 & 0.74 & 0.100 & 1.54 \\
\bottomrule
\end{tabular*}
\end{table}
\clearpage
\subsection{Bengal Gram - Maharashtra}

\begin{table}[!htbp]
\centering
\caption{Results for Bengal Gram -- Maharashtra (MSE loss, $h$-day evaluation).}
\label{tab:appendix_Maharashtra_Bengal_Gram_Gram__Whole_}
\scriptsize
\setlength{\tabcolsep}{1.5pt}
\renewcommand{\arraystretch}{0.86}
\begin{tabular*}{\textwidth}{@{\extracolsep{\fill}}l *{15}{c}@{}}
\toprule
 & \multicolumn{5}{c}{\textbf{7-day}} & \multicolumn{5}{c}{\textbf{15-day}} & \multicolumn{5}{c}{\textbf{30-day}} \\
\cmidrule(lr){2-6} \cmidrule(lr){7-11} \cmidrule(lr){12-16}
\textbf{Model} & MAE & RMSE & $R^2$ & MAPE & MASE & MAE & RMSE & $R^2$ & MAPE & MASE & MAE & RMSE & $R^2$ & MAPE & MASE \\
\midrule
\textbf{Linear (level + season)} & 191.4 & 361.1 & 0.83 & 0.032 & 0.99 & 237.3 & 401.6 & 0.79 & 0.040 & 0.97 & \textbf{296.9} & 449.4 & \textbf{0.74} & \textbf{0.050} & \textbf{0.95} \\
Gradient boosting & 187.1 & 332.9 & 0.85 & 0.032 & 0.96 & 236.6 & 377.7 & 0.81 & 0.040 & 0.97 & 314.5 & 458.3 & 0.72 & 0.053 & 1.01 \\
xLSTM-Mixer & 196.5 & 335.8 & 0.85 & 0.033 & 1.01 & 238.5 & 379.7 & 0.81 & 0.040 & 0.98 & 320.8 & 465.9 & 0.72 & 0.054 & 1.03 \\
N-BEATS & 193.0 & 337.7 & 0.85 & 0.033 & 0.99 & 246.0 & 392.4 & 0.80 & 0.042 & 1.01 & 324.4 & 468.2 & 0.71 & 0.055 & 1.04 \\
TimesNet & 213.3 & 348.6 & 0.84 & 0.036 & 1.10 & 281.1 & 430.2 & 0.76 & 0.048 & 1.15 & 344.5 & 495.5 & 0.68 & 0.058 & 1.10 \\
iTransformer & 268.8 & 408.4 & 0.78 & 0.045 & 1.38 & 306.7 & 450.1 & 0.73 & 0.051 & 1.25 & 345.6 & 499.7 & 0.67 & 0.058 & 1.10 \\
\bottomrule
\end{tabular*}
\end{table}

\begin{table}[!htbp]
\centering
\caption{Results for Bengal Gram -- Maharashtra (MSE loss, all-days evaluation).}
\label{tab:appendix_Maharashtra_Bengal_Gram_Gram__Whole__allstep}
\scriptsize
\setlength{\tabcolsep}{1.5pt}
\renewcommand{\arraystretch}{0.86}
\begin{tabular*}{\textwidth}{@{\extracolsep{\fill}}l *{15}{c}@{}}
\toprule
 & \multicolumn{5}{c}{\textbf{7-day}} & \multicolumn{5}{c}{\textbf{15-day}} & \multicolumn{5}{c}{\textbf{30-day}} \\
\cmidrule(lr){2-6} \cmidrule(lr){7-11} \cmidrule(lr){12-16}
\textbf{Model} & MAE & RMSE & $R^2$ & MAPE & MASE & MAE & RMSE & $R^2$ & MAPE & MASE & MAE & RMSE & $R^2$ & MAPE & MASE \\
\midrule
xLSTM-Mixer & 153.3 & 281.5 & 0.90 & 0.026 & 1.13 & 175.4 & 310.2 & 0.87 & 0.030 & 1.10 & 219.6 & 354.2 & 0.83 & 0.037 & 1.12 \\
N-BEATS & 150.3 & 282.9 & 0.89 & 0.025 & 1.11 & 178.4 & 310.9 & 0.87 & 0.030 & 1.12 & 221.5 & 361.4 & 0.82 & 0.037 & 1.13 \\
Linear (level + season) & 171.0 & 291.5 & 0.89 & 0.028 & 1.26 & 210.1 & 327.7 & 0.86 & 0.034 & 1.32 & 263.1 & 379.9 & 0.80 & 0.042 & 1.35 \\
TimesNet & 183.1 & 311.8 & 0.87 & 0.031 & 1.35 & 205.1 & 336.7 & 0.85 & 0.035 & 1.28 & 295.2 & 461.9 & 0.71 & 0.050 & 1.51 \\
PatchTST & 249.8 & 355.9 & 0.83 & 0.042 & 1.84 & 200.2 & 326.8 & 0.86 & 0.033 & 1.25 & 294.1 & 409.0 & 0.77 & 0.047 & 1.50 \\
Gradient boosting & 151.6 & 279.7 & 0.90 & 0.025 & 1.12 & 202.8 & 325.2 & 0.86 & 0.034 & 1.27 & 287.8 & 413.6 & 0.77 & 0.047 & 1.47 \\
\bottomrule
\end{tabular*}
\end{table}
\clearpage
\subsection{Bengal Gram - Rajasthan}

\begin{table}[!htbp]
\centering
\caption{Results for Bengal Gram -- Rajasthan (MSE loss, $h$-day evaluation).}
\label{tab:appendix_Rajasthan_Bengal_Gram_Gram__Whole_}
\scriptsize
\setlength{\tabcolsep}{1.5pt}
\renewcommand{\arraystretch}{0.86}
\begin{tabular*}{\textwidth}{@{\extracolsep{\fill}}l *{15}{c}@{}}
\toprule
 & \multicolumn{5}{c}{\textbf{7-day}} & \multicolumn{5}{c}{\textbf{15-day}} & \multicolumn{5}{c}{\textbf{30-day}} \\
\cmidrule(lr){2-6} \cmidrule(lr){7-11} \cmidrule(lr){12-16}
\textbf{Model} & MAE & RMSE & $R^2$ & MAPE & MASE & MAE & RMSE & $R^2$ & MAPE & MASE & MAE & RMSE & $R^2$ & MAPE & MASE \\
\midrule
Linear (level + season) & 172.6 & 295.8 & 0.82 & 0.030 & 1.01 & 234.8 & 368.9 & 0.72 & 0.041 & 1.01 & 328.2 & \textbf{470.3} & \textbf{0.55} & 0.057 & 0.99 \\
Gradient boosting & 175.1 & 314.1 & 0.80 & 0.031 & 1.03 & 240.9 & 396.2 & 0.68 & 0.042 & 1.04 & 339.6 & 504.9 & 0.48 & 0.059 & 1.02 \\
xLSTM-Mixer & 181.1 & 308.3 & 0.81 & 0.032 & 1.06 & 228.4 & 368.7 & 0.72 & 0.040 & 0.98 & 338.1 & 483.4 & 0.52 & 0.058 & 1.02 \\
N-BEATS & 175.6 & 301.8 & 0.81 & 0.030 & 1.03 & 246.0 & 380.6 & 0.70 & 0.043 & 1.06 & 369.6 & 519.4 & 0.45 & 0.064 & 1.11 \\
PatchTST & 227.3 & 351.7 & 0.75 & 0.039 & 1.33 & 293.6 & 420.5 & 0.64 & 0.052 & 1.26 & 369.1 & 535.7 & 0.42 & 0.062 & 1.11 \\
TimesNet & 209.2 & 357.5 & 0.74 & 0.036 & 1.23 & 278.6 & 427.5 & 0.63 & 0.048 & 1.20 & 408.9 & 557.2 & 0.37 & 0.071 & 1.23 \\
\bottomrule
\end{tabular*}
\end{table}

\begin{table}[!htbp]
\centering
\caption{Results for Bengal Gram -- Rajasthan (MSE loss, all-days evaluation).}
\label{tab:appendix_Rajasthan_Bengal_Gram_Gram__Whole__allstep}
\scriptsize
\setlength{\tabcolsep}{1.5pt}
\renewcommand{\arraystretch}{0.86}
\begin{tabular*}{\textwidth}{@{\extracolsep{\fill}}l *{15}{c}@{}}
\toprule
 & \multicolumn{5}{c}{\textbf{7-day}} & \multicolumn{5}{c}{\textbf{15-day}} & \multicolumn{5}{c}{\textbf{30-day}} \\
\cmidrule(lr){2-6} \cmidrule(lr){7-11} \cmidrule(lr){12-16}
\textbf{Model} & MAE & RMSE & $R^2$ & MAPE & MASE & MAE & RMSE & $R^2$ & MAPE & MASE & MAE & RMSE & $R^2$ & MAPE & MASE \\
\midrule
Linear (level + season) & 121.9 & 213.5 & \textbf{0.91} & 0.021 & 1.08 & 155.0 & 250.1 & 0.87 & 0.027 & 1.08 & 200.8 & 291.0 & 0.81 & 0.034 & 1.06 \\
xLSTM-Mixer & 136.1 & 239.3 & 0.88 & 0.024 & 1.20 & 155.5 & 261.7 & 0.85 & 0.027 & 1.09 & 194.4 & 283.5 & 0.82 & 0.034 & 1.03 \\
N-BEATS & 131.1 & 238.4 & 0.88 & 0.023 & 1.16 & 167.6 & 281.7 & 0.83 & 0.029 & 1.17 & 221.3 & 319.1 & 0.77 & 0.038 & 1.17 \\
PatchTST & 163.6 & 255.8 & 0.86 & 0.028 & 1.45 & 206.2 & 296.1 & 0.81 & 0.036 & 1.44 & 233.8 & 331.2 & 0.76 & 0.040 & 1.24 \\
Gradient boosting & 139.7 & 253.6 & 0.87 & 0.024 & 1.24 & 208.7 & 320.8 & 0.78 & 0.036 & 1.46 & 296.0 & 404.1 & 0.64 & 0.050 & 1.57 \\
TimesNet & 178.9 & 314.3 & 0.79 & 0.031 & 1.58 & 206.2 & 335.2 & 0.76 & 0.036 & 1.44 & 254.4 & 345.9 & 0.73 & 0.044 & 1.35 \\
\bottomrule
\end{tabular*}
\end{table}
\clearpage
\subsection{Cotton - Gujarat}

\begin{table}[!htbp]
\centering
\caption{Results for Cotton -- Gujarat (MSE loss, $h$-day evaluation).}
\label{tab:appendix_Gujarat_Cotton}
\scriptsize
\setlength{\tabcolsep}{1.5pt}
\renewcommand{\arraystretch}{0.86}
\begin{tabular*}{\textwidth}{@{\extracolsep{\fill}}l *{15}{c}@{}}
\toprule
 & \multicolumn{5}{c}{\textbf{7-day}} & \multicolumn{5}{c}{\textbf{15-day}} & \multicolumn{5}{c}{\textbf{30-day}} \\
\cmidrule(lr){2-6} \cmidrule(lr){7-11} \cmidrule(lr){12-16}
\textbf{Model} & MAE & RMSE & $R^2$ & MAPE & MASE & MAE & RMSE & $R^2$ & MAPE & MASE & MAE & RMSE & $R^2$ & MAPE & MASE \\
\midrule
N-BEATS & 169.6 & 268.5 & 0.67 & 0.024 & 0.99 & 226.9 & 346.4 & 0.45 & 0.033 & 0.99 & 280.5 & 407.0 & 0.23 & 0.040 & 0.95 \\
xLSTM-Mixer & 185.3 & 290.8 & 0.61 & 0.027 & 1.08 & 241.8 & 361.4 & 0.40 & 0.035 & 1.05 & 308.6 & 436.6 & 0.12 & 0.044 & 1.05 \\
Linear (level + season) & 180.5 & 276.5 & 0.65 & 0.026 & 1.05 & 237.4 & 342.6 & 0.46 & 0.034 & 1.03 & 307.5 & 416.0 & 0.20 & 0.044 & 1.04 \\
Gradient boosting & 174.7 & 280.4 & 0.64 & 0.025 & 1.02 & 233.7 & 352.6 & 0.43 & 0.034 & 1.02 & 301.3 & 429.2 & 0.15 & 0.043 & 1.02 \\
iTransformer & 240.4 & 346.2 & 0.45 & 0.035 & 1.40 & 272.6 & 387.1 & 0.31 & 0.039 & 1.19 & 305.4 & 415.2 & 0.20 & 0.044 & 1.04 \\
TimesNet & 216.6 & 314.8 & 0.54 & 0.031 & 1.26 & 273.3 & 389.7 & 0.30 & 0.039 & 1.19 & 313.8 & 432.2 & 0.14 & 0.045 & 1.06 \\
\bottomrule
\end{tabular*}
\end{table}

\begin{table}[!htbp]
\centering
\caption{Results for Cotton -- Gujarat (MSE loss, all-days evaluation).}
\label{tab:appendix_Gujarat_Cotton_allstep}
\scriptsize
\setlength{\tabcolsep}{1.5pt}
\renewcommand{\arraystretch}{0.86}
\begin{tabular*}{\textwidth}{@{\extracolsep{\fill}}l *{15}{c}@{}}
\toprule
 & \multicolumn{5}{c}{\textbf{7-day}} & \multicolumn{5}{c}{\textbf{15-day}} & \multicolumn{5}{c}{\textbf{30-day}} \\
\cmidrule(lr){2-6} \cmidrule(lr){7-11} \cmidrule(lr){12-16}
\textbf{Model} & MAE & RMSE & $R^2$ & MAPE & MASE & MAE & RMSE & $R^2$ & MAPE & MASE & MAE & RMSE & $R^2$ & MAPE & MASE \\
\midrule
N-BEATS & 130.6 & 212.7 & 0.79 & 0.019 & 1.11 & 152.6 & 245.1 & 0.72 & 0.022 & 1.04 & 200.1 & 298.7 & 0.57 & 0.029 & 1.08 \\
xLSTM-Mixer & 136.5 & 222.8 & 0.77 & 0.020 & 1.16 & 173.1 & 268.6 & 0.66 & 0.025 & 1.18 & 228.1 & 335.6 & 0.46 & 0.033 & 1.24 \\
Gradient boosting & 126.2 & 211.4 & 0.79 & 0.018 & 1.07 & 170.1 & 258.7 & 0.69 & 0.024 & 1.16 & 239.4 & 334.1 & 0.46 & 0.034 & 1.30 \\
TimesNet & 188.4 & 279.1 & 0.64 & 0.027 & 1.60 & 238.1 & 339.4 & 0.46 & 0.034 & 1.63 & 252.6 & 356.0 & 0.39 & 0.036 & 1.37 \\
iTransformer & 231.8 & 331.9 & 0.49 & 0.033 & 1.97 & 231.3 & 336.0 & 0.47 & 0.033 & 1.58 & 257.4 & 366.2 & 0.35 & 0.037 & 1.40 \\
DLinear & 233.1 & 324.3 & 0.51 & 0.033 & 1.98 & 253.6 & 351.1 & 0.42 & 0.036 & 1.74 & 278.7 & 381.2 & 0.30 & 0.040 & 1.51 \\
\bottomrule
\end{tabular*}
\end{table}
\clearpage
\subsection{Groundnut - Gujarat}

\begin{table}[!htbp]
\centering
\caption{Results for Groundnut -- Gujarat (MSE loss, $h$-day evaluation).}
\label{tab:appendix_Gujarat_Groundnut}
\scriptsize
\setlength{\tabcolsep}{1.5pt}
\renewcommand{\arraystretch}{0.86}
\begin{tabular*}{\textwidth}{@{\extracolsep{\fill}}l *{15}{c}@{}}
\toprule
 & \multicolumn{5}{c}{\textbf{7-day}} & \multicolumn{5}{c}{\textbf{15-day}} & \multicolumn{5}{c}{\textbf{30-day}} \\
\cmidrule(lr){2-6} \cmidrule(lr){7-11} \cmidrule(lr){12-16}
\textbf{Model} & MAE & RMSE & $R^2$ & MAPE & MASE & MAE & RMSE & $R^2$ & MAPE & MASE & MAE & RMSE & $R^2$ & MAPE & MASE \\
\midrule
xLSTM-Mixer & 190.5 & 312.0 & 0.73 & 0.036 & 0.98 & 223.4 & 342.0 & 0.67 & 0.043 & 0.95 & 269.9 & 398.4 & 0.56 & 0.052 & 0.95 \\
N-BEATS & 185.8 & 300.2 & 0.75 & 0.036 & 0.96 & 233.8 & 351.2 & 0.66 & 0.045 & 0.99 & 319.5 & 436.6 & 0.47 & 0.061 & 1.12 \\
DLinear & 260.4 & 373.8 & 0.61 & 0.050 & 1.34 & 259.1 & 380.0 & 0.60 & 0.050 & 1.10 & 355.4 & 474.1 & 0.37 & 0.068 & 1.25 \\
iTransformer & 238.4 & 355.6 & 0.65 & 0.046 & 1.23 & 266.4 & 395.0 & 0.56 & 0.051 & 1.13 & 303.3 & 435.1 & 0.47 & 0.058 & 1.06 \\
TimesNet & 213.0 & 328.2 & 0.70 & 0.041 & 1.10 & 257.9 & 384.2 & 0.59 & 0.049 & 1.10 & 294.8 & 421.7 & 0.50 & 0.056 & 1.03 \\
Gradient boosting & 191.5 & 302.8 & 0.74 & 0.037 & 0.99 & 240.0 & 354.6 & 0.65 & 0.046 & 1.02 & 309.9 & 424.2 & 0.50 & 0.059 & 1.09 \\
\bottomrule
\end{tabular*}
\end{table}

\begin{table}[!htbp]
\centering
\caption{Results for Groundnut -- Gujarat (MSE loss, all-days evaluation).}
\label{tab:appendix_Gujarat_Groundnut_allstep}
\scriptsize
\setlength{\tabcolsep}{1.5pt}
\renewcommand{\arraystretch}{0.86}
\begin{tabular*}{\textwidth}{@{\extracolsep{\fill}}l *{15}{c}@{}}
\toprule
 & \multicolumn{5}{c}{\textbf{7-day}} & \multicolumn{5}{c}{\textbf{15-day}} & \multicolumn{5}{c}{\textbf{30-day}} \\
\cmidrule(lr){2-6} \cmidrule(lr){7-11} \cmidrule(lr){12-16}
\textbf{Model} & MAE & RMSE & $R^2$ & MAPE & MASE & MAE & RMSE & $R^2$ & MAPE & MASE & MAE & RMSE & $R^2$ & MAPE & MASE \\
\midrule
Linear (level + season) & 141.2 & 228.2 & 0.85 & 0.027 & 1.07 & 162.4 & 254.4 & 0.81 & 0.031 & 1.06 & 188.4 & 285.1 & 0.75 & 0.036 & 1.05 \\
xLSTM-Mixer & 149.0 & 249.2 & 0.82 & 0.029 & 1.13 & 168.9 & 268.5 & 0.79 & 0.033 & 1.10 & 193.8 & 301.9 & 0.72 & 0.038 & 1.08 \\
N-BEATS & 146.2 & 242.7 & 0.83 & 0.028 & 1.11 & 175.8 & 278.5 & 0.77 & 0.034 & 1.15 & 209.3 & 312.9 & 0.70 & 0.041 & 1.17 \\
TimesNet & 196.8 & 310.3 & 0.73 & 0.038 & 1.49 & 211.8 & 324.5 & 0.69 & 0.041 & 1.38 & 230.9 & 346.5 & 0.64 & 0.045 & 1.29 \\
iTransformer & 218.8 & 336.4 & 0.68 & 0.042 & 1.66 & 233.8 & 353.5 & 0.63 & 0.045 & 1.53 & 246.2 & 365.3 & 0.60 & 0.048 & 1.37 \\
Gradient boosting & 153.3 & 242.4 & 0.83 & 0.029 & 1.16 & 193.7 & 287.5 & 0.76 & 0.037 & 1.26 & 260.3 & 359.8 & 0.61 & 0.050 & 1.45 \\
\bottomrule
\end{tabular*}
\end{table}
\clearpage
\subsection{Maize - Madhya Pradesh}

\begin{table}[!htbp]
\centering
\caption{Results for Maize -- Madhya Pradesh (MSE loss, $h$-day evaluation).}
\label{tab:appendix_Madhya_Pradesh_Maize}
\scriptsize
\setlength{\tabcolsep}{1.5pt}
\renewcommand{\arraystretch}{0.86}
\begin{tabular*}{\textwidth}{@{\extracolsep{\fill}}l *{15}{c}@{}}
\toprule
 & \multicolumn{5}{c}{\textbf{7-day}} & \multicolumn{5}{c}{\textbf{15-day}} & \multicolumn{5}{c}{\textbf{30-day}} \\
\cmidrule(lr){2-6} \cmidrule(lr){7-11} \cmidrule(lr){12-16}
\textbf{Model} & MAE & RMSE & $R^2$ & MAPE & MASE & MAE & RMSE & $R^2$ & MAPE & MASE & MAE & RMSE & $R^2$ & MAPE & MASE \\
\midrule
\textbf{Gradient boosting} & 122.4 & 183.9 & 0.62 & 0.064 & 0.91 & 137.1 & \textbf{197.7} & \textbf{0.56} & 0.072 & 0.89 & \textbf{160.4} & \textbf{222.4} & \textbf{0.44} & \textbf{0.085} & \textbf{0.86} \\
Linear (level + season) & 127.4 & 194.0 & 0.57 & 0.066 & 0.95 & 143.4 & 212.4 & 0.49 & 0.075 & 0.93 & 168.3 & 239.0 & 0.35 & 0.088 & 0.90 \\
N-BEATS & 122.0 & 179.4 & 0.64 & 0.063 & 0.91 & 139.6 & 205.3 & 0.52 & 0.073 & 0.91 & 177.4 & 249.1 & 0.30 & 0.094 & 0.95 \\
xLSTM-Mixer & 120.6 & 177.9 & 0.64 & 0.063 & 0.90 & 141.8 & 203.0 & 0.53 & 0.074 & 0.92 & 174.4 & 239.1 & 0.35 & 0.090 & 0.93 \\
TimesNet & 132.6 & 185.1 & 0.61 & 0.068 & 0.99 & 146.2 & 201.5 & 0.54 & 0.075 & 0.95 & 173.3 & 233.7 & 0.38 & 0.091 & 0.93 \\
iTransformer & 159.5 & 222.8 & 0.44 & 0.084 & 1.19 & 169.1 & 235.1 & 0.38 & 0.089 & 1.10 & 189.8 & 261.9 & 0.22 & 0.101 & 1.01 \\
\bottomrule
\end{tabular*}
\end{table}

\begin{table}[!htbp]
\centering
\caption{Results for Maize -- Madhya Pradesh (MSE loss, all-days evaluation).}
\label{tab:appendix_Madhya_Pradesh_Maize_allstep}
\scriptsize
\setlength{\tabcolsep}{1.5pt}
\renewcommand{\arraystretch}{0.86}
\begin{tabular*}{\textwidth}{@{\extracolsep{\fill}}l *{15}{c}@{}}
\toprule
 & \multicolumn{5}{c}{\textbf{7-day}} & \multicolumn{5}{c}{\textbf{15-day}} & \multicolumn{5}{c}{\textbf{30-day}} \\
\cmidrule(lr){2-6} \cmidrule(lr){7-11} \cmidrule(lr){12-16}
\textbf{Model} & MAE & RMSE & $R^2$ & MAPE & MASE & MAE & RMSE & $R^2$ & MAPE & MASE & MAE & RMSE & $R^2$ & MAPE & MASE \\
\midrule
xLSTM-Mixer & 104.8 & 155.7 & 0.72 & 0.054 & 1.06 & 116.3 & 169.3 & 0.67 & 0.060 & 1.08 & 131.9 & 186.2 & 0.60 & 0.068 & 1.08 \\
N-BEATS & 105.8 & 156.4 & 0.72 & 0.054 & 1.07 & 115.2 & 169.4 & 0.67 & 0.060 & 1.07 & 137.4 & 190.8 & 0.58 & 0.071 & 1.12 \\
Linear (level + season) & 110.0 & 158.2 & 0.72 & 0.055 & 1.11 & 121.5 & 169.6 & 0.67 & 0.060 & 1.13 & 139.7 & 188.3 & 0.59 & 0.069 & 1.14 \\
TimesNet & 118.3 & 169.0 & 0.68 & 0.060 & 1.20 & 128.3 & 181.1 & 0.63 & 0.065 & 1.19 & 148.4 & 205.6 & 0.51 & 0.078 & 1.21 \\
Gradient boosting & 104.5 & 155.6 & 0.72 & 0.053 & 1.06 & 119.2 & 166.8 & 0.68 & 0.060 & 1.11 & 143.0 & 188.7 & 0.59 & 0.071 & 1.17 \\
iTransformer & 152.1 & 212.8 & 0.48 & 0.080 & 1.54 & 160.6 & 219.2 & 0.45 & 0.084 & 1.49 & 155.7 & 218.9 & 0.44 & 0.082 & 1.27 \\
\bottomrule
\end{tabular*}
\end{table}
\clearpage
\subsection{Onion - Madhya Pradesh}

\begin{table}[!htbp]
\centering
\caption{Results for Onion -- Madhya Pradesh (MSE loss, $h$-day evaluation).}
\label{tab:appendix_Madhya_Pradesh_Onion}
\scriptsize
\setlength{\tabcolsep}{1.5pt}
\renewcommand{\arraystretch}{0.86}
\begin{tabular*}{\textwidth}{@{\extracolsep{\fill}}l *{15}{c}@{}}
\toprule
 & \multicolumn{5}{c}{\textbf{7-day}} & \multicolumn{5}{c}{\textbf{15-day}} & \multicolumn{5}{c}{\textbf{30-day}} \\
\cmidrule(lr){2-6} \cmidrule(lr){7-11} \cmidrule(lr){12-16}
\textbf{Model} & MAE & RMSE & $R^2$ & MAPE & MASE & MAE & RMSE & $R^2$ & MAPE & MASE & MAE & RMSE & $R^2$ & MAPE & MASE \\
\midrule
xLSTM-Mixer & 26.69 & 56.15 & 0.98 & 0.024 & 1.71 & 43.91 & 93.67 & 0.95 & 0.039 & 1.72 & 85.77 & 208.5 & 0.77 & 0.074 & 1.43 \\
DLinear & 41.45 & 68.00 & 0.98 & 0.034 & 2.65 & 39.11 & 91.69 & 0.96 & 0.035 & 1.54 & 87.33 & 194.3 & 0.80 & 0.077 & 1.46 \\
TimesNet & 36.57 & 87.65 & 0.96 & 0.031 & 2.34 & 55.10 & 130.6 & 0.91 & 0.044 & 2.16 & 127.7 & 372.6 & 0.26 & 0.108 & 2.13 \\
N-BEATS & 30.19 & 54.67 & 0.98 & 0.027 & 1.93 & 55.18 & 95.65 & 0.95 & 0.049 & 2.17 & 143.3 & 243.1 & 0.68 & 0.123 & 2.39 \\
iTransformer & 52.45 & 106.4 & 0.94 & 0.044 & 3.36 & 79.10 & 185.5 & 0.82 & 0.068 & 3.11 & 93.91 & 197.7 & 0.79 & 0.081 & 1.57 \\
Linear (level + season) & 41.27 & 62.65 & 0.98 & 0.035 & 2.64 & 86.01 & 116.5 & 0.93 & 0.072 & 3.38 & 161.7 & 232.1 & 0.71 & 0.136 & 2.69 \\
\bottomrule
\end{tabular*}
\end{table}

\begin{table}[!htbp]
\centering
\caption{Results for Onion -- Madhya Pradesh (MSE loss, all-days evaluation).}
\label{tab:appendix_Madhya_Pradesh_Onion_allstep}
\scriptsize
\setlength{\tabcolsep}{1.5pt}
\renewcommand{\arraystretch}{0.86}
\begin{tabular*}{\textwidth}{@{\extracolsep{\fill}}l *{15}{c}@{}}
\toprule
 & \multicolumn{5}{c}{\textbf{7-day}} & \multicolumn{5}{c}{\textbf{15-day}} & \multicolumn{5}{c}{\textbf{30-day}} \\
\cmidrule(lr){2-6} \cmidrule(lr){7-11} \cmidrule(lr){12-16}
\textbf{Model} & MAE & RMSE & $R^2$ & MAPE & MASE & MAE & RMSE & $R^2$ & MAPE & MASE & MAE & RMSE & $R^2$ & MAPE & MASE \\
\midrule
xLSTM-Mixer & 16.45 & 40.31 & \textbf{0.99} & 0.015 & 1.56 & 29.33 & 58.11 & 0.98 & 0.026 & 2.00 & 34.38 & 66.57 & 0.98 & 0.032 & 1.57 \\
TimesNet & 26.01 & 65.04 & 0.98 & 0.022 & 2.47 & 33.58 & 87.23 & 0.96 & 0.028 & 2.29 & 51.28 & 132.9 & 0.90 & 0.044 & 2.35 \\
DLinear & 30.10 & 55.62 & 0.98 & 0.027 & 2.85 & 47.96 & 80.73 & 0.96 & 0.043 & 3.27 & 51.50 & 78.70 & 0.97 & 0.047 & 2.36 \\
N-BEATS & 27.75 & 46.00 & \textbf{0.99} & 0.025 & 2.63 & 33.32 & 57.73 & 0.98 & 0.029 & 2.27 & 53.76 & 73.81 & 0.97 & 0.053 & 2.46 \\
iTransformer & 52.07 & 96.68 & 0.95 & 0.046 & 4.94 & 51.75 & 92.88 & 0.95 & 0.044 & 3.53 & 54.95 & 90.28 & 0.96 & 0.048 & 2.52 \\
PatchTST & 54.49 & 72.38 & 0.97 & 0.042 & 5.17 & 42.16 & 59.66 & 0.98 & 0.040 & 2.88 & 119.0 & 165.2 & 0.85 & 0.085 & 5.45 \\
\bottomrule
\end{tabular*}
\end{table}
\clearpage
\subsection{Onion - Maharashtra}

\begin{table}[!htbp]
\centering
\caption{Results for Onion -- Maharashtra (MSE loss, $h$-day evaluation).}
\label{tab:appendix_Maharashtra_Onion}
\scriptsize
\setlength{\tabcolsep}{1.5pt}
\renewcommand{\arraystretch}{0.86}
\begin{tabular*}{\textwidth}{@{\extracolsep{\fill}}l *{15}{c}@{}}
\toprule
 & \multicolumn{5}{c}{\textbf{7-day}} & \multicolumn{5}{c}{\textbf{15-day}} & \multicolumn{5}{c}{\textbf{30-day}} \\
\cmidrule(lr){2-6} \cmidrule(lr){7-11} \cmidrule(lr){12-16}
\textbf{Model} & MAE & RMSE & $R^2$ & MAPE & MASE & MAE & RMSE & $R^2$ & MAPE & MASE & MAE & RMSE & $R^2$ & MAPE & MASE \\
\midrule
Linear (level + season) & 218.4 & 375.3 & 0.87 & 0.116 & 1.03 & 304.1 & 462.0 & \textbf{0.80} & 0.165 & 1.01 & 424.6 & \textbf{588.8} & \textbf{0.67} & 0.237 & 0.96 \\
PatchTST & 254.6 & 404.9 & 0.84 & 0.134 & 1.20 & 302.4 & 463.2 & 0.79 & 0.154 & 1.01 & 417.3 & 612.3 & 0.64 & 0.205 & 0.95 \\
Gradient boosting & 215.7 & 370.6 & 0.87 & 0.111 & 1.01 & 301.2 & 467.9 & 0.79 & 0.155 & 1.00 & 429.0 & 621.2 & 0.63 & 0.230 & 0.98 \\
xLSTM-Mixer & 213.9 & 356.6 & 0.88 & 0.113 & 1.00 & 309.3 & 466.6 & 0.79 & 0.165 & 1.03 & 431.1 & 672.3 & 0.57 & 0.223 & 0.98 \\
N-BEATS & 227.1 & 377.3 & 0.86 & 0.119 & 1.07 & 344.1 & 515.7 & 0.75 & 0.183 & 1.15 & 494.7 & 702.1 & 0.53 & 0.271 & 1.12 \\
DLinear & 267.1 & 423.5 & 0.83 & 0.135 & 1.25 & 311.3 & 486.6 & 0.77 & 0.162 & 1.04 & 494.6 & 704.8 & 0.52 & 0.254 & 1.12 \\
\bottomrule
\end{tabular*}
\end{table}

\begin{table}[!htbp]
\centering
\caption{Results for Onion -- Maharashtra (MSE loss, all-days evaluation).}
\label{tab:appendix_Maharashtra_Onion_allstep}
\scriptsize
\setlength{\tabcolsep}{1.5pt}
\renewcommand{\arraystretch}{0.86}
\begin{tabular*}{\textwidth}{@{\extracolsep{\fill}}l *{15}{c}@{}}
\toprule
 & \multicolumn{5}{c}{\textbf{7-day}} & \multicolumn{5}{c}{\textbf{15-day}} & \multicolumn{5}{c}{\textbf{30-day}} \\
\cmidrule(lr){2-6} \cmidrule(lr){7-11} \cmidrule(lr){12-16}
\textbf{Model} & MAE & RMSE & $R^2$ & MAPE & MASE & MAE & RMSE & $R^2$ & MAPE & MASE & MAE & RMSE & $R^2$ & MAPE & MASE \\
\midrule
xLSTM-Mixer & 153.3 & 271.6 & 0.93 & 0.080 & 1.11 & 198.1 & 333.7 & 0.90 & 0.102 & 1.08 & 253.8 & 413.7 & 0.84 & 0.127 & 1.04 \\
N-BEATS & 159.0 & 280.5 & 0.93 & 0.081 & 1.15 & 212.2 & 333.0 & 0.90 & 0.112 & 1.16 & 301.7 & 447.8 & 0.82 & 0.145 & 1.23 \\
Linear (level + season) & 148.4 & 265.6 & 0.93 & 0.075 & 1.07 & 199.4 & 320.4 & 0.90 & 0.100 & 1.09 & 270.0 & 400.6 & 0.85 & 0.132 & 1.10 \\
Gradient boosting & 157.5 & 271.6 & 0.93 & 0.081 & 1.14 & 216.6 & 333.1 & 0.90 & 0.112 & 1.18 & 283.9 & 405.1 & 0.85 & 0.147 & 1.16 \\
PatchTST & 209.5 & 325.8 & 0.90 & 0.110 & 1.51 & 198.8 & 326.6 & 0.90 & 0.101 & 1.09 & 241.4 & \textbf{383.5} & \textbf{0.87} & 0.118 & 0.99 \\
TimesNet & 230.2 & 371.1 & 0.87 & 0.121 & 1.66 & 267.7 & 415.5 & 0.84 & 0.141 & 1.46 & 356.0 & 545.0 & 0.73 & 0.188 & 1.46 \\
\bottomrule
\end{tabular*}
\end{table}
\clearpage
\subsection{Paddy - Uttar Pradesh}

\begin{table}[!htbp]
\centering
\caption{Results for Paddy -- Uttar Pradesh (MSE loss, $h$-day evaluation).}
\label{tab:appendix_Uttar_Pradesh_Paddy_Common_}
\scriptsize
\setlength{\tabcolsep}{1.5pt}
\renewcommand{\arraystretch}{0.86}
\begin{tabular*}{\textwidth}{@{\extracolsep{\fill}}l *{15}{c}@{}}
\toprule
 & \multicolumn{5}{c}{\textbf{7-day}} & \multicolumn{5}{c}{\textbf{15-day}} & \multicolumn{5}{c}{\textbf{30-day}} \\
\cmidrule(lr){2-6} \cmidrule(lr){7-11} \cmidrule(lr){12-16}
\textbf{Model} & MAE & RMSE & $R^2$ & MAPE & MASE & MAE & RMSE & $R^2$ & MAPE & MASE & MAE & RMSE & $R^2$ & MAPE & MASE \\
\midrule
xLSTM-Mixer & 26.35 & 52.62 & \textbf{0.94} & 0.013 & 1.07 & 37.65 & 66.21 & 0.90 & 0.018 & 1.08 & 52.19 & 82.79 & 0.85 & 0.025 & 1.07 \\
N-BEATS & 26.93 & 52.85 & \textbf{0.94} & 0.013 & 1.10 & 38.96 & 65.71 & 0.90 & 0.019 & 1.12 & 52.96 & 83.12 & 0.85 & 0.026 & 1.09 \\
Linear (level + season) & 27.06 & 56.17 & 0.93 & 0.013 & 1.10 & 38.11 & 66.98 & 0.90 & 0.018 & 1.10 & 53.35 & 83.89 & 0.84 & 0.026 & 1.09 \\
Gradient boosting & 27.81 & 55.98 & 0.93 & 0.014 & 1.13 & 40.81 & 73.47 & 0.88 & 0.020 & 1.17 & 56.36 & 92.28 & 0.81 & 0.027 & 1.16 \\
iTransformer & 38.04 & 63.95 & 0.91 & 0.018 & 1.55 & 45.93 & 73.51 & 0.88 & 0.022 & 1.32 & 56.89 & 87.14 & 0.83 & 0.027 & 1.17 \\
TimesNet & 45.10 & 73.73 & 0.88 & 0.022 & 1.84 & 53.38 & 84.73 & 0.84 & 0.026 & 1.53 & 70.21 & 105.0 & 0.75 & 0.034 & 1.44 \\
\bottomrule
\end{tabular*}
\end{table}

\begin{table}[!htbp]
\centering
\caption{Results for Paddy -- Uttar Pradesh (MSE loss, all-days evaluation).}
\label{tab:appendix_Uttar_Pradesh_Paddy_Common__allstep}
\scriptsize
\setlength{\tabcolsep}{1.5pt}
\renewcommand{\arraystretch}{0.86}
\begin{tabular*}{\textwidth}{@{\extracolsep{\fill}}l *{15}{c}@{}}
\toprule
 & \multicolumn{5}{c}{\textbf{7-day}} & \multicolumn{5}{c}{\textbf{15-day}} & \multicolumn{5}{c}{\textbf{30-day}} \\
\cmidrule(lr){2-6} \cmidrule(lr){7-11} \cmidrule(lr){12-16}
\textbf{Model} & MAE & RMSE & $R^2$ & MAPE & MASE & MAE & RMSE & $R^2$ & MAPE & MASE & MAE & RMSE & $R^2$ & MAPE & MASE \\
\midrule
xLSTM-Mixer & 18.40 & 40.25 & 0.96 & 0.009 & 1.11 & 24.43 & 46.98 & 0.95 & 0.012 & 1.10 & 32.41 & 56.00 & 0.93 & 0.016 & 1.08 \\
N-BEATS & 19.35 & 40.69 & 0.96 & 0.009 & 1.17 & 25.06 & 46.81 & 0.95 & 0.012 & 1.13 & 36.56 & 56.98 & 0.93 & 0.017 & 1.22 \\
iTransformer & 34.41 & 56.98 & 0.93 & 0.017 & 2.08 & 36.21 & 59.76 & 0.92 & 0.017 & 1.63 & 40.94 & 66.70 & 0.90 & 0.020 & 1.36 \\
TimesNet & 38.29 & 63.59 & 0.91 & 0.019 & 2.32 & 40.04 & 64.16 & 0.91 & 0.019 & 1.80 & 52.07 & 79.84 & 0.86 & 0.025 & 1.73 \\
DLinear & 46.04 & 70.39 & 0.89 & 0.022 & 2.79 & 50.37 & 76.13 & 0.87 & 0.024 & 2.27 & 54.60 & 81.74 & 0.85 & 0.027 & 1.82 \\
Linear (level + season) & 36.23 & 56.41 & 0.93 & 0.017 & 2.19 & 47.02 & 66.33 & 0.90 & 0.022 & 2.12 & 65.22 & 83.85 & 0.84 & 0.030 & 2.17 \\
\bottomrule
\end{tabular*}
\end{table}
\clearpage
\subsection{Paddy - West Bengal}

\begin{table}[!htbp]
\centering
\caption{Results for Paddy -- West Bengal (MSE loss, $h$-day evaluation).}
\label{tab:appendix_West_Bengal_Paddy_Common_}
\scriptsize
\setlength{\tabcolsep}{1.5pt}
\renewcommand{\arraystretch}{0.86}
\begin{tabular*}{\textwidth}{@{\extracolsep{\fill}}l *{15}{c}@{}}
\toprule
 & \multicolumn{5}{c}{\textbf{7-day}} & \multicolumn{5}{c}{\textbf{15-day}} & \multicolumn{5}{c}{\textbf{30-day}} \\
\cmidrule(lr){2-6} \cmidrule(lr){7-11} \cmidrule(lr){12-16}
\textbf{Model} & MAE & RMSE & $R^2$ & MAPE & MASE & MAE & RMSE & $R^2$ & MAPE & MASE & MAE & RMSE & $R^2$ & MAPE & MASE \\
\midrule
Gradient boosting & 10.15 & \textbf{55.42} & \textbf{0.88} & 0.004 & 1.07 & 15.32 & 59.06 & 0.86 & 0.006 & 1.20 & 20.65 & 62.19 & \textbf{0.85} & 0.009 & 1.13 \\
xLSTM-Mixer & 10.22 & 56.44 & 0.87 & 0.004 & 1.08 & 14.18 & 58.22 & \textbf{0.87} & 0.006 & 1.11 & 21.53 & 65.42 & 0.83 & 0.009 & 1.17 \\
N-BEATS & 11.23 & 57.43 & 0.87 & 0.005 & 1.19 & 15.03 & 60.05 & 0.86 & 0.006 & 1.18 & 23.29 & 62.66 & \textbf{0.85} & 0.010 & 1.27 \\
Linear (level + season) & 14.65 & 68.21 & 0.82 & 0.006 & 1.55 & 20.21 & 69.87 & 0.81 & 0.008 & 1.58 & 29.35 & 73.75 & 0.79 & 0.012 & 1.60 \\
iTransformer & 19.21 & 63.76 & 0.84 & 0.008 & 2.03 & 23.65 & 65.87 & 0.83 & 0.010 & 1.85 & 26.75 & 67.88 & 0.82 & 0.011 & 1.46 \\
TimesNet & 18.82 & 63.53 & 0.84 & 0.008 & 1.99 & 24.58 & 68.83 & 0.81 & 0.010 & 1.93 & 28.13 & 70.75 & 0.80 & 0.012 & 1.53 \\
\bottomrule
\end{tabular*}
\end{table}

\begin{table}[!htbp]
\centering
\caption{Results for Paddy -- West Bengal (MSE loss, all-days evaluation).}
\label{tab:appendix_West_Bengal_Paddy_Common__allstep}
\scriptsize
\setlength{\tabcolsep}{1.5pt}
\renewcommand{\arraystretch}{0.86}
\begin{tabular*}{\textwidth}{@{\extracolsep{\fill}}l *{15}{c}@{}}
\toprule
 & \multicolumn{5}{c}{\textbf{7-day}} & \multicolumn{5}{c}{\textbf{15-day}} & \multicolumn{5}{c}{\textbf{30-day}} \\
\cmidrule(lr){2-6} \cmidrule(lr){7-11} \cmidrule(lr){12-16}
\textbf{Model} & MAE & RMSE & $R^2$ & MAPE & MASE & MAE & RMSE & $R^2$ & MAPE & MASE & MAE & RMSE & $R^2$ & MAPE & MASE \\
\midrule
xLSTM-Mixer & 7.78 & 51.45 & \textbf{0.90} & 0.003 & 1.13 & 10.20 & 53.70 & \textbf{0.89} & 0.004 & 1.15 & 13.76 & 56.62 & \textbf{0.88} & 0.006 & 1.20 \\
N-BEATS & 9.20 & 51.79 & 0.89 & 0.004 & 1.33 & 16.25 & 54.76 & 0.88 & 0.007 & 1.83 & 20.49 & 56.62 & \textbf{0.88} & 0.009 & 1.79 \\
iTransformer & 17.26 & 58.79 & 0.86 & 0.007 & 2.50 & 19.57 & 61.66 & 0.85 & 0.008 & 2.21 & 19.28 & 60.62 & 0.86 & 0.008 & 1.68 \\
TimesNet & 15.72 & 58.58 & 0.86 & 0.006 & 2.28 & 20.32 & 62.93 & 0.84 & 0.008 & 2.29 & 20.14 & 61.79 & 0.85 & 0.008 & 1.76 \\
DLinear & 23.32 & 59.55 & 0.86 & 0.010 & 3.38 & 25.00 & 60.28 & 0.86 & 0.010 & 2.82 & 25.74 & 61.56 & 0.85 & 0.011 & 2.25 \\
Linear (level + season) & 20.13 & 57.67 & 0.87 & 0.008 & 2.92 & 25.88 & 60.77 & 0.85 & 0.011 & 2.92 & 34.73 & 67.66 & 0.82 & 0.015 & 3.03 \\
\bottomrule
\end{tabular*}
\end{table}
\clearpage
\subsection{Potato - Uttar Pradesh}

\begin{table}[!htbp]
\centering
\caption{Results for Potato -- Uttar Pradesh (MSE loss, $h$-day evaluation).}
\label{tab:appendix_Uttar_Pradesh_Potato}
\scriptsize
\setlength{\tabcolsep}{1.5pt}
\renewcommand{\arraystretch}{0.86}
\begin{tabular*}{\textwidth}{@{\extracolsep{\fill}}l *{15}{c}@{}}
\toprule
 & \multicolumn{5}{c}{\textbf{7-day}} & \multicolumn{5}{c}{\textbf{15-day}} & \multicolumn{5}{c}{\textbf{30-day}} \\
\cmidrule(lr){2-6} \cmidrule(lr){7-11} \cmidrule(lr){12-16}
\textbf{Model} & MAE & RMSE & $R^2$ & MAPE & MASE & MAE & RMSE & $R^2$ & MAPE & MASE & MAE & RMSE & $R^2$ & MAPE & MASE \\
\midrule
Gradient boosting & 62.66 & 109.4 & 0.95 & 0.046 & 1.00 & 103.8 & 160.2 & 0.90 & 0.076 & 0.99 & 163.9 & 234.7 & 0.79 & 0.121 & 0.94 \\
xLSTM-Mixer & 56.43 & 100.6 & \textbf{0.96} & 0.042 & 0.90 & 93.65 & 144.6 & 0.92 & 0.070 & 0.89 & 162.5 & 231.4 & 0.80 & 0.121 & 0.93 \\
Linear (level + season) & 64.78 & 111.9 & 0.95 & 0.048 & 1.03 & 106.6 & 156.6 & 0.91 & 0.079 & 1.01 & 171.1 & 226.7 & 0.81 & 0.128 & 0.98 \\
N-BEATS & 62.55 & 107.3 & \textbf{0.96} & 0.046 & 1.00 & 101.1 & 156.1 & 0.91 & 0.075 & 0.96 & 171.2 & 242.9 & 0.78 & 0.128 & 0.98 \\
PatchTST & 91.02 & 133.5 & 0.93 & 0.067 & 1.45 & 134.0 & 185.5 & 0.87 & 0.094 & 1.28 & 216.3 & 285.9 & 0.69 & 0.148 & 1.24 \\
iTransformer & 111.7 & 169.8 & 0.89 & 0.081 & 1.78 & 160.0 & 228.6 & 0.80 & 0.119 & 1.52 & 205.7 & 291.0 & 0.68 & 0.154 & 1.18 \\
\bottomrule
\end{tabular*}
\end{table}

\begin{table}[!htbp]
\centering
\caption{Results for Potato -- Uttar Pradesh (MSE loss, all-days evaluation).}
\label{tab:appendix_Uttar_Pradesh_Potato_allstep}
\scriptsize
\setlength{\tabcolsep}{1.5pt}
\renewcommand{\arraystretch}{0.86}
\begin{tabular*}{\textwidth}{@{\extracolsep{\fill}}l *{15}{c}@{}}
\toprule
 & \multicolumn{5}{c}{\textbf{7-day}} & \multicolumn{5}{c}{\textbf{15-day}} & \multicolumn{5}{c}{\textbf{30-day}} \\
\cmidrule(lr){2-6} \cmidrule(lr){7-11} \cmidrule(lr){12-16}
\textbf{Model} & MAE & RMSE & $R^2$ & MAPE & MASE & MAE & RMSE & $R^2$ & MAPE & MASE & MAE & RMSE & $R^2$ & MAPE & MASE \\
\midrule
xLSTM-Mixer & 37.11 & 73.82 & \textbf{0.98} & 0.028 & 0.93 & 54.27 & 93.19 & \textbf{0.97} & 0.040 & 0.89 & 87.44 & 132.7 & 0.93 & 0.063 & 0.90 \\
Linear (level + season) & 42.78 & 78.03 & \textbf{0.98} & 0.031 & 1.07 & 64.11 & 101.6 & 0.96 & 0.046 & 1.05 & 98.96 & 143.8 & 0.92 & 0.069 & 1.02 \\
N-BEATS & 42.61 & 78.43 & \textbf{0.98} & 0.031 & 1.07 & 68.56 & 106.6 & 0.96 & 0.047 & 1.12 & 97.36 & 143.1 & 0.92 & 0.067 & 1.01 \\
Gradient boosting & 54.22 & 98.31 & 0.96 & 0.037 & 1.36 & 84.53 & 140.5 & 0.92 & 0.057 & 1.38 & 130.6 & 203.3 & 0.84 & 0.086 & 1.35 \\
PatchTST & 81.07 & 110.3 & 0.95 & 0.057 & 2.03 & 85.44 & 123.1 & 0.94 & 0.058 & 1.40 & 124.6 & 171.7 & 0.88 & 0.080 & 1.29 \\
iTransformer & 86.18 & 140.1 & 0.93 & 0.061 & 2.16 & 107.2 & 160.9 & 0.90 & 0.077 & 1.76 & 136.4 & 194.8 & 0.85 & 0.098 & 1.41 \\
\bottomrule
\end{tabular*}
\end{table}
\clearpage
\subsection{Potato - West Bengal}

\begin{table}[!htbp]
\centering
\caption{Results for Potato -- West Bengal (MSE loss, $h$-day evaluation).}
\label{tab:appendix_West_Bengal_Potato}
\scriptsize
\setlength{\tabcolsep}{1.5pt}
\renewcommand{\arraystretch}{0.86}
\begin{tabular*}{\textwidth}{@{\extracolsep{\fill}}l *{15}{c}@{}}
\toprule
 & \multicolumn{5}{c}{\textbf{7-day}} & \multicolumn{5}{c}{\textbf{15-day}} & \multicolumn{5}{c}{\textbf{30-day}} \\
\cmidrule(lr){2-6} \cmidrule(lr){7-11} \cmidrule(lr){12-16}
\textbf{Model} & MAE & RMSE & $R^2$ & MAPE & MASE & MAE & RMSE & $R^2$ & MAPE & MASE & MAE & RMSE & $R^2$ & MAPE & MASE \\
\midrule
\textbf{Linear (level + season)} & 79.30 & 147.4 & 0.94 & 0.050 & 1.04 & 123.9 & 197.1 & \textbf{0.90} & 0.079 & 0.97 & \textbf{183.6} & \textbf{264.6} & \textbf{0.81} & \textbf{0.118} & \textbf{0.87} \\
Gradient boosting & 78.18 & 139.0 & \textbf{0.95} & 0.050 & 1.02 & 121.6 & \textbf{189.8} & \textbf{0.90} & 0.079 & 0.95 & 189.9 & 281.5 & 0.79 & 0.125 & 0.90 \\
xLSTM-Mixer & 76.91 & 140.0 & \textbf{0.95} & 0.049 & 1.01 & 127.9 & 202.4 & 0.89 & 0.083 & 1.00 & 191.2 & 282.1 & 0.79 & 0.126 & 0.90 \\
N-BEATS & 82.34 & 144.8 & 0.94 & 0.052 & 1.08 & 133.0 & 207.4 & 0.89 & 0.086 & 1.04 & 218.5 & 314.1 & 0.74 & 0.146 & 1.03 \\
PatchTST & 100.2 & 161.6 & 0.93 & 0.062 & 1.31 & 151.7 & 222.0 & 0.87 & 0.096 & 1.19 & 229.1 & 318.5 & 0.73 & 0.148 & 1.08 \\
TimesNet & 123.8 & 186.0 & 0.91 & 0.080 & 1.62 & 173.5 & 251.0 & 0.83 & 0.113 & 1.36 & 252.6 & 363.4 & 0.65 & 0.172 & 1.19 \\
\bottomrule
\end{tabular*}
\end{table}

\begin{table}[!htbp]
\centering
\caption{Results for Potato -- West Bengal (MSE loss, all-days evaluation).}
\label{tab:appendix_West_Bengal_Potato_allstep}
\scriptsize
\setlength{\tabcolsep}{1.5pt}
\renewcommand{\arraystretch}{0.86}
\begin{tabular*}{\textwidth}{@{\extracolsep{\fill}}l *{15}{c}@{}}
\toprule
 & \multicolumn{5}{c}{\textbf{7-day}} & \multicolumn{5}{c}{\textbf{15-day}} & \multicolumn{5}{c}{\textbf{30-day}} \\
\cmidrule(lr){2-6} \cmidrule(lr){7-11} \cmidrule(lr){12-16}
\textbf{Model} & MAE & RMSE & $R^2$ & MAPE & MASE & MAE & RMSE & $R^2$ & MAPE & MASE & MAE & RMSE & $R^2$ & MAPE & MASE \\
\midrule
xLSTM-Mixer & 47.90 & 99.82 & \textbf{0.97} & 0.030 & 1.01 & 73.93 & 129.7 & \textbf{0.96} & 0.047 & 1.00 & \textbf{106.5} & \textbf{169.7} & \textbf{0.92} & 0.068 & \textbf{0.90} \\
Linear (level + season) & 52.86 & 101.6 & \textbf{0.97} & 0.032 & 1.11 & 79.50 & 130.8 & 0.95 & 0.048 & 1.08 & 117.9 & 178.4 & \textbf{0.92} & 0.069 & 1.00 \\
N-BEATS & 55.88 & 106.1 & \textbf{0.97} & 0.034 & 1.17 & 84.07 & 138.5 & 0.95 & 0.051 & 1.14 & 122.2 & 182.7 & 0.91 & 0.077 & 1.04 \\
PatchTST & 63.45 & 111.0 & \textbf{0.97} & 0.039 & 1.33 & 86.42 & 137.9 & 0.95 & 0.053 & 1.17 & 136.1 & 195.9 & 0.90 & 0.083 & 1.15 \\
Gradient boosting & 64.43 & 124.2 & 0.96 & 0.038 & 1.35 & 108.4 & 193.7 & 0.90 & 0.061 & 1.47 & 163.3 & 266.6 & 0.81 & 0.090 & 1.39 \\
TimesNet & 111.7 & 168.6 & 0.92 & 0.072 & 2.35 & 130.2 & 195.0 & 0.90 & 0.083 & 1.77 & 161.2 & 233.2 & 0.86 & 0.101 & 1.37 \\
\bottomrule
\end{tabular*}
\end{table}
\clearpage
\subsection{Soyabean - Madhya Pradesh}

\begin{table}[!htbp]
\centering
\caption{Results for Soyabean -- Madhya Pradesh (MSE loss, $h$-day evaluation).}
\label{tab:appendix_Madhya_Pradesh_Soyabean}
\scriptsize
\setlength{\tabcolsep}{1.5pt}
\renewcommand{\arraystretch}{0.86}
\begin{tabular*}{\textwidth}{@{\extracolsep{\fill}}l *{15}{c}@{}}
\toprule
 & \multicolumn{5}{c}{\textbf{7-day}} & \multicolumn{5}{c}{\textbf{15-day}} & \multicolumn{5}{c}{\textbf{30-day}} \\
\cmidrule(lr){2-6} \cmidrule(lr){7-11} \cmidrule(lr){12-16}
\textbf{Model} & MAE & RMSE & $R^2$ & MAPE & MASE & MAE & RMSE & $R^2$ & MAPE & MASE & MAE & RMSE & $R^2$ & MAPE & MASE \\
\midrule
iTransformer & 182.4 & 270.8 & 0.19 & 0.044 & 0.94 & 201.4 & 289.7 & 0.08 & 0.049 & 0.91 & \textbf{220.5} & \textbf{309.2} & \textbf{-0.05} & \textbf{0.054} & \textbf{0.84} \\
xLSTM-Mixer & 166.2 & 254.2 & 0.29 & 0.040 & 0.86 & 191.5 & 281.9 & 0.13 & 0.047 & 0.86 & 229.8 & 323.3 & -0.15 & 0.056 & 0.88 \\
N-BEATS & 175.2 & 267.0 & 0.22 & 0.043 & 0.90 & 204.9 & 300.7 & 0.01 & 0.050 & 0.92 & 258.7 & 357.6 & -0.40 & 0.063 & 0.99 \\
DLinear & 201.5 & 288.8 & 0.08 & 0.049 & 1.04 & 234.1 & 322.0 & -0.14 & 0.056 & 1.06 & 229.5 & 315.3 & -0.09 & 0.056 & 0.88 \\
TimesNet & 191.4 & 279.4 & 0.14 & 0.047 & 0.99 & 208.7 & 300.8 & 0.01 & 0.051 & 0.94 & 268.4 & 369.6 & -0.50 & 0.065 & 1.02 \\
Linear (level + season) & 188.1 & 288.9 & 0.08 & 0.046 & 0.97 & 216.8 & 316.7 & -0.10 & 0.053 & 0.98 & 263.4 & 362.9 & -0.45 & 0.064 & 1.00 \\
\bottomrule
\end{tabular*}
\end{table}

\begin{table}[!htbp]
\centering
\caption{Results for Soyabean -- Madhya Pradesh (MSE loss, all-days evaluation).}
\label{tab:appendix_Madhya_Pradesh_Soyabean_allstep}
\scriptsize
\setlength{\tabcolsep}{1.5pt}
\renewcommand{\arraystretch}{0.86}
\begin{tabular*}{\textwidth}{@{\extracolsep{\fill}}l *{15}{c}@{}}
\toprule
 & \multicolumn{5}{c}{\textbf{7-day}} & \multicolumn{5}{c}{\textbf{15-day}} & \multicolumn{5}{c}{\textbf{30-day}} \\
\cmidrule(lr){2-6} \cmidrule(lr){7-11} \cmidrule(lr){12-16}
\textbf{Model} & MAE & RMSE & $R^2$ & MAPE & MASE & MAE & RMSE & $R^2$ & MAPE & MASE & MAE & RMSE & $R^2$ & MAPE & MASE \\
\midrule
xLSTM-Mixer & 135.7 & \textbf{217.5} & \textbf{0.47} & 0.033 & 0.98 & 146.9 & 230.0 & \textbf{0.40} & 0.036 & 1.00 & 171.7 & 256.5 & 0.26 & 0.042 & 1.05 \\
Linear (level + season) & 139.7 & 221.2 & 0.45 & 0.034 & 1.01 & 150.3 & 230.5 & \textbf{0.40} & 0.037 & 1.02 & 170.1 & 251.0 & 0.29 & 0.041 & 1.04 \\
N-BEATS & 142.1 & 223.4 & 0.44 & 0.035 & 1.03 & 158.4 & 241.7 & 0.34 & 0.039 & 1.08 & 174.8 & 260.8 & 0.23 & 0.043 & 1.06 \\
iTransformer & 165.3 & 248.1 & 0.31 & 0.040 & 1.19 & 169.6 & 254.0 & 0.27 & 0.042 & 1.15 & 189.1 & 272.5 & 0.16 & 0.046 & 1.15 \\
TimesNet & 171.0 & 256.5 & 0.27 & 0.042 & 1.23 & 180.2 & 268.6 & 0.19 & 0.044 & 1.22 & 197.4 & 286.0 & 0.08 & 0.048 & 1.20 \\
DLinear & 187.7 & 270.7 & 0.18 & 0.046 & 1.36 & 194.5 & 275.7 & 0.14 & 0.047 & 1.32 & 198.0 & 278.6 & 0.12 & 0.048 & 1.21 \\
\bottomrule
\end{tabular*}
\end{table}
\clearpage
\subsection{Soyabean - Maharashtra}

\begin{table}[!htbp]
\centering
\caption{Results for Soyabean -- Maharashtra (MSE loss, $h$-day evaluation).}
\label{tab:appendix_Maharashtra_Soyabean}
\scriptsize
\setlength{\tabcolsep}{1.5pt}
\renewcommand{\arraystretch}{0.86}
\begin{tabular*}{\textwidth}{@{\extracolsep{\fill}}l *{15}{c}@{}}
\toprule
 & \multicolumn{5}{c}{\textbf{7-day}} & \multicolumn{5}{c}{\textbf{15-day}} & \multicolumn{5}{c}{\textbf{30-day}} \\
\cmidrule(lr){2-6} \cmidrule(lr){7-11} \cmidrule(lr){12-16}
\textbf{Model} & MAE & RMSE & $R^2$ & MAPE & MASE & MAE & RMSE & $R^2$ & MAPE & MASE & MAE & RMSE & $R^2$ & MAPE & MASE \\
\midrule
xLSTM-Mixer & 70.92 & 124.4 & 0.90 & 0.016 & 1.07 & 90.35 & 151.5 & 0.85 & 0.021 & 1.01 & 122.8 & 192.1 & 0.76 & 0.028 & 0.99 \\
N-BEATS & 69.31 & 124.2 & 0.90 & 0.016 & 1.05 & 100.4 & 157.7 & 0.84 & 0.023 & 1.12 & 139.4 & 208.4 & 0.72 & 0.032 & 1.12 \\
TimesNet & 89.39 & 148.7 & 0.86 & 0.021 & 1.35 & 120.7 & 198.7 & 0.74 & 0.027 & 1.35 & 162.1 & 254.7 & 0.58 & 0.037 & 1.31 \\
Linear (level + season) & 74.91 & 136.3 & 0.88 & 0.018 & 1.13 & 107.6 & 171.0 & 0.81 & 0.025 & 1.20 & 163.6 & 232.9 & 0.64 & 0.038 & 1.32 \\
DLinear & 123.6 & 194.4 & 0.75 & 0.028 & 1.87 & 129.5 & 194.4 & 0.75 & 0.030 & 1.45 & 158.9 & 248.6 & 0.60 & 0.036 & 1.28 \\
iTransformer & 125.3 & 193.1 & 0.76 & 0.029 & 1.89 & 139.5 & 218.8 & 0.69 & 0.032 & 1.56 & 159.6 & 241.1 & 0.62 & 0.037 & 1.29 \\
\bottomrule
\end{tabular*}
\end{table}

\begin{table}[!htbp]
\centering
\caption{Results for Soyabean -- Maharashtra (MSE loss, all-days evaluation).}
\label{tab:appendix_Maharashtra_Soyabean_allstep}
\scriptsize
\setlength{\tabcolsep}{1.5pt}
\renewcommand{\arraystretch}{0.86}
\begin{tabular*}{\textwidth}{@{\extracolsep{\fill}}l *{15}{c}@{}}
\toprule
 & \multicolumn{5}{c}{\textbf{7-day}} & \multicolumn{5}{c}{\textbf{15-day}} & \multicolumn{5}{c}{\textbf{30-day}} \\
\cmidrule(lr){2-6} \cmidrule(lr){7-11} \cmidrule(lr){12-16}
\textbf{Model} & MAE & RMSE & $R^2$ & MAPE & MASE & MAE & RMSE & $R^2$ & MAPE & MASE & MAE & RMSE & $R^2$ & MAPE & MASE \\
\midrule
xLSTM-Mixer & 50.56 & 99.64 & 0.93 & 0.012 & 1.13 & 61.83 & 113.3 & 0.91 & 0.014 & 1.09 & 79.49 & 127.9 & 0.88 & 0.018 & 1.10 \\
N-BEATS & 55.43 & 102.8 & 0.93 & 0.013 & 1.23 & 74.23 & 118.8 & 0.90 & 0.017 & 1.31 & 107.5 & 151.1 & 0.84 & 0.025 & 1.49 \\
Linear (level + season) & 49.63 & 98.19 & \textbf{0.94} & 0.012 & 1.11 & 66.99 & 114.4 & 0.91 & 0.016 & 1.18 & 92.80 & 139.6 & 0.86 & 0.022 & 1.29 \\
TimesNet & 73.53 & 129.6 & 0.89 & 0.017 & 1.64 & 89.13 & 164.0 & 0.82 & 0.020 & 1.57 & 104.7 & 187.5 & 0.75 & 0.024 & 1.45 \\
PatchTST & 84.32 & 124.7 & 0.90 & 0.020 & 1.88 & 127.3 & 169.2 & 0.81 & 0.030 & 2.25 & 115.7 & 151.9 & 0.84 & 0.027 & 1.61 \\
DLinear & 126.0 & 195.4 & 0.75 & 0.029 & 2.81 & 130.7 & 201.9 & 0.72 & 0.030 & 2.31 & 128.9 & 199.3 & 0.72 & 0.029 & 1.79 \\
\bottomrule
\end{tabular*}
\end{table}
\clearpage
\subsection{Soyabean - Rajasthan}

\begin{table}[!htbp]
\centering
\caption{Results for Soyabean -- Rajasthan (MSE loss, $h$-day evaluation).}
\label{tab:appendix_Rajasthan_Soyabean}
\scriptsize
\setlength{\tabcolsep}{1.5pt}
\renewcommand{\arraystretch}{0.86}
\begin{tabular*}{\textwidth}{@{\extracolsep{\fill}}l *{15}{c}@{}}
\toprule
 & \multicolumn{5}{c}{\textbf{7-day}} & \multicolumn{5}{c}{\textbf{15-day}} & \multicolumn{5}{c}{\textbf{30-day}} \\
\cmidrule(lr){2-6} \cmidrule(lr){7-11} \cmidrule(lr){12-16}
\textbf{Model} & MAE & RMSE & $R^2$ & MAPE & MASE & MAE & RMSE & $R^2$ & MAPE & MASE & MAE & RMSE & $R^2$ & MAPE & MASE \\
\midrule
xLSTM-Mixer & 106.5 & 206.2 & 0.59 & 0.024 & 1.00 & 137.0 & 247.0 & 0.42 & 0.031 & 1.02 & 174.8 & 302.7 & 0.13 & 0.040 & 0.99 \\
N-BEATS & 106.1 & 211.2 & 0.57 & 0.024 & 1.00 & 143.5 & 258.7 & 0.36 & 0.033 & 1.07 & 184.6 & 314.3 & 0.06 & 0.042 & 1.04 \\
DLinear & 147.8 & 269.9 & 0.30 & 0.033 & 1.39 & 177.3 & 296.1 & 0.16 & 0.040 & 1.32 & 182.9 & 314.3 & 0.06 & 0.042 & 1.03 \\
iTransformer & 151.0 & 264.7 & 0.33 & 0.034 & 1.42 & 168.1 & 296.6 & 0.16 & 0.038 & 1.25 & 184.6 & 318.9 & 0.03 & 0.042 & 1.04 \\
TimesNet & 129.2 & 242.2 & 0.44 & 0.029 & 1.22 & 152.1 & 273.2 & 0.29 & 0.035 & 1.13 & 200.4 & 342.3 & -0.12 & 0.046 & 1.13 \\
Linear (level + season) & 110.0 & 210.9 & 0.58 & 0.025 & 1.04 & 143.4 & 253.1 & 0.39 & 0.033 & 1.07 & 195.7 & 317.6 & 0.04 & 0.045 & 1.11 \\
\bottomrule
\end{tabular*}
\end{table}

\begin{table}[!htbp]
\centering
\caption{Results for Soyabean -- Rajasthan (MSE loss, all-days evaluation).}
\label{tab:appendix_Rajasthan_Soyabean_allstep}
\scriptsize
\setlength{\tabcolsep}{1.5pt}
\renewcommand{\arraystretch}{0.86}
\begin{tabular*}{\textwidth}{@{\extracolsep{\fill}}l *{15}{c}@{}}
\toprule
 & \multicolumn{5}{c}{\textbf{7-day}} & \multicolumn{5}{c}{\textbf{15-day}} & \multicolumn{5}{c}{\textbf{30-day}} \\
\cmidrule(lr){2-6} \cmidrule(lr){7-11} \cmidrule(lr){12-16}
\textbf{Model} & MAE & RMSE & $R^2$ & MAPE & MASE & MAE & RMSE & $R^2$ & MAPE & MASE & MAE & RMSE & $R^2$ & MAPE & MASE \\
\midrule
xLSTM-Mixer & 79.65 & 164.2 & 0.71 & 0.018 & 1.11 & 99.73 & 187.8 & 0.59 & 0.023 & 1.18 & 116.6 & 191.7 & 0.45 & 0.027 & 1.11 \\
Linear (level + season) & 74.35 & 150.3 & 0.76 & 0.017 & 1.04 & 90.04 & 166.6 & 0.68 & 0.021 & 1.07 & 114.3 & 187.4 & 0.48 & 0.027 & 1.09 \\
N-BEATS & 84.69 & 171.1 & 0.69 & 0.019 & 1.18 & 95.85 & 188.5 & 0.58 & 0.022 & 1.13 & 136.5 & 212.2 & 0.33 & 0.032 & 1.30 \\
TimesNet & 113.7 & 213.7 & 0.51 & 0.026 & 1.58 & 127.7 & 234.2 & 0.36 & 0.029 & 1.51 & 141.8 & 237.1 & 0.16 & 0.033 & 1.36 \\
DLinear & 141.6 & 247.5 & 0.35 & 0.032 & 1.97 & 149.5 & 251.4 & 0.26 & 0.034 & 1.77 & 152.1 & 226.5 & 0.23 & 0.035 & 1.45 \\
iTransformer & 132.2 & 227.9 & 0.45 & 0.030 & 1.84 & 154.5 & 262.9 & 0.19 & 0.035 & 1.83 & 158.5 & 237.1 & 0.16 & 0.037 & 1.52 \\
\bottomrule
\end{tabular*}
\end{table}
\clearpage
\subsection{Tomato - Karnataka}

\begin{table}[!htbp]
\centering
\caption{Results for Tomato -- Karnataka (MSE loss, $h$-day evaluation).}
\label{tab:appendix_tomato_karnataka_2008_2026}
\scriptsize
\setlength{\tabcolsep}{1.5pt}
\renewcommand{\arraystretch}{0.86}
\begin{tabular*}{\textwidth}{@{\extracolsep{\fill}}l *{15}{c}@{}}
\toprule
 & \multicolumn{5}{c}{\textbf{7-day}} & \multicolumn{5}{c}{\textbf{15-day}} & \multicolumn{5}{c}{\textbf{30-day}} \\
\cmidrule(lr){2-6} \cmidrule(lr){7-11} \cmidrule(lr){12-16}
\textbf{Model} & MAE & RMSE & $R^2$ & MAPE & MASE & MAE & RMSE & $R^2$ & MAPE & MASE & MAE & RMSE & $R^2$ & MAPE & MASE \\
\midrule
\textbf{Linear (level + season)} & 303.4 & 491.6 & 0.72 & 0.177 & 1.01 & 427.5 & \textbf{654.0} & \textbf{0.51} & 0.258 & 0.96 & \textbf{539.3} & \textbf{761.3} & \textbf{0.33} & 0.344 & \textbf{0.87} \\
Gradient boosting & 308.7 & 491.3 & 0.72 & 0.179 & 1.02 & 466.0 & 719.7 & 0.40 & 0.274 & 1.05 & 678.3 & 1019.7 & -0.20 & 0.408 & 1.10 \\
xLSTM-Mixer & 310.1 & 501.4 & 0.71 & 0.182 & 1.03 & 459.7 & 723.3 & 0.40 & 0.278 & 1.04 & 592.0 & 857.9 & 0.15 & 0.362 & 0.96 \\
PatchTST & 322.6 & 517.8 & 0.69 & 0.178 & 1.07 & 478.5 & 714.9 & 0.41 & 0.259 & 1.08 & 607.6 & 871.1 & 0.12 & 0.339 & 0.98 \\
DLinear & 341.2 & 542.8 & 0.66 & 0.198 & 1.13 & 456.8 & 711.6 & 0.41 & 0.275 & 1.03 & 606.4 & 892.4 & 0.08 & 0.384 & 0.98 \\
TimesNet & 340.2 & 541.4 & 0.66 & 0.196 & 1.13 & 488.9 & 732.8 & 0.38 & 0.296 & 1.10 & 628.2 & 898.3 & 0.07 & 0.420 & 1.01 \\
\bottomrule
\end{tabular*}
\end{table}

\begin{table}[!htbp]
\centering
\caption{Results for Tomato -- Karnataka (MSE loss, all-days evaluation).}
\label{tab:appendix_tomato_karnataka_2008_2026_allstep}
\scriptsize
\setlength{\tabcolsep}{1.5pt}
\renewcommand{\arraystretch}{0.86}
\begin{tabular*}{\textwidth}{@{\extracolsep{\fill}}l *{15}{c}@{}}
\toprule
 & \multicolumn{5}{c}{\textbf{7-day}} & \multicolumn{5}{c}{\textbf{15-day}} & \multicolumn{5}{c}{\textbf{30-day}} \\
\cmidrule(lr){2-6} \cmidrule(lr){7-11} \cmidrule(lr){12-16}
\textbf{Model} & MAE & RMSE & $R^2$ & MAPE & MASE & MAE & RMSE & $R^2$ & MAPE & MASE & MAE & RMSE & $R^2$ & MAPE & MASE \\
\midrule
Linear (level + season) & 209.0 & 342.6 & 0.86 & 0.116 & 1.09 & 281.0 & 445.9 & 0.76 & 0.156 & 1.04 & 375.0 & 572.0 & 0.61 & \textbf{0.205} & 1.00 \\
PatchTST & 223.9 & 367.1 & 0.84 & 0.125 & 1.16 & 304.4 & 474.2 & 0.73 & 0.171 & 1.13 & 390.4 & 592.2 & 0.58 & 0.223 & 1.04 \\
xLSTM-Mixer & 216.7 & 355.3 & 0.85 & 0.130 & 1.13 & 301.2 & 472.1 & 0.73 & 0.186 & 1.12 & 391.7 & 594.0 & 0.58 & 0.240 & 1.04 \\
Gradient boosting & 234.7 & 380.2 & 0.83 & 0.130 & 1.22 & 313.5 & 494.0 & 0.71 & 0.170 & 1.16 & 396.8 & 610.8 & 0.55 & 0.210 & 1.05 \\
DLinear & 258.1 & 415.9 & 0.80 & 0.148 & 1.34 & 342.9 & 536.2 & 0.66 & 0.208 & 1.27 & 419.4 & 636.1 & 0.52 & 0.265 & 1.11 \\
N-BEATS & 270.2 & 421.9 & 0.79 & 0.146 & 1.40 & 334.0 & 518.0 & 0.68 & 0.187 & 1.24 & 418.3 & 647.1 & 0.50 & 0.259 & 1.11 \\
\bottomrule
\end{tabular*}
\end{table}
\clearpage
\subsection{Tomato - Madhya Pradesh}

\begin{table}[!htbp]
\centering
\caption{Results for Tomato -- Madhya Pradesh (MSE loss, $h$-day evaluation).}
\label{tab:appendix_tomato_madhya_pradesh_2008_2026}
\scriptsize
\setlength{\tabcolsep}{1.5pt}
\renewcommand{\arraystretch}{0.86}
\begin{tabular*}{\textwidth}{@{\extracolsep{\fill}}l *{15}{c}@{}}
\toprule
 & \multicolumn{5}{c}{\textbf{7-day}} & \multicolumn{5}{c}{\textbf{15-day}} & \multicolumn{5}{c}{\textbf{30-day}} \\
\cmidrule(lr){2-6} \cmidrule(lr){7-11} \cmidrule(lr){12-16}
\textbf{Model} & MAE & RMSE & $R^2$ & MAPE & MASE & MAE & RMSE & $R^2$ & MAPE & MASE & MAE & RMSE & $R^2$ & MAPE & MASE \\
\midrule
xLSTM-Mixer & 49.06 & 152.8 & \textbf{0.91} & 0.039 & 1.15 & 74.50 & \textbf{204.7} & \textbf{0.84} & 0.062 & 1.21 & 120.0 & 296.9 & \textbf{0.66} & 0.097 & 1.16 \\
DLinear & 61.65 & 176.2 & 0.88 & 0.049 & 1.45 & 74.03 & 211.6 & 0.83 & 0.062 & 1.20 & 126.0 & 312.0 & 0.62 & 0.107 & 1.22 \\
TimesNet & 81.28 & 216.6 & 0.82 & 0.070 & 1.91 & 97.72 & 243.9 & 0.77 & 0.086 & 1.58 & 152.3 & 368.4 & 0.47 & 0.132 & 1.47 \\
N-BEATS & 75.89 & 160.7 & 0.90 & 0.073 & 1.78 & 82.28 & 205.0 & \textbf{0.84} & 0.075 & 1.33 & 159.6 & \textbf{296.0} & \textbf{0.66} & 0.153 & 1.54 \\
iTransformer & 100.2 & 271.4 & 0.71 & 0.079 & 2.35 & 117.1 & 309.6 & 0.63 & 0.094 & 1.90 & 144.0 & 367.1 & 0.48 & 0.118 & 1.39 \\
Gradient boosting & 82.16 & 169.4 & 0.89 & 0.077 & 1.93 & 131.4 & 234.5 & 0.79 & 0.127 & 2.13 & 223.2 & 356.5 & 0.50 & 0.218 & 2.16 \\
\bottomrule
\end{tabular*}
\end{table}

\begin{table}[!htbp]
\centering
\caption{Results for Tomato -- Madhya Pradesh (MSE loss, all-days evaluation).}
\label{tab:appendix_tomato_madhya_pradesh_2008_2026_allstep}
\scriptsize
\setlength{\tabcolsep}{1.5pt}
\renewcommand{\arraystretch}{0.86}
\begin{tabular*}{\textwidth}{@{\extracolsep{\fill}}l *{15}{c}@{}}
\toprule
 & \multicolumn{5}{c}{\textbf{7-day}} & \multicolumn{5}{c}{\textbf{15-day}} & \multicolumn{5}{c}{\textbf{30-day}} \\
\cmidrule(lr){2-6} \cmidrule(lr){7-11} \cmidrule(lr){12-16}
\textbf{Model} & MAE & RMSE & $R^2$ & MAPE & MASE & MAE & RMSE & $R^2$ & MAPE & MASE & MAE & RMSE & $R^2$ & MAPE & MASE \\
\midrule
xLSTM-Mixer & 36.45 & 118.2 & 0.95 & 0.028 & 1.30 & 49.92 & 147.1 & 0.92 & 0.041 & 1.31 & 67.93 & 194.0 & 0.85 & 0.053 & 1.21 \\
DLinear & 49.22 & 141.1 & 0.92 & 0.039 & 1.75 & 68.24 & 184.3 & 0.87 & 0.056 & 1.79 & 80.17 & 217.1 & 0.82 & 0.064 & 1.43 \\
TimesNet & 62.86 & 173.1 & 0.88 & 0.054 & 2.24 & 68.95 & 188.6 & 0.86 & 0.059 & 1.81 & 92.51 & 254.1 & 0.75 & 0.076 & 1.65 \\
N-BEATS & 47.66 & 116.9 & 0.95 & 0.046 & 1.70 & 63.83 & 138.8 & \textbf{0.93} & 0.064 & 1.68 & 90.77 & 180.3 & 0.87 & 0.096 & 1.62 \\
iTransformer & 80.22 & 210.9 & 0.83 & 0.066 & 2.85 & 92.94 & 250.7 & 0.76 & 0.074 & 2.44 & 104.5 & 292.4 & 0.67 & 0.079 & 1.86 \\
Linear (level + season) & 67.74 & 118.2 & 0.95 & 0.069 & 2.41 & 98.81 & 156.2 & 0.91 & 0.103 & 2.60 & 148.8 & 217.1 & 0.82 & 0.162 & 2.65 \\
\bottomrule
\end{tabular*}
\end{table}
\clearpage
\subsection{Tomato - Uttar Pradesh}

\begin{table}[!htbp]
\centering
\caption{Results for Tomato -- Uttar Pradesh (MSE loss, $h$-day evaluation).}
\label{tab:appendix_Uttar_Pradesh_Tomato}
\scriptsize
\setlength{\tabcolsep}{1.5pt}
\renewcommand{\arraystretch}{0.86}
\begin{tabular*}{\textwidth}{@{\extracolsep{\fill}}l *{15}{c}@{}}
\toprule
 & \multicolumn{5}{c}{\textbf{7-day}} & \multicolumn{5}{c}{\textbf{15-day}} & \multicolumn{5}{c}{\textbf{30-day}} \\
\cmidrule(lr){2-6} \cmidrule(lr){7-11} \cmidrule(lr){12-16}
\textbf{Model} & MAE & RMSE & $R^2$ & MAPE & MASE & MAE & RMSE & $R^2$ & MAPE & MASE & MAE & RMSE & $R^2$ & MAPE & MASE \\
\midrule
\textbf{Gradient boosting} & 237.4 & 360.5 & 0.90 & 0.113 & 0.95 & 404.0 & 579.9 & \textbf{0.73} & 0.189 & 0.89 & \textbf{608.7} & \textbf{841.9} & \textbf{0.43} & 0.294 & \textbf{0.80} \\
Linear (level + season) & 242.9 & 383.7 & 0.88 & 0.114 & 0.97 & 414.7 & 619.4 & 0.69 & 0.193 & 0.92 & 632.6 & 868.8 & 0.39 & 0.312 & 0.83 \\
PatchTST & 269.5 & 412.1 & 0.86 & 0.121 & 1.08 & 413.6 & 617.7 & 0.69 & 0.190 & 0.92 & 657.5 & 966.1 & 0.25 & \textbf{0.284} & 0.86 \\
xLSTM-Mixer & 227.1 & 365.9 & 0.89 & 0.107 & 0.91 & 459.6 & 745.7 & 0.55 & 0.206 & 1.02 & 779.1 & 1117.3 & -0.00 & 0.358 & 1.02 \\
N-BEATS & 249.8 & 392.3 & 0.88 & 0.115 & 1.00 & 506.6 & 758.9 & 0.54 & 0.231 & 1.12 & 833.8 & 1223.3 & -0.20 & 0.385 & 1.09 \\
DLinear & 342.4 & 502.6 & 0.80 & 0.169 & 1.37 & 455.9 & 670.8 & 0.64 & 0.211 & 1.01 & 735.9 & 1034.3 & 0.14 & 0.368 & 0.97 \\
\bottomrule
\end{tabular*}
\end{table}

\begin{table}[!htbp]
\centering
\caption{Results for Tomato -- Uttar Pradesh (MSE loss, all-days evaluation).}
\label{tab:appendix_Uttar_Pradesh_Tomato_allstep}
\scriptsize
\setlength{\tabcolsep}{1.5pt}
\renewcommand{\arraystretch}{0.86}
\begin{tabular*}{\textwidth}{@{\extracolsep{\fill}}l *{15}{c}@{}}
\toprule
 & \multicolumn{5}{c}{\textbf{7-day}} & \multicolumn{5}{c}{\textbf{15-day}} & \multicolumn{5}{c}{\textbf{30-day}} \\
\cmidrule(lr){2-6} \cmidrule(lr){7-11} \cmidrule(lr){12-16}
\textbf{Model} & MAE & RMSE & $R^2$ & MAPE & MASE & MAE & RMSE & $R^2$ & MAPE & MASE & MAE & RMSE & $R^2$ & MAPE & MASE \\
\midrule
\textbf{Gradient boosting} & 154.3 & 250.4 & 0.95 & 0.070 & 1.02 & 232.8 & 359.2 & 0.90 & 0.104 & 0.90 & 352.2 & 541.0 & 0.77 & \textbf{0.149} & 0.81 \\
Linear (level + season) & 153.9 & 248.1 & 0.95 & 0.071 & 1.02 & 254.3 & 389.2 & 0.88 & 0.112 & 0.98 & 395.9 & 584.5 & 0.74 & 0.170 & 0.91 \\
PatchTST & 169.8 & 262.5 & 0.95 & 0.077 & 1.13 & 243.6 & 371.3 & 0.89 & 0.111 & 0.94 & 374.3 & 565.1 & 0.75 & 0.162 & 0.86 \\
xLSTM-Mixer & 130.8 & 213.6 & 0.96 & 0.063 & 0.87 & 254.2 & 392.6 & 0.88 & 0.116 & 0.98 & 414.3 & 600.5 & 0.72 & 0.187 & 0.96 \\
N-BEATS & 153.5 & 245.6 & 0.95 & 0.072 & 1.02 & 259.5 & 388.7 & 0.88 & 0.119 & 1.00 & 442.0 & 632.5 & 0.69 & 0.204 & 1.02 \\
DLinear & 268.9 & 398.6 & 0.87 & 0.131 & 1.79 & 393.7 & 557.2 & 0.76 & 0.199 & 1.52 & 486.4 & 691.2 & 0.63 & 0.240 & 1.12 \\
\bottomrule
\end{tabular*}
\end{table}

\end{document}

%% file: math_commands.tex
\usepackage{amsmath,amsfonts,bm}

\def\eqref#1{equation~\ref{#1}}
\def\1{\bm{1}}

\DeclareMathAlphabet{\mathsfit}{\encodingdefault}{\sfdefault}{m}{sl}
\SetMathAlphabet{\mathsfit}{bold}{\encodingdefault}{\sfdefault}{bx}{n}

%% file: paper_figures/new_refs.bib
@article{hyndman2006another,
  title   = {Another look at measures of forecast accuracy},
  author  = {Hyndman, Rob J. and Koehler, Anne B.},
  journal = {International Journal of Forecasting},
  volume  = {22},
  number  = {4},
  pages   = {679--688},
  year    = {2006}
}

@inproceedings{zeng2023transformers,
  title     = {Are Transformers Effective for Time Series Forecasting?},
  author    = {Zeng, Ailing and Chen, Muxi and Zhang, Lei and Xu, Qiang},
  booktitle = {Proceedings of the AAAI Conference on Artificial Intelligence},
  volume    = {37},
  number    = {9},
  pages     = {11121--11128},
  year      = {2023}
}


%% file: tmlr.bib
@misc{pti2024nccf,
  author       = {{Press Trust of India}},
  title        = {Centre starts selling tomatoes at subsidised rate of {Rs} 65/kg in {Delhi}},
  howpublished = {ThePrint},
  year         = {2024},
  month        = oct,
  note         = {7 October 2024},
  url          = {https://theprint.in/economy/centre-starts-selling-tomatoes-at-subsidised-rate-of-rs-65-kg-in-delhi-2/2301022}
}

@misc{air2024tomato,
  author       = {{All India Radio}},
  title        = {Tomato price fallen over 22 per cent in a month},
  howpublished = {News On AIR},
  year         = {2024},
  month        = nov,
  note         = {17 November 2024},
  url          = {https://www.newsonair.gov.in/tomato-price-fallen-over-22-per-cent-in-a-month}
}

@article{hersbach2020era5,
  title={The ERA5 global reanalysis},
  author={Hersbach, Hans and Bell, Bill and Berrisford, Paul and Hirahara, Shoji and Hor{\'a}nyi, Andr{\'a}s and Mu{\~n}oz-Sabater, Joaqu{\'\i}n and Nicolas, Julien and Peubey, Carole and Radu, Raluca and Schepers, Dinand and others},
  journal={Quarterly journal of the royal meteorological society},
  volume={146},
  number={730},
  pages={1999--2049},
  year={2020},
  publisher={Wiley Online Library}
}

@article{prakash2023growth,
  title={Growth of Maize Ecosystem in India and Karnataka Vis-a-Vis Associated Risk in Production: An Economic Insight.},
  author={Prakash, KN and Venkataramana, MN},
  journal={Mysore Journal of Agricultural Sciences},
  volume={57},
  number={2},
  pages={264},
  year={2023}
}

@inproceedings{
nie2023a,
title={A Time Series is Worth 64 Words:  Long-term Forecasting with Transformers},
author={Yuqi Nie and Nam H Nguyen and Phanwadee Sinthong and Jayant Kalagnanam},
booktitle={The Eleventh International Conference on Learning Representations },
year={2023},
url={https://openreview.net/forum?id=Jbdc0vTOcol}
}

@inproceedings{wu2023timesnet,
  title={TimesNet: Temporal 2D-Variation Modeling for General Time Series Analysis},
  author={Haixu Wu and Tengge Hu and Yong Liu and Hang Zhou and Jianmin Wang and Mingsheng Long},
  booktitle={International Conference on Learning Representations},
  year={2023},
}

@inproceedings{liu2024itransformer,
  title={itransformer: Inverted transformers are effective for time series forecasting},
  author={Liu, Yong and Hu, Tengge and Zhang, Haoran and Wu, Haixu and Wang, Shiyu and Ma, Lintao and Long, Mingsheng},
  booktitle={International conference on learning representations},
  volume={2024},
  pages={11116--11140},
  year={2024}
}

@inproceedings{
  Oreshkin2020:N-BEATS,
  title={{N-BEATS}: Neural basis expansion analysis for interpretable time series forecasting},
  author={Boris N. Oreshkin and Dmitri Carpov and Nicolas Chapados and Yoshua Bengio},
  booktitle={International Conference on Learning Representations},
  year={2020},
  url={https://openreview.net/forum?id=r1ecqn4YwB}
}

@article{kraus2026xlstm,
  title={xlstm-mixer: Multivariate time series forecasting by mixing via scalar memories},
  author={Kraus, Maurice and Divo, Felix and Dhami, Devendra Singh and Kersting, Kristian},
  journal={Advances in Neural Information Processing Systems},
  volume={38},
  pages={6547--6581},
  year={2026}
}

@inproceedings{bharadwaj2023,
  author={Bhardwaj, Mayank Ratan and Pawar, Jaydeep and Bhat, Abhijnya and Deepanshu and Enaganti, Inavamsi and Sagar, Kartik and Narahari, Y.},
  booktitle={2023 IEEE 19th International Conference on Automation Science and Engineering (CASE)}, 
  title={An Innovative Deep Learning Based Approach for Accurate Agricultural Crop Price Prediction}, 
  year={2023},
  volume={},
  number={},
  pages={1-7},
  doi={10.1109/CASE56687.2023.10260494}}

@inproceedings{
zhang2023crossformer,
title={Crossformer: Transformer Utilizing Cross-Dimension Dependency for Multivariate Time Series Forecasting},
author={Zhang, Yunhao and Yan, Junchi},
booktitle={The Eleventh International Conference on Learning Representations },
year={2023},
url={https://openreview.net/forum?id=vSVLM2j9eie}
}

@article{birthal2019understanding,
  title={Understanding causes of volatility in onion prices in India},
  author={Birthal, Pratap and Negi, Akanksha and Joshi, PK},
  journal={Journal of Agribusiness in Developing and Emerging Economies},
  volume={9},
  number={3},
  pages={255--275},
  year={2019},
  publisher={Emerald Publishing Limited},
  doi = {10.1108/JADEE-06-2018-0068}
}

@techreport{pib2022,
    author = {MOFPI},
    title = {Price Volatility of ‘TOP’ Crops},
    year = {2022},
    institution = {Press Information Bureau, Government of India}
}

@book{box2015time,
  title={Time series analysis: forecasting and control},
  author={Box, George EP and Jenkins, Gwilym M and Reinsel, Gregory C and Ljung, Greta M},
  year={2015},
  publisher={John Wiley \& Sons}
}

@article{yeasin2023understanding,
  title={Understanding price volatility and seasonality in agricultural commodities in India},
  author={Yeasin, Md and Sharma, Purushottam and Paul, Ranjit Kumar and Meena, Dinesh Chand and Anwer, Md Ejaz},
  journal={Agricultural Economics Research Review},
  volume={36},
  number={2},
  pages={177--188},
  year={2023},
  publisher={SAGE Publications, Sage India: New Delhi, India}
}

@article{purohit2021time,
  title={Time series forecasting of price of agricultural products using hybrid methods},
  author={Purohit, Sourav Kumar and Panigrahi, Sibarama and Sethy, Prabira Kumar and Behera, Santi Kumari},
  journal={Applied Artificial Intelligence},
  volume={35},
  number={15},
  pages={1388--1406},
  year={2021},
  publisher={Taylor \& Francis}
}

@article{nayak2024exogenous,
  title={Exogenous variable driven deep learning models for improved price forecasting of TOP crops in India},
  author={Nayak, GH Harish and Alam, Md Wasi and Singh, KN and Avinash, G and Kumar, Rajeev Ranjan and Ray, Mrinmoy and Deb, Chandan Kumar},
  journal={Scientific Reports},
  volume={14},
  number={1},
  pages={17203},
  year={2024},
  publisher={Nature Publishing Group UK London}
}

@article{bundak2025computationally,
  title={Computationally efficient single layer transformer convolutional encoder for accurate price prediction of agriculture commodities},
  author={Bundak, Caceja Elyca Anak and Abd Rahman, Mohd Amiruddin and Haniff, Nurin Syazwina Mohd and Afrizal, Nur Syaiful and Yusof, Khairul Adib and Karim, Muhammad Khalis Abdul and Mamat, Md Shuhazlly and Rahmat, Romi Fadillah},
  journal={IEEE Access},
  volume={13},
  pages={82144--82159},
  year={2025},
  publisher={IEEE}
}

@article{olivares2023neural,
  title={Neural basis expansion analysis with exogenous variables: Forecasting electricity prices with NBEATSx},
  author={Olivares, Kin G and Challu, Cristian and Marcjasz, Grzegorz and Weron, Rafa{\l} and Dubrawski, Artur},
  journal={International Journal of Forecasting},
  volume={39},
  number={2},
  pages={884--900},
  year={2023},
  publisher={Elsevier}
}

@techreport{pib2024,
    author = {MoF},
    title = {AGRICULTURE SECTOR HAS REGISTERED AN AVERAGE ANNUAL GROWTH RATE OF 4.18 PER CENT OVER THE LAST FIVE YEARS : ECONOMIC SURVEY},
    year = {2024},
    institution = {Press Information Bureau, Government of India}
}

@article{manogna2025enhancing,
  title={Enhancing agricultural commodity price forecasting with deep learning},
  author={Manogna, RL and Dharmaji, Vijay and Sarang, S},
  journal={Scientific Reports},
  volume={15},
  number={1},
  pages={20903},
  year={2025},
  publisher={Nature Publishing Group UK London}
}

@article{ranaweera2023crop,
  title={Crop price prediction using machine learning approaches: reference to the Sri Lankan vegetable market},
  year = {2023},
month = {09},
pages = {19-34},
  author={Ranaweera, HMBP and Rathnayake, RMGHN and Ananda, ASGJK},
  volume = {10},
journal = {Journal of Management Matters},
doi = {10.4038/jmm.v10i1.45}
}

@article{murugesan2023extrapolative,
  title={An extrapolative model for price prediction of crops using hybrid ensemble learning techniques},
  author={Murugesan, G and Radha, B},
  journal={International Journal of Advanced Technology and Engineering Exploration},
  volume={10},
  number={98},
  pages={1},
  year={2023},
  publisher={Accent Social and Welfare Society}
}

@article{guo2022agricultural,
  title={Agricultural price prediction based on combined forecasting model under spatial-temporal influencing factors},
  author={Guo, Yan and Tang, Dezhao and Tang, Wei and Yang, Senqi and Tang, Qichao and Feng, Yang and Zhang, Fang},
  journal={Sustainability},
  volume={14},
  number={17},
  pages={10483},
  year={2022},
  publisher={MDPI}
}

@article{sabu2020predictive,
  title={Predictive analytics in Agriculture: Forecasting prices of Arecanuts in Kerala},
  author={Sabu, Kiran M and Kumar, TK Manoj},
  journal={Procedia Computer Science},
  volume={171},
  pages={699--708},
  year={2020},
  publisher={Elsevier}
}

@article{jain2020framework,
  title={A framework for crop price forecasting in emerging economies by analyzing the quality of time-series data},
  author={Jain, Ayush and Marvaniya, Smit and Godbole, Shantanu and Munigala, Vitobha},
  journal={arXiv preprint arXiv:2009.04171},
  year={2020}
}

@article{zhang2025avocado,
  title={Avocado price prediction using a hybrid deep learning model: TCN-MLP-attention architecture},
  author={Zhang, Linwei and Liang, Ruijia and others},
  journal={arXiv preprint arXiv:2505.09907},
  year={2025}
}

@article{osei2025maize,
  title={Maize crop price prediction in Ghana using time series models},
  author={Osei, Isaac and Appiah, Benjamin and Nyamadi, Makafui and Frimpong, Bill and Titiati, Elorm Kwaku},
  journal={Open Science Journal},
  volume={10},
  number={1},
  year={2025}
}

@inproceedings{madaan2019price,
  title={Price forecasting \& anomaly detection for agricultural commodities in India},
  author={Madaan, Lovish and Sharma, Ankur and Khandelwal, Praneet and Goel, Shivank and Singla, Parag and Seth, Aaditeshwar},
  booktitle={Proceedings of the 2nd ACM SIGCAS Conference on Computing and Sustainable Societies},
  pages={52--64},
  year={2019}
}

@article{reddy2019price,
  title={Price forecasting of tomatoes},
  author={Reddy, A Amarender},
  journal={International Journal of Vegetable Science},
  volume={25},
  number={2},
  pages={176--184},
  year={2019},
  publisher={Taylor \& Francis}
}

@article{yin2020stl,
  title={STL-ATTLSTM: vegetable price forecasting using STL and attention mechanism-based LSTM},
  author={Yin, Helin and Jin, Dong and Gu, Yeong Hyeon and Park, Chang Jin and Han, Sang Keun and Yoo, Seong Joon},
  journal={Agriculture},
  volume={10},
  number={12},
  pages={612},
  year={2020},
  publisher={MDPI}
}

@article{zhang2025patchtst,
  title={PatchTST-DME: frequency-aware transformer for potato price forecasting in agricultural management},
  author={Zhang, An and Chen, Sheng and Wu, Chao and Li, Guiyuan and Liu, Li},
  journal={Potato Research},
  volume={68},
  number={4},
  pages={3973--3996},
  year={2025},
  publisher={Springer}
}

@article{zhao2025hybrid,
  title={A hybrid TCN-XGBoost model for agricultural product market price forecasting},
  author={Zhao, Tianwen and Chen, Guoqing and Suraphee, Sujitta and Phoophiwfa, Tossapol and Busababodhin, Piyapatr},
  journal={PLoS One},
  volume={20},
  number={5},
  pages={e0322496},
  year={2025},
  publisher={Public Library of Science San Francisco, CA USA}
}

@article{suresha2021indian,
  title={Indian commodity market price comparative study of forecasting methods-a case study on onion, potato and tomato},
  author={Suresha, HP and Uppaladinni, Mutturaj and Tiwari, Krishna Kumar},
  journal={Asian Journal of Research in Computer Science},
  volume={12},
  number={4},
  pages={147--159},
  year={2021}
}

@article{du2023saits,
title = {{SAITS: Self-Attention-based Imputation for Time Series}},
journal = {Expert Systems with Applications},
volume = {219},
pages = {119619},
year = {2023},
issn = {0957-4174},
doi = {10.1016/j.eswa.2023.119619},
url = {https://arxiv.org/abs/2202.08516},
author = {Du, Wenjie and C{\^o}t{\'e}, David and Liu, Yan},
}

@inproceedings{cini2022filling,
    title={Filling the G\_ap\_s: Multivariate Time Series Imputation by Graph Neural Networks},
    author={Andrea Cini and Ivan Marisca and Cesare Alippi},
    booktitle={International Conference on Learning Representations},
    year={2022},
    url={https://openreview.net/forum?id=kOu3-S3wJ7}
}

@article{tashiro2021csdi,
  title={Csdi: Conditional score-based diffusion models for probabilistic time series imputation},
  author={Tashiro, Yusuke and Song, Jiaming and Song, Yang and Ermon, Stefano},
  journal={Advances in neural information processing systems},
  volume={34},
  pages={24804--24816},
  year={2021}
}

@article{fritsch1980monotone,
  title={Monotone piecewise cubic interpolation},
  author={Fritsch, Frederick N and Carlson, Ralph E},
  journal={SIAM Journal on Numerical Analysis},
  volume={17},
  number={2},
  pages={238--246},
  year={1980},
  publisher={SIAM},
  doi={10.1137/0717021}
}

@book{de1978practical,
  title={A practical guide to splines},
  author={De Boor, Carl},
  volume={27},
  year={1978},
  publisher={Springer-Verlag New York},
  isbn={978-0-387-95366-3}
}

@article{kalman1960new,
  title={A new approach to linear filtering and prediction problems},
  author={Kalman, Rudolf E},
  journal={Journal of Basic Engineering},
  volume={82},
  number={1},
  pages={35--45},
  year={1960},
  publisher={American Society of Mechanical Engineers},
  doi={10.1115/1.3662552}
}

@inproceedings{wang2025tsreview,
author = {Wang, Jun and Du, Wenjie and Yang, Yiyuan and Qian, Linglong and Cao, Wei and Zhang, Keli and Wang, Wenjia and Liang, Yuxuan and Wen, Qingsong},
title = {Deep learning for multivariate time series imputation: a survey},
year = {2025},
isbn = {978-1-956792-06-5},
url = {https://doi.org/10.24963/ijcai.2025/1187},
doi = {10.24963/ijcai.2025/1187},
booktitle = {Proceedings of the Thirty-Fourth International Joint Conference on Artificial Intelligence},
articleno = {1187},
numpages = {9},
location = {Montreal, Canada},
series = {IJCAI '25}
}

@inproceedings{zhou2022fedformer,
  title={{FEDformer}: Frequency enhanced decomposed transformer for long-term series forecasting},
  author={Zhou, Tian and Ma, Ziqing and Wen, Qingsong and Wang, Xue and Sun, Liang and Jin, Rong},
  booktitle={Proc. 39th International Conference on Machine Learning (ICML 2022)},
  location = {Baltimore, Maryland},
  pages={27268--27286},
  year={2022},
  organization={PMLR}
}

@article{wu2021autoformer,
  title={Autoformer: Decomposition transformers with auto-correlation for long-term series forecasting},
  author={Wu, Haixu and Xu, Jiehui and Wang, Jianmin and Long, Mingsheng},
  journal={Advances in neural information processing systems},
  volume={34},
  pages={22419--22430},
  year={2021}
}

@article{
das2023longterm,
title={Long-term Forecasting with Ti{DE}: Time-series Dense Encoder},
author={Abhimanyu Das and Weihao Kong and Andrew Leach and Shaan K Mathur and Rajat Sen and Rose Yu},
journal={Transactions on Machine Learning Research},
issn={2835-8856},
year={2023},
url={https://openreview.net/forum?id=pCbC3aQB5W},
note={}
}

@article{gu2023mamba,
  title={Mamba: Linear-time sequence modeling with selective state spaces},
  author={Gu, Albert and Dao, Tri},
  journal={arXiv preprint arXiv:2312.00752},
  year={2023}
}

@inproceedings{imputeformer2024,
author = {Nie, Tong and Qin, Guoyang and Ma, Wei and Mei, Yuewen and Sun, Jian},
title = {ImputeFormer: Low Rankness-Induced Transformers for Generalizable Spatiotemporal Imputation},
year = {2024},
isbn = {9798400704901},
publisher = {Association for Computing Machinery},
address = {New York, NY, USA},
url = {https://doi.org/10.1145/3637528.3671751},
doi = {10.1145/3637528.3671751},
booktitle = {Proceedings of the 30th ACM SIGKDD Conference on Knowledge Discovery and Data Mining},
pages = {2260–2271},
numpages = {12},
location = {Barcelona, Spain},
series = {KDD '24}
}

@article{deepMVI2021,
author = {Bansal, Parikshit and Deshpande, Prathamesh and Sarawagi, Sunita},
title = {Missing value imputation on multidimensional time series},
year = {2021},
issue_date = {July 2021},
publisher = {VLDB Endowment},
volume = {14},
number = {11},
issn = {2150-8097},
url = {https://doi.org/10.14778/3476249.3476300},
doi = {10.14778/3476249.3476300},
journal = {Proc. VLDB Endow.},
month = jul,
pages = {2533–2545},
numpages = {13}
}

@InProceedings{gpvaefortuin2020,
  title = 	 {GP-VAE: Deep Probabilistic Time Series Imputation},
  author =       {Fortuin, Vincent and Baranchuk, Dmitry and Raetsch, Gunnar and Mandt, Stephan},
  booktitle = 	 {Proceedings of the Twenty Third International Conference on Artificial Intelligence and Statistics},
  pages = 	 {1651--1661},
  year = 	 {2020},
  editor = 	 {Chiappa, Silvia and Calandra, Roberto},
  volume = 	 {108},
  series = 	 {Proceedings of Machine Learning Research},
  month = 	 {26--28 Aug},
  publisher =    {PMLR},
  url = 	 {https://proceedings.mlr.press/v108/fortuin20a.html},
}

@article{liu2019naomi,
  title={Naomi: Non-autoregressive multiresolution sequence imputation},
  author={Liu, Yukai and Yu, Rose and Zheng, Stephan and Zhan, Eric and Yue, Yisong},
  journal={Advances in neural information processing systems},
  volume={32},
  year={2019}
}

@inproceedings{kim2023probabilistic,
  title={Probabilistic Imputation for Time-series Classification with Missing Data},
  author={Kim, SeungHyun and Kim, Hyunsu and Yun, Eunggu and Lee, Hwangrae and Lee, Jaehun and Lee, Juho},
  booktitle={International Conference on Machine Learning},
  pages={16654--16667},
  year={2023},
  organization={PMLR}
}

@inproceedings{HSPGNN2024,
  title={Higher-order spatio-temporal physics-incorporated graph neural network for multivariate time series imputation},
  author={Liang, Guojun and Tiwari, Prayag and Nowaczyk, S{\l}awomir and Byttner, Stefan},
  booktitle={Proceedings of the 33rd ACM international conference on information and knowledge management},
  pages={1356--1366},
  year={2024}
}

@InProceedings{SADI2024,
  title = 	 {{SADI}: Similarity-Aware Diffusion Model-Based Imputation for Incomplete Temporal {EHR} Data},
  author =       {Dai, Zongyu and Getzen, Emily and Long, Qi},
  booktitle = 	 {Proceedings of The 27th International Conference on Artificial Intelligence and Statistics},
  pages = 	 {4195--4203},
  year = 	 {2024},
  editor = 	 {Dasgupta, Sanjoy and Mandt, Stephan and Li, Yingzhen},
  volume = 	 {238},
  series = 	 {Proceedings of Machine Learning Research},
  month = 	 {02--04 May},
  publisher =    {PMLR},
  url = 	 {https://proceedings.mlr.press/v238/dai24c.html},
}

@inproceedings{FGTI2024,
  author    = {Yang, X. and Sun, Y. and Yuan, X. and Chen, X.},
  title     = {Frequency-aware Generative Models for Multivariate Time Series Imputation},
  booktitle = {Advances in Neural Information Processing Systems},
  editor    = {Globerson, A. and Mackey, L. and Belgrave, D. and Fan, A. and Paquet, U. and Tomczak, J. and Zhang, C.},
  publisher = {Curran Associates, Inc.},
  year      = {2024},
  pages     = {52595--52623},
  doi       = {10.52202/079017-1667}
}

@inproceedings{MTSCI2024,
author = {Zhou, Jianping and Li, Junhao and Zheng, Guanjie and Wang, Xinbing and Zhou, Chenghu},
title = {MTSCI: A Conditional Diffusion Model for Multivariate Time Series Consistent Imputation},
year = {2024},
isbn = {9798400704369},
publisher = {Association for Computing Machinery},
address = {New York, NY, USA},
url = {https://doi.org/10.1145/3627673.3679532},
doi = {10.1145/3627673.3679532},
booktitle = {Proceedings of the 33rd ACM International Conference on Information and Knowledge Management},
pages = {3474–3483},
numpages = {10},
location = {Boise, ID, USA},
series = {CIKM '24}
}

@book{roy2024vegetables,
  title={Vegetables Inflation in India: A Study of Tomato, Onion and Potato (TOP)},
  author={Roy, Ranjana and Gupta, Sanchit and Wardhan, Harsh and Sarkar, Suvendu and Tewari, Soumasree and Bansal, Rohan and Bhatia, Shelja and Gulati, Ashok},
  year={2024},
  publisher={Reserve Bank of India, Department of Economic and Policy Research}
}

@techreport{operationgreens2018,
  title        = {Operation Greens Scheme for Integrated Development of Tomato, Onion and Potato (TOP) Value Chain},
  author       = {MOFPI},
  institution  = {Government of India},
  year         = {2018},
  url          = {https://www.pib.gov.in/FactsheetDetails.aspx?Id=148583},
  note         = {Accessed: 2026-05-19}
}

@techreport{pib2025mis,
  title        = {Government Approves Implementation of Transportation Component of Market Intervention Scheme for Tomato through NCCF},
  author       = {{PIB-2102360}},
  institution  = {Ministry of Agriculture \& Farmers Welfare, Government of India},
  year         = {2025},
  month        = feb,
  day          = {12},
  url          = {https://pib.gov.in/PressReleasePage.aspx?PRID=2102360},
  note         = {Posted on 12 February 2025}
}

@article{ansari2024chronos,
  title={Chronos: Learning the language of time series},
  author={Ansari, Abdul Fatir and Stella, Lorenzo and Turkmen, Caner and Zhang, Xiyuan and Mercado, Pedro and Shen, Huibin and Shchur, Oleksandr and Rangapuram, Syama Sundar and Arango, Sebastian Pineda and Kapoor, Shubham and others},
  journal={arXiv preprint arXiv:2403.07815},
  year={2024}
}

@article{woo2024unified,
  title={Unified training of universal time series forecasting transformers},
  author={Woo, Gerald and Liu, Chenghao and Kumar, Akshat and Xiong, Caiming and Savarese, Silvio and Sahoo, Doyen},
  journal={arXiv preprint arXiv:2402.02592},
  year={2024}
}

@misc{goi2026economicsurvey,
  author       = {{MoF}},
  title        = {Economic Survey 2025--26: Statistical Appendix},
  year         = {2026},
  url          = {https://www.indiabudget.gov.in/economicsurvey/doc/stat/tab1.18.pdf},
  institution  = {Government of India}
}

@misc{goi2026horticulture,
  author       = {{DA\&FW}},
  title        = {Area and Production of Horticulture Crops for 2025--26: Second Advance Estimates},
  year         = {2026},
  month        = jun,
  note         = {Second Advance Estimates, published 12 June 2026},
  url          = {https://agriwelfare.gov.in/sites/default/files/2025_26_SecondAdvanceEstimates.xls},
  institution  = {Ministry of Agriculture and Farmers Welfare, Government of India}
}

@misc{pib2026cultivationmaize,
  author       = {{PIB-2225982}},
  title        = {Cultivation of Maize},
  year         = {2026},
  month        = feb,
  day          = {10},
  publisher    = {Ministry of Agriculture and Farmers Welfare, Government of India},
  url          = {https://pib.gov.in/PressReleasePage.aspx?PRID=2225982}
}

@techreport{rmsi2022groundnut,
  author      = {{RMSI Cropalytics}},
  title       = {Questionnaire Based Field Survey of Kharif Groundnut 2022},
  institution = {Indian Oilseeds and Produce Export Promotion Council (IOPEPC)},
  year        = {2022},
  month       = nov,
  day         = {15},
  type        = {Groundnut Crop Survey Report},
  url         = {https://apeda.gov.in/sites/default/files/documents/2025-06/2022_Groundnut_Survey_Report_0.pdf}
}

@article{ansari2025chronos,
  title={Chronos-2: From univariate to universal forecasting},
  author={Ansari, Abdul Fatir and Shchur, Oleksandr and K{\"u}ken, Jaris and Auer, Andreas and Han, Boran and Mercado, Pedro and Rangapuram, Syama Sundar and Shen, Huibin and Stella, Lorenzo and Zhang, Xiyuan and others},
  journal={arXiv preprint arXiv:2510.15821},
  year={2025}
}

@article{liu2025moirai,
  title={Moirai 2.0: When less is more for time series forecasting},
  author={Liu, Chenghao and Aksu, Taha and Liu, Juncheng and Liu, Xu and Yan, Hanshu and Pham, Quang and Savarese, Silvio and Sahoo, Doyen and Xiong, Caiming and Li, Junnan},
  journal={arXiv preprint arXiv:2511.11698},
  year={2025}
}

@article{liu2026timer,
  title={Timer-s1: A billion-scale time series foundation model with serial scaling},
  author={Liu, Yong and Su, Xingjian and Wang, Shiyu and Zhang, Haoran and Liu, Haixuan and Wang, Yuxuan and Ye, Zhou and Xiang, Yang and Wang, Jianmin and Long, Mingsheng},
  journal={arXiv preprint arXiv:2603.04791},
  year={2026}
}

@article{das2023decoder,
  title={A decoder-only foundation model for time-series forecasting},
  author={Das, Abhimanyu and Kong, Weihao and Sen, Rajat and Zhou, Yichen},
  journal={arXiv preprint arXiv:2310.10688},
  year={2023}
}

@article{podest2026tirex,
  title={TiRex-2: Generalizing TiRex to Multivariate Data and Streaming},
  author={Podest, Patrick and Pichler, Marco and B{\"u}rger, Elias and Z{\'o}lyomi, Levente and Voggenberger, Bernhard and Berghammer, Wilhelm and Klotz, Daniel and B{\"o}ck, Sebastian and Klambauer, G{\"u}nter and Hochreiter, Sepp},
  journal={arXiv preprint arXiv:2607.01204},
  year={2026}
}

@article{khwaja2026toto,
  title={Toto 2.0: Time Series Forecasting Enters the Scaling Era},
  author={Khwaja, Emaad and Lettieri, Chris and Woo, Gerald and Belouadah, Eden and Cenac, Marc and Jarry, Guillaume and Paquin, Enguerrand and Zhao, Xunyi and Zhukov, Viktoriya and Abou-Amal, Othmane and others},
  journal={arXiv preprint arXiv:2605.20119},
  year={2026}
}

@article{bollerslev1986generalized,
  title={Generalized autoregressive conditional heteroskedasticity},
  author={Bollerslev, Tim},
  journal={Journal of econometrics},
  volume={31},
  number={3},
  pages={307--327},
  year={1986},
  publisher={Elsevier}
}

@article{carlson1985monotone,
  title={Monotone piecewise bicubic interpolation},
  author={Carlson, Ralph E and Fritsch, Frederick N},
  journal={SIAM journal on numerical analysis},
  volume={22},
  number={2},
  pages={386--400},
  year={1985},
  publisher={SIAM}
}

@article{che2018recurrent,
  title={Recurrent neural networks for multivariate time series with missing values},
  author={Che, Zhengping and Purushotham, Sanjay and Cho, Kyunghyun and Sontag, David and Liu, Yan},
  journal={Scientific reports},
  volume={8},
  number={1},
  pages={6085},
  year={2018},
  publisher={Nature Publishing Group UK London}
}

@article{chen2022gedi,
  title={GEDI: A Graphbased End-to-end Data Imputation Framework. CoRR abs/2208.06573 (2022)},
  author={Chen, Katrina and Liang, Xiuqin and Zhang, Zhibin and Ma, Zheng},
  journal={arXiv preprint arXiv:2208.06573},
  volume={10},
  year={2022}
}

@article{van2011mice,
  title={mice: Multivariate imputation by chained equations in R},
  author={Van Buuren, Stef and Groothuis-Oudshoorn, Karin},
  journal={Journal of statistical software},
  volume={45},
  pages={1--67},
  year={2011}
}

@article{zhang2025enhancing,
  title={Enhancing missing data imputation through combined bipartite graph and complete directed graph},
  author={Zhang, Zhaoyang and Zhu, Hongtu and Zhang, Yingjie and Shu, Hai and Chen, Ziqi},
  journal={Neurocomputing},
  volume={649},
  pages={130717},
  year={2025},
  publisher={Elsevier}
}

@article{Patil2025DTW,
  author  = {Patil, Manojkumar and Achoth, Lalith and Vedamurthy, K. B. and Umesh, K. B. and Siddayya and Thimme Gowda, M. N.},
  title   = {Quantifying Inter-Annual Seasonal Drift in Tomato Prices Using Dynamic Time Warping: Evidence from Kolar Market},
  journal = {Journal of Scientific Research and Reports},
  volume  = {31},
  number  = {10},
  pages   = {1017--1026},
  year    = {2025},
  doi     = {10.9734/jsrr/2025/v31i103644}
}

@article{godahewa2021monash,
  title={Monash time series forecasting archive},
  author={Godahewa, Rakshitha and Bergmeir, Christoph and Webb, Geoffrey I and Hyndman, Rob J and Montero-Manso, Pablo},
  journal={arXiv preprint arXiv:2105.06643},
  year={2021}
}

@article{aksu2024gift,
  title={Gift-eval: A benchmark for general time series forecasting model evaluation},
  author={Aksu, Taha and Woo, Gerald and Liu, Juncheng and Liu, Xu and Liu, Chenghao and Savarese, Silvio and Xiong, Caiming and Sahoo, Doyen},
  journal={arXiv preprint arXiv:2410.10393},
  year={2024}
}

@article{petralia2026timestral,
  title={Timestral},
  author={Petralia, Adrien and Gavaudan, Alexandre and Joosen, Artjom and Goffinet, Etienne and Kurle, Richard and Ouahidi, Yassine El and Bendou, Yassir and Bounhar, Abdelaziz and Somani, Abhijeet and Kabra, Aditi and others},
  journal={arXiv preprint arXiv:2610.37585},
  year={2026}
}

@article{lee2022tilde,
  title={TILDE-Q: a transformation invariant loss function for time-series forecasting},
  author={Lee, Hyunwook and Lee, Chunggi and Lim, Hongkyu and Ko, Sungahn},
  journal={arXiv preprint arXiv:2210.15050},
  year={2022}
}

@misc{pib2024a,
  author       = {{Ministry of Consumer Affairs, Food and Public Distribution}},
  title        = {Price of Tomato Falls Over 22 Percent in a Month Due to Better Supply},
  year         = {2024},
  month        = nov,
  day          = {17},
  publisher    = {{Press Information Bureau, Government of India}},
  url          = {https://www.pib.gov.in/PressReleasePage.aspx?PRID=2074016},
  note         = {Press release, 17 November 2024}
}

@misc{pib2024intermediaries,
  author       = {{Ministry of Consumer Affairs, Food and Public Distribution}},
  title        = {Centre flag vans selling tomatoes at Rs 65 per Kg in Delhi NCR},
  year         = {2024},
  month        = {October},
  day          = {7},
  howpublished = {Press Information Bureau, Government of India},
  url          = {https://www.pib.gov.in/PressReleasePage.aspx?PRID=2062787}
}

@misc{pib2024pmaasha,
  title        = {Cabinet approves continuation of schemes of {Pradhan Mantri Annadata Aay SanraksHan Abhiyan (PM-AASHA)}},
  author       = {{PIB-2055990}},
  year         = {2024},
  howpublished = {Government of India, 18 September 2024},
  url          = {https://pib.gov.in/PressReleasePage.aspx?PRID=2055990}
}

@misc{tnm2025maize,
  author       = {{Indo-Asian News Service}},
  title        = {Karnataka {CM} urges {PM} Modi to order
                  immediate {MSP} procurement as maize,
                  moong prices crash to record lows},
  year         = {2025},
  month        = nov,
  howpublished = {The News Minute},
  note         = {23 November 2025},
  url          = {https://www.thenewsminute.com/karnataka/karnataka-cm-urges-pm-modi-to-order-immediate-msp-procurement-as-maize-moong-prices-crash-to-record-lows}
}

@misc{chinimandi2025ethanol,
  author = {Jha, Prakash},
  title = {CM Seeks Centre's Intervention as Maize Prices Fall,
           Says Karnataka Deserves Higher Share of
           Grain-Based Ethanol Allocation},
  year = {2025},
  month = nov,
  day = {22},
  url = {https://www.chinimandi.com/cm-seeks-centres-help-as-maize-prices-fall-says-karnataka-deserves-higher-share-of-grain-based-ethanol-allocation/},
  howpublished = {ChiniMandi, 22 November 2025}
}

@misc{express2025procurement,
  author = {{Express News Service}},
  title = {Karnataka Govt to Procure Five Quintals of Maize
           from Each Farmer},
  year = {2025},
  month = dec,
  day = {1},
  url = {https://www.newindianexpress.com/states/karnataka/2025/Dec/01/karnataka-govt-to-procure-five-quintals-of-maize-from-each-farmer},
  howpublished = {The New Indian Express, 1 December 2025}
}

@misc{businessline2025chilli,
  author       = {Kulkarni, Vishwanath},
  title        = {India's chilli acreage shrinks by over 30\%
                  this kharif as farmers shift to maize, cotton},
  year         = {2025},
  month        = oct,
  howpublished = {The Hindu BusinessLine},
  url          = {https://www.thehindubusinessline.com/economy/agri-business/indias-chilli-acreage-shrinks-by-over-30-this-kharif-as-farmers-shift-to-maize-cotton/article70145064.ece}
}

@misc{pib_msp_2025,
  author       = {{Cabinet Committee on Economic Affairs}},
  title        = {Cabinet approves Minimum Support Prices
                  ({MSP}) for Kharif Crops for Marketing
                  Season 2025--26},
  year         = {2025},
  month        = may,
  howpublished = {Press Information Bureau, Government of India},
  note         = {28 May 2025, Release ID: 2131983},
  url          = {https://www.pib.gov.in/PressReleasePage.aspx?PRID=2131983}
}

@misc{informist_nov2025,
  author       = {Sruthi, J. Navya},
  title        = {{FOCUS}: Low maize prices offer India chance to re-enter export market},
  howpublished = {Informist CommodityWire},
  year         = {2025}, month = nov,
  url          = {https://informistmedia.com/CommodityWire/38489/FOCUS-Low-maize-prices-offer-India-chance-to-re-enter-export-market},
  note         = {3 November 2025}
}

@misc{dh_cm_letter_2025,
  author       = {{Deccan Herald}},
  title        = {Price crash: {CM} {Siddaramaiah} urges {PM} {Modi} to direct central agencies to procure grains under {MSP}},
  year         = {2025}, month = nov,
  url          = {https://www.deccanherald.com/india/karnataka/price-crash-cm-siddaramaiah-urges-pm-modi-to-direct-central-agencies-to-procure-grains-under-msp-3807261},
  note         = {23 November 2025}
}

@misc{dh_cap_2025,
  author       = {{Deccan Herald}},
  title        = {Karnataka government raises maize procurement cap to 50 quintals per farmer},
  year         = {2025}, month = dec,
  url          = {https://www.deccanherald.com/india/karnataka/govt-raises-maize-procurement-cap-to-50-quintals-per-farmer-3823235},
  note         = {8 December 2025}
}

@misc{pti_maize_surplus_2025,
  author       = {{Press Trust of India}},
  title        = {Karnataka {CM} seeks {Centre's} intervention
                  as maize, green gram prices plunge},
  year         = {2025},
  month        = nov,
  howpublished = {The Economic Times},
  note         = {22 November 2025},
  url          = {https://economictimes.indiatimes.com/news/economy/agriculture/karnataka-cm-seeks-centres-intervention-as-maize-green-gram-prices-plunge/articleshow/125503564.cms}
}

@misc{dh_ethanol_maize_2025,
  author       = {{Sujay B M}},
  title        = {After discussion with Siddaramaiah,
                  companies agree to buy maize from
                  farmers as per {MSP}},
  year         = {2025},
  month        = nov,
  howpublished = {Deccan Herald},
  note         = {28 November 2025},
  url          = {https://www.deccanherald.com/india/karnataka/after-discussion-with-siddaramaiah-companies-agree-to-buy-maize-from-farmers-as-per-msp-3813861}
}

@misc{karnataka_poultry_maize_2025,
  author       = {{Press Trust of India}},
  title        = {Karnataka govt permits poultry feed
                  producers to buy maize from farmers},
  year         = {2025},
  month        = dec,
  howpublished = {The Week},
  note         = {4 December 2025},
  url          = {https://www.theweek.in/wire-updates/national/2025/12/04/mes16-ka-govt-maize.html}
}

@misc{pib_maize_2024,
  author       = {{Ministry of Cooperation}},
  title        = {Ministry of Cooperation: Year End Review 2024},
  year         = {2024},
  month        = dec,
  howpublished = {Press Information Bureau, Government of India},
  note         = {31 December 2024, Release ID: 2090873,
                  Item 48: Atmanirbharta Abhiyan},
  url          = {https://www.pib.gov.in/Pressreleaseshare.aspx?PRID=2090873}
}

@misc{ethanol_tender_sep2025,
  author       = {Jha, Prakash},
  title        = {India: {OMCs} float tender for 1050 crore
                  litres of ethanol supply for 2025--26},
  year         = {2025},
  month        = sep,
  howpublished = {BioEnergy Times},
  note         = {23 September 2025},
  url          = {https://bioenergytimes.com/omcs-float-tender-for-1050-crore-litres-of-ethanol-supply-for-2025-26/}
}

@article{jeevika_maize_2015,
  author  = {Pujahari, Debaranjan and Dayal, Aarti},
  title   = {Enhancing the power of negotiation of small farmers},
  journal = {LEISA India},
  year    = {2016},
  volume  = {18},
  number  = {4},
  month   = dec,
  url     = {https://www.leisaindia.org/enhancing-the-power-of-negotiation-of-small-farmers/}
}

@techreport{karnataka_pledge_loan,
  author      = {{DA\&FW}},
  title       = {Pledge Finance: Karnataka Department of Agricultural Marketing},
  institution = {Ministry of Agriculture \& Farmers Welfare, Government of India},
  address     = {New Delhi},
  year        = {2015},
  url         = {https://agriwelfare.gov.in/sites/default/files/all_sta_0.pdf},
  note        = {Accessed: 2026-11-30}
}

@article{burke2019sell,
  author  = {Burke, Marshall and Bergquist, Lauren Falcao
             and Miguel, Edward},
  title   = {Sell Low and Buy High: Arbitrage and Local
             Price Effects in Kenyan Markets},
  journal = {The Quarterly Journal of Economics},
  year    = {2019},
  volume  = {134},
  number  = {2},
  pages   = {785--842},
  month   = may,
  doi     = {10.1093/qje/qjy034}
}

@misc{upag2026maize,
  author       = {{DA\&FW}},
  title        = {Unified Portal for Agricultural Statistics (UPAg): Area and Productivity -- Maize Area and Production (Kharif), 2024--25 and 2025--26},
  howpublished = {Department of Agriculture and Farmers Welfare, Government of India, Ministry of Agriculture \& Farmers Welfare, Government of India},
  year         = {2026},
  url          = {https://upag.gov.in},
}

@misc{cacp_msp_2026,
  author       = {{CACP}},
  title        = {Minimum Support Prices (MSP) for Kharif Crops (2025--26 Marketing Season)},
  howpublished = {Department of Agriculture \& Farmers Welfare, Ministry of Agriculture \& Farmers Welfare, Government of India},
  year         = {2026},
  url          = {https://cacp.da.gov.in/Home/MSP}
}

@misc{dataful_ethanol_2026,
  author       = {{MoPNG}},
  title        = {Year and Raw Material-wise Ex-Mill Ethanol Purchase Price (ESY 2025--26)},
  howpublished = {Government of India / Dataful Dataset 21605},
  year         = {2026},
  url          = {https://dataful.in/datasets/21605/},
}

@misc{krama_faq,
  author       = {{KSAMB}},
  title        = {Fair Average Quality (FAQ) Specifications for Maize Procurement},
  howpublished = {KRAMA Portal, Department of Agricultural Marketing, Government of Karnataka},
  year         = {2025},
  url          = {https://www.krama.karnataka.gov.in/HTML/department/faq.htm},
}

@misc{dawf_pledge_finance,
  author       = {{Department of Agriculture \& Farmers Welfare}},
  title        = {Pledge Finance Scheme through Agricultural Produce Marketing Committees (APMCs) in Karnataka},
  howpublished = {Ministry of Agriculture \& Farmers Welfare, Government of India},
  year         = {2025},
  url          = {https://agriwelfare.gov.in/sites/default/files/all_sta_0.pdf}
}

@article{nie_ethanol_nov2025,
  author  = {{Express News Service}},
  title   = {CM Siddaramaiah Urges PM Modi to Act on Maize, Green Gram Price Fall in Karnataka},
  journal = {The New Indian Express},
  year    = {2025},
  month   = {November},
  day     = {29},
  url     = {https://www.newindianexpress.com/states/karnataka/2025/Nov/29/cm-siddaramaiah-urges-pm-modi-to-act-on-maize-green-gram-price-fall-in-karnataka}
}

@article{dh_feed_dec2025,
  author  = {{Deccan Herald News Service}},
  title   = {Buy Maize for Use as Animal, Chicken Feed at MSP: Karnataka CM Siddaramaiah},
  journal = {Deccan Herald},
  year    = {2025},
  month   = {December},
  day     = {2},
  url     = {https://www.deccanherald.com/india/karnataka/buy-maize-for-use-as-animal-chicken-feed-at-msp-karnataka-cm-siddaramaiah-3816486}
}

@misc{vijayakarnataka2024tomato,
    author = {{Vijaya Karnataka}},
    title = {Kolar farmers unable to benefit from rising tomato prices amid declining production},
    year = {2024},
    month = {October},
    note = {10 October 2024, Kannada news report, title translated into English},
    url = {https://vijaykarnataka.com/business/news/kolar-district-farmers-could-not-able-to-gain-profit-amid-tomato-price-hike-as-crop-decreases-drastically/articleshow/114100459.cms}
}
